\documentclass[10pt,twocolumn,letterpaper]{article}
\usepackage[pagenumbers]{cvpr}
\usepackage{amsmath,amssymb,array,booktabs,graphicx,longtable,multirow,pdflscape}
\usepackage[T1]{fontenc}
\usepackage[utf8]{inputenc}
\usepackage{microtype}
\usepackage{placeins}
\usepackage{colortbl}
\definecolor{hu}{HTML}{E9E9E9}
\definecolor{hc000}{HTML}{B5DDB8}
\definecolor{hf000}{HTML}{FFF9ED}
\definecolor{hg000}{rgb}{1.00000,1.00000,1.00000}
\definecolor{hc001}{HTML}{B6DDB8}
\definecolor{hf001}{HTML}{FFF9ED}
\definecolor{hg001}{rgb}{0.99890,0.99890,0.99890}
\definecolor{hc002}{HTML}{B6DDB8}
\definecolor{hf002}{HTML}{FFF9ED}
\definecolor{hg002}{rgb}{0.99780,0.99780,0.99780}
\definecolor{hc003}{HTML}{B7DDB9}
\definecolor{hf003}{HTML}{FFF8ED}
\definecolor{hg003}{rgb}{0.99671,0.99671,0.99671}
\definecolor{hc004}{HTML}{B7DEB9}
\definecolor{hf004}{HTML}{FFF8EC}
\definecolor{hg004}{rgb}{0.99561,0.99561,0.99561}
\definecolor{hc005}{HTML}{B8DEB9}
\definecolor{hf005}{HTML}{FFF8EC}
\definecolor{hg005}{rgb}{0.99451,0.99451,0.99451}
\definecolor{hc006}{HTML}{B8DEB9}
\definecolor{hf006}{HTML}{FFF8EC}
\definecolor{hg006}{rgb}{0.99341,0.99341,0.99341}
\definecolor{hc007}{HTML}{B9DEBA}
\definecolor{hf007}{HTML}{FEF8EC}
\definecolor{hg007}{rgb}{0.99231,0.99231,0.99231}
\definecolor{hc008}{HTML}{B9DEBA}
\definecolor{hf008}{HTML}{FEF7EC}
\definecolor{hg008}{rgb}{0.99122,0.99122,0.99122}
\definecolor{hc009}{HTML}{BADEBA}
\definecolor{hf009}{HTML}{FEF7EC}
\definecolor{hg009}{rgb}{0.99012,0.99012,0.99012}
\definecolor{hc010}{HTML}{BADFBA}
\definecolor{hf010}{HTML}{FEF7EB}
\definecolor{hg010}{rgb}{0.98902,0.98902,0.98902}
\definecolor{hc011}{HTML}{BBDFBA}
\definecolor{hf011}{HTML}{FEF7EB}
\definecolor{hg011}{rgb}{0.98792,0.98792,0.98792}
\definecolor{hc012}{HTML}{BBDFBB}
\definecolor{hf012}{HTML}{FEF7EB}
\definecolor{hg012}{rgb}{0.98682,0.98682,0.98682}
\definecolor{hc013}{HTML}{BCDFBB}
\definecolor{hf013}{HTML}{FEF6EB}
\definecolor{hg013}{rgb}{0.98573,0.98573,0.98573}
\definecolor{hc014}{HTML}{BCDFBB}
\definecolor{hf014}{HTML}{FEF6EB}
\definecolor{hg014}{rgb}{0.98463,0.98463,0.98463}
\definecolor{hc015}{HTML}{BDDFBB}
\definecolor{hf015}{HTML}{FEF6EB}
\definecolor{hg015}{rgb}{0.98353,0.98353,0.98353}
\definecolor{hc016}{HTML}{BDDFBC}
\definecolor{hf016}{HTML}{FEF6EA}
\definecolor{hg016}{rgb}{0.98243,0.98243,0.98243}
\definecolor{hc017}{HTML}{BEE0BC}
\definecolor{hf017}{HTML}{FEF6EA}
\definecolor{hg017}{rgb}{0.98133,0.98133,0.98133}
\definecolor{hc018}{HTML}{BEE0BC}
\definecolor{hf018}{HTML}{FEF5EA}
\definecolor{hg018}{rgb}{0.98024,0.98024,0.98024}
\definecolor{hc019}{HTML}{BFE0BC}
\definecolor{hf019}{HTML}{FDF5EA}
\definecolor{hg019}{rgb}{0.97914,0.97914,0.97914}
\definecolor{hc020}{HTML}{BFE0BC}
\definecolor{hf020}{HTML}{FDF5EA}
\definecolor{hg020}{rgb}{0.97804,0.97804,0.97804}
\definecolor{hc021}{HTML}{C0E0BD}
\definecolor{hf021}{HTML}{FDF5EA}
\definecolor{hg021}{rgb}{0.97694,0.97694,0.97694}
\definecolor{hc022}{HTML}{C0E0BD}
\definecolor{hf022}{HTML}{FDF5E9}
\definecolor{hg022}{rgb}{0.97584,0.97584,0.97584}
\definecolor{hc023}{HTML}{C1E1BD}
\definecolor{hf023}{HTML}{FDF4E9}
\definecolor{hg023}{rgb}{0.97475,0.97475,0.97475}
\definecolor{hc024}{HTML}{C2E1BD}
\definecolor{hf024}{HTML}{FDF4E9}
\definecolor{hg024}{rgb}{0.97365,0.97365,0.97365}
\definecolor{hc025}{HTML}{C2E1BE}
\definecolor{hf025}{HTML}{FDF4E9}
\definecolor{hg025}{rgb}{0.97255,0.97255,0.97255}
\definecolor{hc026}{HTML}{C3E1BE}
\definecolor{hf026}{HTML}{FDF4E9}
\definecolor{hg026}{rgb}{0.97145,0.97145,0.97145}
\definecolor{hc027}{HTML}{C3E1BE}
\definecolor{hf027}{HTML}{FDF4E9}
\definecolor{hg027}{rgb}{0.97035,0.97035,0.97035}
\definecolor{hc028}{HTML}{C4E1BE}
\definecolor{hf028}{HTML}{FDF3E8}
\definecolor{hg028}{rgb}{0.96925,0.96925,0.96925}
\definecolor{hc029}{HTML}{C4E1BF}
\definecolor{hf029}{HTML}{FDF3E8}
\definecolor{hg029}{rgb}{0.96816,0.96816,0.96816}
\definecolor{hc030}{HTML}{C5E2BF}
\definecolor{hf030}{HTML}{FDF3E8}
\definecolor{hg030}{rgb}{0.96706,0.96706,0.96706}
\definecolor{hc031}{HTML}{C5E2BF}
\definecolor{hf031}{HTML}{FCF3E8}
\definecolor{hg031}{rgb}{0.96596,0.96596,0.96596}
\definecolor{hc032}{HTML}{C6E2BF}
\definecolor{hf032}{HTML}{FCF3E8}
\definecolor{hg032}{rgb}{0.96486,0.96486,0.96486}
\definecolor{hc033}{HTML}{C6E2BF}
\definecolor{hf033}{HTML}{FCF2E8}
\definecolor{hg033}{rgb}{0.96376,0.96376,0.96376}
\definecolor{hc034}{HTML}{C7E2C0}
\definecolor{hf034}{HTML}{FCF2E7}
\definecolor{hg034}{rgb}{0.96267,0.96267,0.96267}
\definecolor{hc035}{HTML}{C7E2C0}
\definecolor{hf035}{HTML}{FCF2E7}
\definecolor{hg035}{rgb}{0.96157,0.96157,0.96157}
\definecolor{hc036}{HTML}{C8E2C0}
\definecolor{hf036}{HTML}{FCF2E7}
\definecolor{hg036}{rgb}{0.96047,0.96047,0.96047}
\definecolor{hc037}{HTML}{C8E3C0}
\definecolor{hf037}{HTML}{FCF2E7}
\definecolor{hg037}{rgb}{0.95937,0.95937,0.95937}
\definecolor{hc038}{HTML}{C9E3C1}
\definecolor{hf038}{HTML}{FCF1E7}
\definecolor{hg038}{rgb}{0.95827,0.95827,0.95827}
\definecolor{hc039}{HTML}{C9E3C1}
\definecolor{hf039}{HTML}{FCF1E7}
\definecolor{hg039}{rgb}{0.95718,0.95718,0.95718}
\definecolor{hc040}{HTML}{CAE3C1}
\definecolor{hf040}{HTML}{FCF1E6}
\definecolor{hg040}{rgb}{0.95608,0.95608,0.95608}
\definecolor{hc041}{HTML}{CAE3C1}
\definecolor{hf041}{HTML}{FCF1E6}
\definecolor{hg041}{rgb}{0.95498,0.95498,0.95498}
\definecolor{hc042}{HTML}{CBE3C1}
\definecolor{hf042}{HTML}{FCF1E6}
\definecolor{hg042}{rgb}{0.95388,0.95388,0.95388}
\definecolor{hc043}{HTML}{CBE4C2}
\definecolor{hf043}{HTML}{FBF0E6}
\definecolor{hg043}{rgb}{0.95278,0.95278,0.95278}
\definecolor{hc044}{HTML}{CCE4C2}
\definecolor{hf044}{HTML}{FBF0E6}
\definecolor{hg044}{rgb}{0.95169,0.95169,0.95169}
\definecolor{hc045}{HTML}{CCE4C2}
\definecolor{hf045}{HTML}{FBF0E6}
\definecolor{hg045}{rgb}{0.95059,0.95059,0.95059}
\definecolor{hc046}{HTML}{CDE4C2}
\definecolor{hf046}{HTML}{FBF0E5}
\definecolor{hg046}{rgb}{0.94949,0.94949,0.94949}
\definecolor{hc047}{HTML}{CDE4C3}
\definecolor{hf047}{HTML}{FBF0E5}
\definecolor{hg047}{rgb}{0.94839,0.94839,0.94839}
\definecolor{hc048}{HTML}{CEE4C3}
\definecolor{hf048}{HTML}{FBEFE5}
\definecolor{hg048}{rgb}{0.94729,0.94729,0.94729}
\definecolor{hc049}{HTML}{CEE4C3}
\definecolor{hf049}{HTML}{FBEFE5}
\definecolor{hg049}{rgb}{0.94620,0.94620,0.94620}
\definecolor{hc050}{HTML}{CFE5C3}
\definecolor{hf050}{HTML}{FBEFE5}
\definecolor{hg050}{rgb}{0.94510,0.94510,0.94510}
\definecolor{hc051}{HTML}{CFE5C4}
\definecolor{hf051}{HTML}{FBEFE5}
\definecolor{hg051}{rgb}{0.94400,0.94400,0.94400}
\definecolor{hc052}{HTML}{D0E5C4}
\definecolor{hf052}{HTML}{FBEEE5}
\definecolor{hg052}{rgb}{0.94290,0.94290,0.94290}
\definecolor{hc053}{HTML}{D0E5C4}
\definecolor{hf053}{HTML}{FBEEE4}
\definecolor{hg053}{rgb}{0.94180,0.94180,0.94180}
\definecolor{hc054}{HTML}{D1E5C4}
\definecolor{hf054}{HTML}{FBEEE4}
\definecolor{hg054}{rgb}{0.94071,0.94071,0.94071}
\definecolor{hc055}{HTML}{D1E5C4}
\definecolor{hf055}{HTML}{FAEEE4}
\definecolor{hg055}{rgb}{0.93961,0.93961,0.93961}
\definecolor{hc056}{HTML}{D2E6C5}
\definecolor{hf056}{HTML}{FAEEE4}
\definecolor{hg056}{rgb}{0.93851,0.93851,0.93851}
\definecolor{hc057}{HTML}{D2E6C5}
\definecolor{hf057}{HTML}{FAEDE4}
\definecolor{hg057}{rgb}{0.93741,0.93741,0.93741}
\definecolor{hc058}{HTML}{D3E6C5}
\definecolor{hf058}{HTML}{FAEDE4}
\definecolor{hg058}{rgb}{0.93631,0.93631,0.93631}
\definecolor{hc059}{HTML}{D3E6C5}
\definecolor{hf059}{HTML}{FAEDE3}
\definecolor{hg059}{rgb}{0.93522,0.93522,0.93522}
\definecolor{hc060}{HTML}{D4E6C6}
\definecolor{hf060}{HTML}{FAEDE3}
\definecolor{hg060}{rgb}{0.93412,0.93412,0.93412}
\definecolor{hc061}{HTML}{D4E6C6}
\definecolor{hf061}{HTML}{FAEDE3}
\definecolor{hg061}{rgb}{0.93302,0.93302,0.93302}
\definecolor{hc062}{HTML}{D5E6C6}
\definecolor{hf062}{HTML}{FAECE3}
\definecolor{hg062}{rgb}{0.93192,0.93192,0.93192}
\definecolor{hc063}{HTML}{D5E7C6}
\definecolor{hf063}{HTML}{FAECE3}
\definecolor{hg063}{rgb}{0.93082,0.93082,0.93082}
\definecolor{hc064}{HTML}{D6E7C6}
\definecolor{hf064}{HTML}{FAECE3}
\definecolor{hg064}{rgb}{0.92973,0.92973,0.92973}
\definecolor{hc065}{HTML}{D7E7C7}
\definecolor{hf065}{HTML}{FAECE2}
\definecolor{hg065}{rgb}{0.92863,0.92863,0.92863}
\definecolor{hc066}{HTML}{D7E7C7}
\definecolor{hf066}{HTML}{F9ECE2}
\definecolor{hg066}{rgb}{0.92753,0.92753,0.92753}
\definecolor{hc067}{HTML}{D8E7C7}
\definecolor{hf067}{HTML}{F9EBE2}
\definecolor{hg067}{rgb}{0.92643,0.92643,0.92643}
\definecolor{hc068}{HTML}{D8E7C7}
\definecolor{hf068}{HTML}{F9EBE2}
\definecolor{hg068}{rgb}{0.92533,0.92533,0.92533}
\definecolor{hc069}{HTML}{D9E7C8}
\definecolor{hf069}{HTML}{F9EBE2}
\definecolor{hg069}{rgb}{0.92424,0.92424,0.92424}
\definecolor{hc070}{HTML}{D9E8C8}
\definecolor{hf070}{HTML}{F9EBE2}
\definecolor{hg070}{rgb}{0.92314,0.92314,0.92314}
\definecolor{hc071}{HTML}{DAE8C8}
\definecolor{hf071}{HTML}{F9EBE1}
\definecolor{hg071}{rgb}{0.92204,0.92204,0.92204}
\definecolor{hc072}{HTML}{DAE8C8}
\definecolor{hf072}{HTML}{F9EAE1}
\definecolor{hg072}{rgb}{0.92094,0.92094,0.92094}
\definecolor{hc073}{HTML}{DBE8C9}
\definecolor{hf073}{HTML}{F9EAE1}
\definecolor{hg073}{rgb}{0.91984,0.91984,0.91984}
\definecolor{hc074}{HTML}{DBE8C9}
\definecolor{hf074}{HTML}{F9EAE1}
\definecolor{hg074}{rgb}{0.91875,0.91875,0.91875}
\definecolor{hc075}{HTML}{DCE8C9}
\definecolor{hf075}{HTML}{F9EAE1}
\definecolor{hg075}{rgb}{0.91765,0.91765,0.91765}
\definecolor{hc076}{HTML}{DCE8C9}
\definecolor{hf076}{HTML}{F9EAE1}
\definecolor{hg076}{rgb}{0.91655,0.91655,0.91655}
\definecolor{hc077}{HTML}{DDE9C9}
\definecolor{hf077}{HTML}{F9E9E0}
\definecolor{hg077}{rgb}{0.91545,0.91545,0.91545}
\definecolor{hc078}{HTML}{DDE9CA}
\definecolor{hf078}{HTML}{F8E9E0}
\definecolor{hg078}{rgb}{0.91435,0.91435,0.91435}
\definecolor{hc079}{HTML}{DEE9CA}
\definecolor{hf079}{HTML}{F8E9E0}
\definecolor{hg079}{rgb}{0.91325,0.91325,0.91325}
\definecolor{hc080}{HTML}{DEE9CA}
\definecolor{hf080}{HTML}{F8E9E0}
\definecolor{hg080}{rgb}{0.91216,0.91216,0.91216}
\definecolor{hc081}{HTML}{DFE9CA}
\definecolor{hf081}{HTML}{F8E9E0}
\definecolor{hg081}{rgb}{0.91106,0.91106,0.91106}
\definecolor{hc082}{HTML}{DFE9CB}
\definecolor{hf082}{HTML}{F8E8E0}
\definecolor{hg082}{rgb}{0.90996,0.90996,0.90996}
\definecolor{hc083}{HTML}{E0EACB}
\definecolor{hf083}{HTML}{F8E8DF}
\definecolor{hg083}{rgb}{0.90886,0.90886,0.90886}
\definecolor{hc084}{HTML}{E0EACB}
\definecolor{hf084}{HTML}{F8E8DF}
\definecolor{hg084}{rgb}{0.90776,0.90776,0.90776}
\definecolor{hc085}{HTML}{E1EACB}
\definecolor{hf085}{HTML}{F8E8DF}
\definecolor{hg085}{rgb}{0.90667,0.90667,0.90667}
\definecolor{hc086}{HTML}{E1EACB}
\definecolor{hf086}{HTML}{F8E8DF}
\definecolor{hg086}{rgb}{0.90557,0.90557,0.90557}
\definecolor{hc087}{HTML}{E2EACC}
\definecolor{hf087}{HTML}{F8E7DF}
\definecolor{hg087}{rgb}{0.90447,0.90447,0.90447}
\definecolor{hc088}{HTML}{E2EACC}
\definecolor{hf088}{HTML}{F8E7DF}
\definecolor{hg088}{rgb}{0.90337,0.90337,0.90337}
\definecolor{hc089}{HTML}{E3EACC}
\definecolor{hf089}{HTML}{F8E7DF}
\definecolor{hg089}{rgb}{0.90227,0.90227,0.90227}
\definecolor{hc090}{HTML}{E3EBCC}
\definecolor{hf090}{HTML}{F7E7DE}
\definecolor{hg090}{rgb}{0.90118,0.90118,0.90118}
\definecolor{hc091}{HTML}{E4EBCD}
\definecolor{hf091}{HTML}{F7E7DE}
\definecolor{hg091}{rgb}{0.90008,0.90008,0.90008}
\definecolor{hc092}{HTML}{E4EBCD}
\definecolor{hf092}{HTML}{F7E6DE}
\definecolor{hg092}{rgb}{0.89898,0.89898,0.89898}
\definecolor{hc093}{HTML}{E5EBCD}
\definecolor{hf093}{HTML}{F7E6DE}
\definecolor{hg093}{rgb}{0.89788,0.89788,0.89788}
\definecolor{hc094}{HTML}{E5EBCD}
\definecolor{hf094}{HTML}{F7E6DE}
\definecolor{hg094}{rgb}{0.89678,0.89678,0.89678}
\definecolor{hc095}{HTML}{E6EBCE}
\definecolor{hf095}{HTML}{F7E6DE}
\definecolor{hg095}{rgb}{0.89569,0.89569,0.89569}
\definecolor{hc096}{HTML}{E6EBCE}
\definecolor{hf096}{HTML}{F7E6DD}
\definecolor{hg096}{rgb}{0.89459,0.89459,0.89459}
\definecolor{hc097}{HTML}{E7ECCE}
\definecolor{hf097}{HTML}{F7E5DD}
\definecolor{hg097}{rgb}{0.89349,0.89349,0.89349}
\definecolor{hc098}{HTML}{E7ECCE}
\definecolor{hf098}{HTML}{F7E5DD}
\definecolor{hg098}{rgb}{0.89239,0.89239,0.89239}
\definecolor{hc099}{HTML}{E8ECCE}
\definecolor{hf099}{HTML}{F7E5DD}
\definecolor{hg099}{rgb}{0.89129,0.89129,0.89129}
\definecolor{hc100}{HTML}{E8ECCF}
\definecolor{hf100}{HTML}{F7E5DD}
\definecolor{hg100}{rgb}{0.89020,0.89020,0.89020}
\definecolor{hc101}{HTML}{E9ECCF}
\definecolor{hf101}{HTML}{F7E5DD}
\definecolor{hg101}{rgb}{0.88910,0.88910,0.88910}
\definecolor{hc102}{HTML}{E9ECCF}
\definecolor{hf102}{HTML}{F6E4DC}
\definecolor{hg102}{rgb}{0.88800,0.88800,0.88800}
\definecolor{hc103}{HTML}{EAECCF}
\definecolor{hf103}{HTML}{F6E4DC}
\definecolor{hg103}{rgb}{0.88690,0.88690,0.88690}
\definecolor{hc104}{HTML}{EAEDD0}
\definecolor{hf104}{HTML}{F6E4DC}
\definecolor{hg104}{rgb}{0.88580,0.88580,0.88580}
\definecolor{hc105}{HTML}{EBEDD0}
\definecolor{hf105}{HTML}{F6E4DC}
\definecolor{hg105}{rgb}{0.88471,0.88471,0.88471}
\definecolor{hc106}{HTML}{EBEDD0}
\definecolor{hf106}{HTML}{F6E4DC}
\definecolor{hg106}{rgb}{0.88361,0.88361,0.88361}
\definecolor{hc107}{HTML}{ECEDD0}
\definecolor{hf107}{HTML}{F6E3DC}
\definecolor{hg107}{rgb}{0.88251,0.88251,0.88251}
\definecolor{hc108}{HTML}{ECEDD1}
\definecolor{hf108}{HTML}{F6E3DB}
\definecolor{hg108}{rgb}{0.88141,0.88141,0.88141}
\definecolor{hc109}{HTML}{EDEDD1}
\definecolor{hf109}{HTML}{F6E3DB}
\definecolor{hg109}{rgb}{0.88031,0.88031,0.88031}
\definecolor{hc110}{HTML}{EDEDD1}
\definecolor{hf110}{HTML}{F6E3DB}
\definecolor{hg110}{rgb}{0.87922,0.87922,0.87922}
\definecolor{hc111}{HTML}{EEEED1}
\definecolor{hf111}{HTML}{F6E3DB}
\definecolor{hg111}{rgb}{0.87812,0.87812,0.87812}
\definecolor{hc112}{HTML}{EEEED1}
\definecolor{hf112}{HTML}{F6E2DB}
\definecolor{hg112}{rgb}{0.87702,0.87702,0.87702}
\definecolor{hc113}{HTML}{EFEED2}
\definecolor{hf113}{HTML}{F5E2DB}
\definecolor{hg113}{rgb}{0.87592,0.87592,0.87592}
\definecolor{hc114}{HTML}{EFEED2}
\definecolor{hf114}{HTML}{F5E2DA}
\definecolor{hg114}{rgb}{0.87482,0.87482,0.87482}
\definecolor{hc115}{HTML}{F0EED2}
\definecolor{hf115}{HTML}{F5E2DA}
\definecolor{hg115}{rgb}{0.87373,0.87373,0.87373}
\definecolor{hc116}{HTML}{F0EED2}
\definecolor{hf116}{HTML}{F5E2DA}
\definecolor{hg116}{rgb}{0.87263,0.87263,0.87263}
\definecolor{hc117}{HTML}{F1EED3}
\definecolor{hf117}{HTML}{F5E1DA}
\definecolor{hg117}{rgb}{0.87153,0.87153,0.87153}
\definecolor{hc118}{HTML}{F1EFD3}
\definecolor{hf118}{HTML}{F5E1DA}
\definecolor{hg118}{rgb}{0.87043,0.87043,0.87043}
\definecolor{hc119}{HTML}{F2EFD3}
\definecolor{hf119}{HTML}{F5E1DA}
\definecolor{hg119}{rgb}{0.86933,0.86933,0.86933}
\definecolor{hc120}{HTML}{F2EFD3}
\definecolor{hf120}{HTML}{F5E1DA}
\definecolor{hg120}{rgb}{0.86824,0.86824,0.86824}
\definecolor{hc121}{HTML}{F3EFD4}
\definecolor{hf121}{HTML}{F5E1D9}
\definecolor{hg121}{rgb}{0.86714,0.86714,0.86714}
\definecolor{hc122}{HTML}{F3EFD4}
\definecolor{hf122}{HTML}{F5E0D9}
\definecolor{hg122}{rgb}{0.86604,0.86604,0.86604}
\definecolor{hc123}{HTML}{F4EFD4}
\definecolor{hf123}{HTML}{F5E0D9}
\definecolor{hg123}{rgb}{0.86494,0.86494,0.86494}
\definecolor{hc124}{HTML}{F4EFD4}
\definecolor{hf124}{HTML}{F5E0D9}
\definecolor{hg124}{rgb}{0.86384,0.86384,0.86384}
\definecolor{hc125}{HTML}{F5F0D4}
\definecolor{hf125}{HTML}{F4E0D9}
\definecolor{hg125}{rgb}{0.86275,0.86275,0.86275}
\definecolor{hc126}{HTML}{F5F0D5}
\definecolor{hf126}{HTML}{F4E0D9}
\definecolor{hg126}{rgb}{0.86165,0.86165,0.86165}
\definecolor{hc127}{HTML}{F6F0D5}
\definecolor{hf127}{HTML}{F4DFD8}
\definecolor{hg127}{rgb}{0.86055,0.86055,0.86055}
\definecolor{hc128}{HTML}{F6F0D5}
\definecolor{hf128}{HTML}{F4DFD8}
\definecolor{hg128}{rgb}{0.85945,0.85945,0.85945}
\definecolor{hc129}{HTML}{F6F0D5}
\definecolor{hf129}{HTML}{F4DFD8}
\definecolor{hg129}{rgb}{0.85835,0.85835,0.85835}
\definecolor{hc130}{HTML}{F6EFD5}
\definecolor{hf130}{HTML}{F4DFD8}
\definecolor{hg130}{rgb}{0.85725,0.85725,0.85725}
\definecolor{hc131}{HTML}{F6EFD5}
\definecolor{hf131}{HTML}{F4DFD8}
\definecolor{hg131}{rgb}{0.85616,0.85616,0.85616}
\definecolor{hc132}{HTML}{F6EFD5}
\definecolor{hf132}{HTML}{F4DED8}
\definecolor{hg132}{rgb}{0.85506,0.85506,0.85506}
\definecolor{hc133}{HTML}{F6EFD5}
\definecolor{hf133}{HTML}{F4DED7}
\definecolor{hg133}{rgb}{0.85396,0.85396,0.85396}
\definecolor{hc134}{HTML}{F6EFD5}
\definecolor{hf134}{HTML}{F4DED7}
\definecolor{hg134}{rgb}{0.85286,0.85286,0.85286}
\definecolor{hc135}{HTML}{F5EED5}
\definecolor{hf135}{HTML}{F4DED7}
\definecolor{hg135}{rgb}{0.85176,0.85176,0.85176}
\definecolor{hc136}{HTML}{F5EED5}
\definecolor{hf136}{HTML}{F4DED7}
\definecolor{hg136}{rgb}{0.85067,0.85067,0.85067}
\definecolor{hc137}{HTML}{F5EED5}
\definecolor{hf137}{HTML}{F3DDD7}
\definecolor{hg137}{rgb}{0.84957,0.84957,0.84957}
\definecolor{hc138}{HTML}{F5EED5}
\definecolor{hf138}{HTML}{F3DDD7}
\definecolor{hg138}{rgb}{0.84847,0.84847,0.84847}
\definecolor{hc139}{HTML}{F5EDD5}
\definecolor{hf139}{HTML}{F3DDD6}
\definecolor{hg139}{rgb}{0.84737,0.84737,0.84737}
\definecolor{hc140}{HTML}{F5EDD5}
\definecolor{hf140}{HTML}{F3DDD6}
\definecolor{hg140}{rgb}{0.84627,0.84627,0.84627}
\definecolor{hc141}{HTML}{F5EDD5}
\definecolor{hf141}{HTML}{F3DDD6}
\definecolor{hg141}{rgb}{0.84518,0.84518,0.84518}
\definecolor{hc142}{HTML}{F5EDD5}
\definecolor{hf142}{HTML}{F3DCD6}
\definecolor{hg142}{rgb}{0.84408,0.84408,0.84408}
\definecolor{hc143}{HTML}{F5EDD5}
\definecolor{hf143}{HTML}{F3DCD6}
\definecolor{hg143}{rgb}{0.84298,0.84298,0.84298}
\definecolor{hc144}{HTML}{F5ECD5}
\definecolor{hf144}{HTML}{F3DCD6}
\definecolor{hg144}{rgb}{0.84188,0.84188,0.84188}
\definecolor{hc145}{HTML}{F5ECD5}
\definecolor{hf145}{HTML}{F3DCD6}
\definecolor{hg145}{rgb}{0.84078,0.84078,0.84078}
\definecolor{hc146}{HTML}{F5ECD5}
\definecolor{hf146}{HTML}{F3DCD5}
\definecolor{hg146}{rgb}{0.83969,0.83969,0.83969}
\definecolor{hc147}{HTML}{F5ECD5}
\definecolor{hf147}{HTML}{F3DBD5}
\definecolor{hg147}{rgb}{0.83859,0.83859,0.83859}
\definecolor{hc148}{HTML}{F5EBD5}
\definecolor{hf148}{HTML}{F2DBD5}
\definecolor{hg148}{rgb}{0.83749,0.83749,0.83749}
\definecolor{hc149}{HTML}{F5EBD5}
\definecolor{hf149}{HTML}{F2DBD5}
\definecolor{hg149}{rgb}{0.83639,0.83639,0.83639}
\definecolor{hc150}{HTML}{F4EBD5}
\definecolor{hf150}{HTML}{F2DBD5}
\definecolor{hg150}{rgb}{0.83529,0.83529,0.83529}
\definecolor{hc151}{HTML}{F4EBD5}
\definecolor{hf151}{HTML}{F2DBD5}
\definecolor{hg151}{rgb}{0.83420,0.83420,0.83420}
\definecolor{hc152}{HTML}{F4EBD5}
\definecolor{hf152}{HTML}{F2DAD4}
\definecolor{hg152}{rgb}{0.83310,0.83310,0.83310}
\definecolor{hc153}{HTML}{F4EAD5}
\definecolor{hf153}{HTML}{F2DAD4}
\definecolor{hg153}{rgb}{0.83200,0.83200,0.83200}
\definecolor{hc154}{HTML}{F4EAD5}
\definecolor{hf154}{HTML}{F2DAD4}
\definecolor{hg154}{rgb}{0.83090,0.83090,0.83090}
\definecolor{hc155}{HTML}{F4EAD5}
\definecolor{hf155}{HTML}{F2DAD4}
\definecolor{hg155}{rgb}{0.82980,0.82980,0.82980}
\definecolor{hc156}{HTML}{F4EAD5}
\definecolor{hf156}{HTML}{F2DAD4}
\definecolor{hg156}{rgb}{0.82871,0.82871,0.82871}
\definecolor{hc157}{HTML}{F4EAD5}
\definecolor{hf157}{HTML}{F2D9D4}
\definecolor{hg157}{rgb}{0.82761,0.82761,0.82761}
\definecolor{hc158}{HTML}{F4E9D5}
\definecolor{hf158}{HTML}{F2D9D3}
\definecolor{hg158}{rgb}{0.82651,0.82651,0.82651}
\definecolor{hc159}{HTML}{F4E9D5}
\definecolor{hf159}{HTML}{F2D9D3}
\definecolor{hg159}{rgb}{0.82541,0.82541,0.82541}
\definecolor{hc160}{HTML}{F4E9D5}
\definecolor{hf160}{HTML}{F1D9D3}
\definecolor{hg160}{rgb}{0.82431,0.82431,0.82431}
\definecolor{hc161}{HTML}{F4E9D5}
\definecolor{hf161}{HTML}{F1D9D3}
\definecolor{hg161}{rgb}{0.82322,0.82322,0.82322}
\definecolor{hc162}{HTML}{F4E8D5}
\definecolor{hf162}{HTML}{F1D8D3}
\definecolor{hg162}{rgb}{0.82212,0.82212,0.82212}
\definecolor{hc163}{HTML}{F4E8D4}
\definecolor{hf163}{HTML}{F1D8D3}
\definecolor{hg163}{rgb}{0.82102,0.82102,0.82102}
\definecolor{hc164}{HTML}{F4E8D4}
\definecolor{hf164}{HTML}{F1D8D2}
\definecolor{hg164}{rgb}{0.81992,0.81992,0.81992}
\definecolor{hc165}{HTML}{F3E8D4}
\definecolor{hf165}{HTML}{F1D8D2}
\definecolor{hg165}{rgb}{0.81882,0.81882,0.81882}
\definecolor{hc166}{HTML}{F3E8D4}
\definecolor{hf166}{HTML}{F1D8D2}
\definecolor{hg166}{rgb}{0.81773,0.81773,0.81773}
\definecolor{hc167}{HTML}{F3E7D4}
\definecolor{hf167}{HTML}{F1D7D2}
\definecolor{hg167}{rgb}{0.81663,0.81663,0.81663}
\definecolor{hc168}{HTML}{F3E7D4}
\definecolor{hf168}{HTML}{F1D7D2}
\definecolor{hg168}{rgb}{0.81553,0.81553,0.81553}
\definecolor{hc169}{HTML}{F3E7D4}
\definecolor{hf169}{HTML}{F1D7D2}
\definecolor{hg169}{rgb}{0.81443,0.81443,0.81443}
\definecolor{hc170}{HTML}{F3E7D4}
\definecolor{hf170}{HTML}{F1D7D2}
\definecolor{hg170}{rgb}{0.81333,0.81333,0.81333}
\definecolor{hc171}{HTML}{F3E6D4}
\definecolor{hf171}{HTML}{F0D7D1}
\definecolor{hg171}{rgb}{0.81224,0.81224,0.81224}
\definecolor{hc172}{HTML}{F3E6D4}
\definecolor{hf172}{HTML}{F0D6D1}
\definecolor{hg172}{rgb}{0.81114,0.81114,0.81114}
\definecolor{hc173}{HTML}{F3E6D4}
\definecolor{hf173}{HTML}{F0D6D1}
\definecolor{hg173}{rgb}{0.81004,0.81004,0.81004}
\definecolor{hc174}{HTML}{F3E6D4}
\definecolor{hf174}{HTML}{F0D6D1}
\definecolor{hg174}{rgb}{0.80894,0.80894,0.80894}
\definecolor{hc175}{HTML}{F3E6D4}
\definecolor{hf175}{HTML}{F0D6D1}
\definecolor{hg175}{rgb}{0.80784,0.80784,0.80784}
\definecolor{hc176}{HTML}{F3E5D4}
\definecolor{hf176}{HTML}{F0D6D1}
\definecolor{hg176}{rgb}{0.80675,0.80675,0.80675}
\definecolor{hc177}{HTML}{F3E5D4}
\definecolor{hf177}{HTML}{F0D5D0}
\definecolor{hg177}{rgb}{0.80565,0.80565,0.80565}
\definecolor{hc178}{HTML}{F3E5D4}
\definecolor{hf178}{HTML}{F0D5D0}
\definecolor{hg178}{rgb}{0.80455,0.80455,0.80455}
\definecolor{hc179}{HTML}{F2E5D4}
\definecolor{hf179}{HTML}{F0D5D0}
\definecolor{hg179}{rgb}{0.80345,0.80345,0.80345}
\definecolor{hc180}{HTML}{F2E4D4}
\definecolor{hf180}{HTML}{F0D5D0}
\definecolor{hg180}{rgb}{0.80235,0.80235,0.80235}
\definecolor{hc181}{HTML}{F2E4D4}
\definecolor{hf181}{HTML}{F0D5D0}
\definecolor{hg181}{rgb}{0.80125,0.80125,0.80125}
\definecolor{hc182}{HTML}{F2E4D4}
\definecolor{hf182}{HTML}{F0D4D0}
\definecolor{hg182}{rgb}{0.80016,0.80016,0.80016}
\definecolor{hc183}{HTML}{F2E4D4}
\definecolor{hf183}{HTML}{EFD4CF}
\definecolor{hg183}{rgb}{0.79906,0.79906,0.79906}
\definecolor{hc184}{HTML}{F2E4D4}
\definecolor{hf184}{HTML}{EFD4CF}
\definecolor{hg184}{rgb}{0.79796,0.79796,0.79796}
\definecolor{hc185}{HTML}{F2E3D4}
\definecolor{hf185}{HTML}{EFD4CF}
\definecolor{hg185}{rgb}{0.79686,0.79686,0.79686}
\definecolor{hc186}{HTML}{F2E3D4}
\definecolor{hf186}{HTML}{EFD4CF}
\definecolor{hg186}{rgb}{0.79576,0.79576,0.79576}
\definecolor{hc187}{HTML}{F2E3D4}
\definecolor{hf187}{HTML}{EFD3CF}
\definecolor{hg187}{rgb}{0.79467,0.79467,0.79467}
\definecolor{hc188}{HTML}{F2E3D4}
\definecolor{hf188}{HTML}{EFD3CF}
\definecolor{hg188}{rgb}{0.79357,0.79357,0.79357}
\definecolor{hc189}{HTML}{F2E2D4}
\definecolor{hf189}{HTML}{EFD3CE}
\definecolor{hg189}{rgb}{0.79247,0.79247,0.79247}
\definecolor{hc190}{HTML}{F2E2D4}
\definecolor{hf190}{HTML}{EFD3CE}
\definecolor{hg190}{rgb}{0.79137,0.79137,0.79137}
\definecolor{hc191}{HTML}{F2E2D4}
\definecolor{hf191}{HTML}{EFD3CE}
\definecolor{hg191}{rgb}{0.79027,0.79027,0.79027}
\definecolor{hc192}{HTML}{F2E2D4}
\definecolor{hf192}{HTML}{EFD2CE}
\definecolor{hg192}{rgb}{0.78918,0.78918,0.78918}
\definecolor{hc193}{HTML}{F1E2D4}
\definecolor{hf193}{HTML}{EFD2CE}
\definecolor{hg193}{rgb}{0.78808,0.78808,0.78808}
\definecolor{hc194}{HTML}{F1E1D4}
\definecolor{hf194}{HTML}{EED2CE}
\definecolor{hg194}{rgb}{0.78698,0.78698,0.78698}
\definecolor{hc195}{HTML}{F1E1D4}
\definecolor{hf195}{HTML}{EED2CE}
\definecolor{hg195}{rgb}{0.78588,0.78588,0.78588}
\definecolor{hc196}{HTML}{F1E1D4}
\definecolor{hf196}{HTML}{EED2CD}
\definecolor{hg196}{rgb}{0.78478,0.78478,0.78478}
\definecolor{hc197}{HTML}{F1E1D4}
\definecolor{hf197}{HTML}{EED1CD}
\definecolor{hg197}{rgb}{0.78369,0.78369,0.78369}
\definecolor{hc198}{HTML}{F1E1D4}
\definecolor{hf198}{HTML}{EED1CD}
\definecolor{hg198}{rgb}{0.78259,0.78259,0.78259}
\definecolor{hc199}{HTML}{F1E0D4}
\definecolor{hf199}{HTML}{EED1CD}
\definecolor{hg199}{rgb}{0.78149,0.78149,0.78149}
\definecolor{hc200}{HTML}{F1E0D4}
\definecolor{hf200}{HTML}{EED1CD}
\definecolor{hg200}{rgb}{0.78039,0.78039,0.78039}
\definecolor{hc201}{HTML}{F1E0D4}
\definecolor{hf201}{HTML}{EED1CD}
\definecolor{hg201}{rgb}{0.77929,0.77929,0.77929}
\definecolor{hc202}{HTML}{F1E0D4}
\definecolor{hf202}{HTML}{EED0CC}
\definecolor{hg202}{rgb}{0.77820,0.77820,0.77820}
\definecolor{hc203}{HTML}{F1DFD4}
\definecolor{hf203}{HTML}{EED0CC}
\definecolor{hg203}{rgb}{0.77710,0.77710,0.77710}
\definecolor{hc204}{HTML}{F1DFD4}
\definecolor{hf204}{HTML}{EED0CC}
\definecolor{hg204}{rgb}{0.77600,0.77600,0.77600}
\definecolor{hc205}{HTML}{F1DFD4}
\definecolor{hf205}{HTML}{EDD0CC}
\definecolor{hg205}{rgb}{0.77490,0.77490,0.77490}
\definecolor{hc206}{HTML}{F1DFD4}
\definecolor{hf206}{HTML}{EDD0CC}
\definecolor{hg206}{rgb}{0.77380,0.77380,0.77380}
\definecolor{hc207}{HTML}{F0DFD4}
\definecolor{hf207}{HTML}{EDD0CC}
\definecolor{hg207}{rgb}{0.77271,0.77271,0.77271}
\definecolor{hc208}{HTML}{F0DED4}
\definecolor{hf208}{HTML}{EDCFCB}
\definecolor{hg208}{rgb}{0.77161,0.77161,0.77161}
\definecolor{hc209}{HTML}{F0DED4}
\definecolor{hf209}{HTML}{EDCFCB}
\definecolor{hg209}{rgb}{0.77051,0.77051,0.77051}
\definecolor{hc210}{HTML}{F0DED4}
\definecolor{hf210}{HTML}{EDCFCB}
\definecolor{hg210}{rgb}{0.76941,0.76941,0.76941}
\definecolor{hc211}{HTML}{F0DED4}
\definecolor{hf211}{HTML}{EDCFCB}
\definecolor{hg211}{rgb}{0.76831,0.76831,0.76831}
\definecolor{hc212}{HTML}{F0DDD4}
\definecolor{hf212}{HTML}{EDCFCB}
\definecolor{hg212}{rgb}{0.76722,0.76722,0.76722}
\definecolor{hc213}{HTML}{F0DDD4}
\definecolor{hf213}{HTML}{EDCECB}
\definecolor{hg213}{rgb}{0.76612,0.76612,0.76612}
\definecolor{hc214}{HTML}{F0DDD4}
\definecolor{hf214}{HTML}{EDCECA}
\definecolor{hg214}{rgb}{0.76502,0.76502,0.76502}
\definecolor{hc215}{HTML}{F0DDD4}
\definecolor{hf215}{HTML}{EDCECA}
\definecolor{hg215}{rgb}{0.76392,0.76392,0.76392}
\definecolor{hc216}{HTML}{F0DDD4}
\definecolor{hf216}{HTML}{ECCECA}
\definecolor{hg216}{rgb}{0.76282,0.76282,0.76282}
\definecolor{hc217}{HTML}{F0DCD4}
\definecolor{hf217}{HTML}{ECCECA}
\definecolor{hg217}{rgb}{0.76173,0.76173,0.76173}
\definecolor{hc218}{HTML}{F0DCD4}
\definecolor{hf218}{HTML}{ECCDCA}
\definecolor{hg218}{rgb}{0.76063,0.76063,0.76063}
\definecolor{hc219}{HTML}{F0DCD4}
\definecolor{hf219}{HTML}{ECCDCA}
\definecolor{hg219}{rgb}{0.75953,0.75953,0.75953}
\definecolor{hc220}{HTML}{F0DCD4}
\definecolor{hf220}{HTML}{ECCDCA}
\definecolor{hg220}{rgb}{0.75843,0.75843,0.75843}
\definecolor{hc221}{HTML}{EFDBD4}
\definecolor{hf221}{HTML}{ECCDC9}
\definecolor{hg221}{rgb}{0.75733,0.75733,0.75733}
\definecolor{hc222}{HTML}{EFDBD4}
\definecolor{hf222}{HTML}{ECCDC9}
\definecolor{hg222}{rgb}{0.75624,0.75624,0.75624}
\definecolor{hc223}{HTML}{EFDBD4}
\definecolor{hf223}{HTML}{ECCCC9}
\definecolor{hg223}{rgb}{0.75514,0.75514,0.75514}
\definecolor{hc224}{HTML}{EFDBD4}
\definecolor{hf224}{HTML}{ECCCC9}
\definecolor{hg224}{rgb}{0.75404,0.75404,0.75404}
\definecolor{hc225}{HTML}{EFDBD4}
\definecolor{hf225}{HTML}{ECCCC9}
\definecolor{hg225}{rgb}{0.75294,0.75294,0.75294}
\definecolor{hc226}{HTML}{EFDAD3}
\definecolor{hf226}{HTML}{ECCCC9}
\definecolor{hg226}{rgb}{0.75184,0.75184,0.75184}
\definecolor{hc227}{HTML}{EFDAD3}
\definecolor{hf227}{HTML}{ECCCC8}
\definecolor{hg227}{rgb}{0.75075,0.75075,0.75075}
\definecolor{hc228}{HTML}{EFDAD3}
\definecolor{hf228}{HTML}{EBCBC8}
\definecolor{hg228}{rgb}{0.74965,0.74965,0.74965}
\definecolor{hc229}{HTML}{EFDAD3}
\definecolor{hf229}{HTML}{EBCBC8}
\definecolor{hg229}{rgb}{0.74855,0.74855,0.74855}
\definecolor{hc230}{HTML}{EFD9D3}
\definecolor{hf230}{HTML}{EBCBC8}
\definecolor{hg230}{rgb}{0.74745,0.74745,0.74745}
\definecolor{hc231}{HTML}{EFD9D3}
\definecolor{hf231}{HTML}{EBCBC8}
\definecolor{hg231}{rgb}{0.74635,0.74635,0.74635}
\definecolor{hc232}{HTML}{EFD9D3}
\definecolor{hf232}{HTML}{EBCBC8}
\definecolor{hg232}{rgb}{0.74525,0.74525,0.74525}
\definecolor{hc233}{HTML}{EFD9D3}
\definecolor{hf233}{HTML}{EBCAC7}
\definecolor{hg233}{rgb}{0.74416,0.74416,0.74416}
\definecolor{hc234}{HTML}{EFD9D3}
\definecolor{hf234}{HTML}{EBCAC7}
\definecolor{hg234}{rgb}{0.74306,0.74306,0.74306}
\definecolor{hc235}{HTML}{EED8D3}
\definecolor{hf235}{HTML}{EBCAC7}
\definecolor{hg235}{rgb}{0.74196,0.74196,0.74196}
\definecolor{hc236}{HTML}{EED8D3}
\definecolor{hf236}{HTML}{EBCAC7}
\definecolor{hg236}{rgb}{0.74086,0.74086,0.74086}
\definecolor{hc237}{HTML}{EED8D3}
\definecolor{hf237}{HTML}{EBCAC7}
\definecolor{hg237}{rgb}{0.73976,0.73976,0.73976}
\definecolor{hc238}{HTML}{EED8D3}
\definecolor{hf238}{HTML}{EBC9C7}
\definecolor{hg238}{rgb}{0.73867,0.73867,0.73867}
\definecolor{hc239}{HTML}{EED8D3}
\definecolor{hf239}{HTML}{EAC9C7}
\definecolor{hg239}{rgb}{0.73757,0.73757,0.73757}
\definecolor{hc240}{HTML}{EED7D3}
\definecolor{hf240}{HTML}{EAC9C6}
\definecolor{hg240}{rgb}{0.73647,0.73647,0.73647}
\definecolor{hc241}{HTML}{EED7D3}
\definecolor{hf241}{HTML}{EAC9C6}
\definecolor{hg241}{rgb}{0.73537,0.73537,0.73537}
\definecolor{hc242}{HTML}{EED7D3}
\definecolor{hf242}{HTML}{EAC9C6}
\definecolor{hg242}{rgb}{0.73427,0.73427,0.73427}
\definecolor{hc243}{HTML}{EED7D3}
\definecolor{hf243}{HTML}{EAC8C6}
\definecolor{hg243}{rgb}{0.73318,0.73318,0.73318}
\definecolor{hc244}{HTML}{EED6D3}
\definecolor{hf244}{HTML}{EAC8C6}
\definecolor{hg244}{rgb}{0.73208,0.73208,0.73208}
\definecolor{hc245}{HTML}{EED6D3}
\definecolor{hf245}{HTML}{EAC8C6}
\definecolor{hg245}{rgb}{0.73098,0.73098,0.73098}
\definecolor{hc246}{HTML}{EED6D3}
\definecolor{hf246}{HTML}{EAC8C5}
\definecolor{hg246}{rgb}{0.72988,0.72988,0.72988}
\definecolor{hc247}{HTML}{EED6D3}
\definecolor{hf247}{HTML}{EAC8C5}
\definecolor{hg247}{rgb}{0.72878,0.72878,0.72878}
\definecolor{hc248}{HTML}{EED6D3}
\definecolor{hf248}{HTML}{EAC7C5}
\definecolor{hg248}{rgb}{0.72769,0.72769,0.72769}
\definecolor{hc249}{HTML}{EDD5D3}
\definecolor{hf249}{HTML}{EAC7C5}
\definecolor{hg249}{rgb}{0.72659,0.72659,0.72659}
\definecolor{hc250}{HTML}{EDD5D3}
\definecolor{hf250}{HTML}{E9C7C5}
\definecolor{hg250}{rgb}{0.72549,0.72549,0.72549}
\definecolor{hc251}{HTML}{EDD5D3}
\definecolor{hf251}{HTML}{E9C7C5}
\definecolor{hg251}{rgb}{0.72439,0.72439,0.72439}
\definecolor{hc252}{HTML}{EDD5D3}
\definecolor{hf252}{HTML}{E9C7C4}
\definecolor{hg252}{rgb}{0.72329,0.72329,0.72329}
\definecolor{hc253}{HTML}{EDD4D3}
\definecolor{hf253}{HTML}{E9C6C4}
\definecolor{hg253}{rgb}{0.72220,0.72220,0.72220}
\definecolor{hc254}{HTML}{EDD4D3}
\definecolor{hf254}{HTML}{E9C6C4}
\definecolor{hg254}{rgb}{0.72110,0.72110,0.72110}
\definecolor{hc255}{HTML}{EDD4D3}
\definecolor{hf255}{HTML}{E9C6C4}
\definecolor{hg255}{rgb}{0.72000,0.72000,0.72000}

\definecolor{rk000}{HTML}{A8C992}
\definecolor{rk001}{HTML}{A9CA93}
\definecolor{rk002}{HTML}{AACA94}
\definecolor{rk003}{HTML}{ABCB95}
\definecolor{rk004}{HTML}{ADCB95}
\definecolor{rk005}{HTML}{AECC96}
\definecolor{rk006}{HTML}{AFCC97}
\definecolor{rk007}{HTML}{B0CD98}
\definecolor{rk008}{HTML}{B1CD99}
\definecolor{rk009}{HTML}{B2CE9A}
\definecolor{rk010}{HTML}{B3CE9A}
\definecolor{rk011}{HTML}{B5CF9B}
\definecolor{rk012}{HTML}{B6CF9C}
\definecolor{rk013}{HTML}{B7D09D}
\definecolor{rk014}{HTML}{B8D19E}
\definecolor{rk015}{HTML}{B9D19F}
\definecolor{rk016}{HTML}{BAD29F}
\definecolor{rk017}{HTML}{BCD2A1}
\definecolor{rk018}{HTML}{BED4A2}
\definecolor{rk019}{HTML}{C1D5A4}
\definecolor{rk020}{HTML}{C3D6A6}
\definecolor{rk021}{HTML}{C5D7A8}
\definecolor{rk022}{HTML}{C8D8A9}
\definecolor{rk023}{HTML}{CADAAB}
\definecolor{rk024}{HTML}{CDDBAD}
\definecolor{rk025}{HTML}{CFDCAE}
\definecolor{rk026}{HTML}{D1DDB0}
\definecolor{rk027}{HTML}{D4DEB2}
\definecolor{rk028}{HTML}{D6E0B4}
\definecolor{rk029}{HTML}{D9E1B5}
\definecolor{rk030}{HTML}{DBE2B7}
\definecolor{rk031}{HTML}{DDE3B9}
\definecolor{rk032}{HTML}{E0E4BB}
\definecolor{rk033}{HTML}{E2E6BC}
\definecolor{rk034}{HTML}{E4E6BE}
\definecolor{rk035}{HTML}{E6E7BF}
\definecolor{rk036}{HTML}{E7E8C0}
\definecolor{rk037}{HTML}{E9E8C1}
\definecolor{rk038}{HTML}{EAE9C2}
\definecolor{rk039}{HTML}{ECE9C3}
\definecolor{rk040}{HTML}{EDEAC4}
\definecolor{rk041}{HTML}{EFEBC5}
\definecolor{rk042}{HTML}{F1EBC6}
\definecolor{rk043}{HTML}{F2ECC7}
\definecolor{rk044}{HTML}{F4ECC9}
\definecolor{rk045}{HTML}{F5EDCA}
\definecolor{rk046}{HTML}{F7EECB}
\definecolor{rk047}{HTML}{F8EECC}
\definecolor{rk048}{HTML}{FAEFCD}
\definecolor{rk049}{HTML}{FBEFCE}
\definecolor{rk050}{HTML}{FDF0CF}
\definecolor{rk051}{HTML}{FDF0CF}
\definecolor{rk052}{HTML}{FDEFCF}
\definecolor{rk053}{HTML}{FDEFCE}
\definecolor{rk054}{HTML}{FDEECE}
\definecolor{rk055}{HTML}{FDEECE}
\definecolor{rk056}{HTML}{FDEDCE}
\definecolor{rk057}{HTML}{FDEDCE}
\definecolor{rk058}{HTML}{FDECCE}
\definecolor{rk059}{HTML}{FEECCD}
\definecolor{rk060}{HTML}{FEEBCD}
\definecolor{rk061}{HTML}{FEEBCD}
\definecolor{rk062}{HTML}{FEEACD}
\definecolor{rk063}{HTML}{FEEACD}
\definecolor{rk064}{HTML}{FEE9CC}
\definecolor{rk065}{HTML}{FEE9CC}
\definecolor{rk066}{HTML}{FEE8CC}
\definecolor{rk067}{HTML}{FEE8CC}
\definecolor{rk068}{HTML}{FEE7CC}
\definecolor{rk069}{HTML}{FEE6CB}
\definecolor{rk070}{HTML}{FEE6CB}
\definecolor{rk071}{HTML}{FDE5CA}
\definecolor{rk072}{HTML}{FDE4CA}
\definecolor{rk073}{HTML}{FDE3CA}
\definecolor{rk074}{HTML}{FDE3C9}
\definecolor{rk075}{HTML}{FDE2C9}
\definecolor{rk076}{HTML}{FDE1C9}
\definecolor{rk077}{HTML}{FDE1C8}
\definecolor{rk078}{HTML}{FDE0C8}
\definecolor{rk079}{HTML}{FDDFC8}
\definecolor{rk080}{HTML}{FCDEC7}
\definecolor{rk081}{HTML}{FCDEC7}
\definecolor{rk082}{HTML}{FCDDC6}
\definecolor{rk083}{HTML}{FCDCC6}
\definecolor{rk084}{HTML}{FBDBC5}
\definecolor{rk085}{HTML}{FBD9C4}
\definecolor{rk086}{HTML}{FAD8C3}
\definecolor{rk087}{HTML}{F9D6C2}
\definecolor{rk088}{HTML}{F8D4C1}
\definecolor{rk089}{HTML}{F7D2C0}
\definecolor{rk090}{HTML}{F6D1BF}
\definecolor{rk091}{HTML}{F6CFBE}
\definecolor{rk092}{HTML}{F5CDBD}
\definecolor{rk093}{HTML}{F4CCBC}
\definecolor{rk094}{HTML}{F3CABB}
\definecolor{rk095}{HTML}{F2C8BA}
\definecolor{rk096}{HTML}{F1C7B9}
\definecolor{rk097}{HTML}{F1C5B8}
\definecolor{rk098}{HTML}{F0C3B7}
\definecolor{rk099}{HTML}{EFC2B6}
\definecolor{rk100}{HTML}{EEC0B5}

\newlength{\hmLeft}
\newlength{\hmRight}
\newlength{\hmBadge}
\newlength{\hmThird}
\newcommand{\hmSamples}[6]{%
	\def\hmCompact{0}\def\hmLeftSample{#1}\def\hmRightSample{#2}\def\hmBadgeSample{#3}%
	\def\hmTripleOne{#4}\def\hmTripleTwo{#5}\def\hmTripleThree{#6}%
}
\hmSamples{0.00}{0.00}{}{0.00}{0.00}{0.00}
\newcommand{\hmTightRules}{%
	\setlength{\aboverulesep}{0pt}%
	\setlength{\belowrulesep}{0pt}%
}
\newcommand{\hmImagePad}[1]{%
	\raisebox{0pt}[\dimexpr\height+0.1mm\relax][\dimexpr\depth+0.7mm\relax]{#1}%
}
\newcommand{\hmPair}[3]{%
	\begingroup
	\settowidth{\hmLeft}{\hmLeftSample}%
	\settowidth{\hmRight}{\hmRightSample}%
	\ifx\hmBadgeSample\empty\setlength{\hmBadge}{0pt}\else
		\setlength{\fboxsep}{0.4pt}%
		\settowidth{\hmBadge}{\textsuperscript{\colorbox{white}{\hmBadgeSample}}}%
	\fi
	\makebox[\hmLeft][r]{#1}/\makebox[\hmRight][l]{#2}%
	\ifnum\hmCompact=1\relax
		\def\hmThisBadge{#3}%
		\ifx\hmThisBadge\empty\else
			\makebox[0pt][r]{\raisebox{1.1ex}{#3}}%
		\fi
	\else
		\makebox[\hmBadge][l]{#3}%
	\fi
	\endgroup
}
\newcommand{\hmTriple}[3]{%
	\begingroup
	\settowidth{\hmLeft}{\hmTripleOne}%
	\settowidth{\hmRight}{\hmTripleTwo}%
	\settowidth{\hmThird}{\hmTripleThree}%
	\makebox[\hmLeft][r]{#1}/\makebox[\hmRight][r]{#2}/\makebox[\hmThird][l]{#3}%
	\endgroup
}
\newcommand{\hmFail}[2]{%
	\begingroup\setlength{\fboxsep}{0.4pt}%
	\raisebox{0pt}[\dimexpr\height+0.4pt\relax]{\textsuperscript{\colorbox{hf#1}{#2}}}\endgroup
}

\newcommand{\hmSci}[2]{\ensuremath{#1{\times}10^{#2}}}

\makeatletter
\IfPackageAtLeastTF{lineno}{2026/02/11}{%
	\IfPackageAtLeastTF{lineno}{2026/03/08}{}{%
		\IfFormatAtLeastTF{2025-06-01}{%
			\RemoveFromHook{build/column/before}[lineno]
			\AddToHook{build/column/after}[calibration-lineno-compat]{%
				\setbox\@outputbox\vbox to\ht\@outputbox{%
					\boxmaxdepth\@maxdepth
					\protected@write\@auxout{}{%
						\string\def\string\@LN@column{\if@firstcolumn1\else2\fi}%
					}%
					\unvbox\@outputbox
				}%
			}%
		}{}%
	}%
}{}%
\makeatother
\usepackage{csquotes}
\usepackage{tikz}
\usetikzlibrary{arrows.meta,positioning,fit}
\newcommand{\sphere}{\mathbb{S}^{2}}

\newcommand{\R}{\mathbb{R}}
\newcommand{\norm}[1]{\left\lVert#1\right\rVert}

\renewcommand{\paragraph}[1]{\vspace{.5em}\noindent\textbf{#1}}
\makeatletter
\renewcommand{\@makefntext}[1]{%
	\setlength{\parindent}{0pt}%
	\leftskip=1.35em\relax
	\noindent\llap{\@makefnmark\hspace{.28em}}#1}
\makeatother

\definecolor{cvprblue}{rgb}{0.21,0.49,0.74}
\usepackage[pagebackref,breaklinks,colorlinks,allcolors=cvprblue]{hyperref}
\usepackage[svgnames]{xcolor}
\def\confName{CVPR}
\def\confYear{2027}
\newcommand{\RayCalPlainTitle}{RayCal: Calibrating Generic Ray Models for Any Camera from Video in the Wild}
\hypersetup{pdftitle={\RayCalPlainTitle}}
\title{\RayCalPlainTitle}

\makeatletter
\g@addto@macro\@title{\texorpdfstring{\par\vspace{5pt}{\fontsize{12.5}{15}\rmfamily\bfseries\selectfont\href{https://ray-cal.github.io/}{ray-cal.github.io}}\par\vspace{-15pt}}{}}
\makeatother
\newcommand{\authorhomepage}[2]{{\hypersetup{urlcolor=black}\href{#1}{#2}}}
\author{%
	\authorhomepage{https://tomnotch.com/}{Mukai Yu}\thanks{Equal contribution.}\kern0.45em$^{1}$\quad
	\authorhomepage{https://edgarfx.github.io/}{Xiang Fei}\footnotemark[1]\kern0.45em\thanks{Project lead and corresponding author.}\kern0.45em$^{1}$\quad
	\authorhomepage{https://www.linkedin.com/in/anton-wietzke-82ab98185}{Anton Wietzke}$^{2}$\\
	\authorhomepage{http://www.wangwenshan.com/}{Wenshan Wang}$^{1}$\quad \authorhomepage{https://www.laszlojeni.com/}{L\'aszl\'o A. Jeni}$^{1}$\quad \authorhomepage{https://theairlab.org/team/sebastian/}{Sebastian Scherer}$^{1}$\\
	$^{1}$\authorhomepage{https://www.ri.cmu.edu/}{Carnegie Mellon University, Robotics Institute} $^{2}$\authorhomepage{https://starlife.ai/}{Starlife Technologies, Inc.}
}

\makeatletter
\let\teaser@textbottom\@textbottom
\def\@textbottom{%
  \ifnum\c@page=1\relax
    \vskip\z@\@plus .0001fil
  \else
    \teaser@textbottom
  \fi
}
\apptocmd{\@maketitle}{
\par\vspace{-26pt}\noindent
\begin{minipage}{\textwidth}
	\centering
	\includegraphics[width=\linewidth]{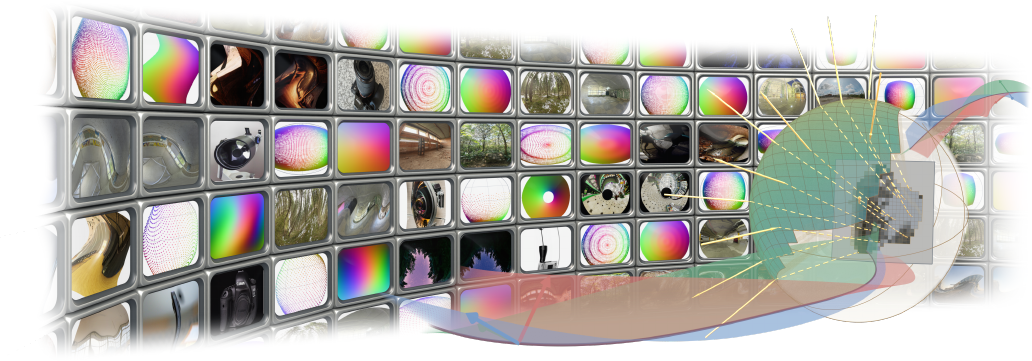}
	\captionof{figure}{\textbf{RayCal.} A target-free framework that calibrates a generic ray model for any camera from arbitrary video, with no distortion assumptions or camera motion restrictions. RayCal recovers a continuous, invertible ray map; \textcolor{Dandelion}{light rays} can therefore enter and exit the camera at continuous locations with well-defined coordinates in the imaging plane.}
	\label{fig:teaser}
\end{minipage}
\par\vspace{12pt}
}{}{\PackageError{teaser}{Could not attach teaser to title}{}}
\makeatother
\begin{document}
\maketitle
\suppressfloats[t]
\makeatletter
\newskip\mainSavedFloatTop
\mainSavedFloatTop=\@fptop
\@fptop=0pt
\makeatother
\begin{abstract}
	We present RayCal, a target-free calibration framework that recovers any central camera's ray map from tens of video frames without restricting the camera motion.
	Instead of a parametric lens model, the ray map is a continuous pixel-to-ray mapping that accommodates arbitrary smooth, invertible distortion.
	RayCal jointly optimizes the ray map, camera poses, and 3D landmarks from pretrained dense correspondences.
	Such matchers degrade under strong distortion, yet removing the distortion requires the calibration itself.
	Our key insight is that tracking and calibration can improve each other from an imperfect start: Progressive Retracking resamples the video through the current ray map into less distorted pinhole views, where the matcher tracks more accurately, and the new tracks in turn refine the ray map.
	Within the optimization, Iterative Track Admission likewise re-tests previously rejected tracks as the geometry improves.
	We also provide support maps that show where the calibration is well constrained and where more observations would help.
	Across various cameras, including pinhole, fisheye, panoramic, and catadioptric cameras under highly complex distortion, RayCal reaches mean angular errors as low as $0.02^\circ$ and reduces error by up to an order of magnitude over state-of-the-art baselines. 
\end{abstract}

\section{Introduction}
\label{sec:introduction}
Camera calibration maps image coordinates to viewing directions, providing the geometry needed for 3D vision.
Target-based methods require capturing a checkerboard or another known pattern~\cite{zhang2000calibration,furgale2013unified} carefully so that it covers the whole image, whereas \emph{target-free} calibration, also called self-calibration~\cite{kannalaSelfcalibrationCentralCameras2009}, uses in-the-wild video.
Methods also differ in how they represent the pixel-to-ray mapping.
\emph{Parametric models} use a predefined function with a few parameters~\cite{zhang2000calibration,fitzgibbon2001simultaneous,kannala2006generic,geyer2000unifying,mei2007single,scaramuzza2006toolbox,khomutenko2016enhanced,usenko2018double}, and a function that cannot represent the actual distortion limits calibration accuracy~\cite{schopsWhyHaving100002020}.
\emph{Generic ray models}, also called non-parametric or dense ray models, avoid this restriction by directly assigning an independent viewing ray to each pixel~\cite{grossbergRaxelImagingModel2005,sturmGenericConceptCamera2004}.
This flexibility supports any camera geometry without assuming a projection model.

\begin{figure*}[t]
	\centering
	\includegraphics[width=\textwidth]{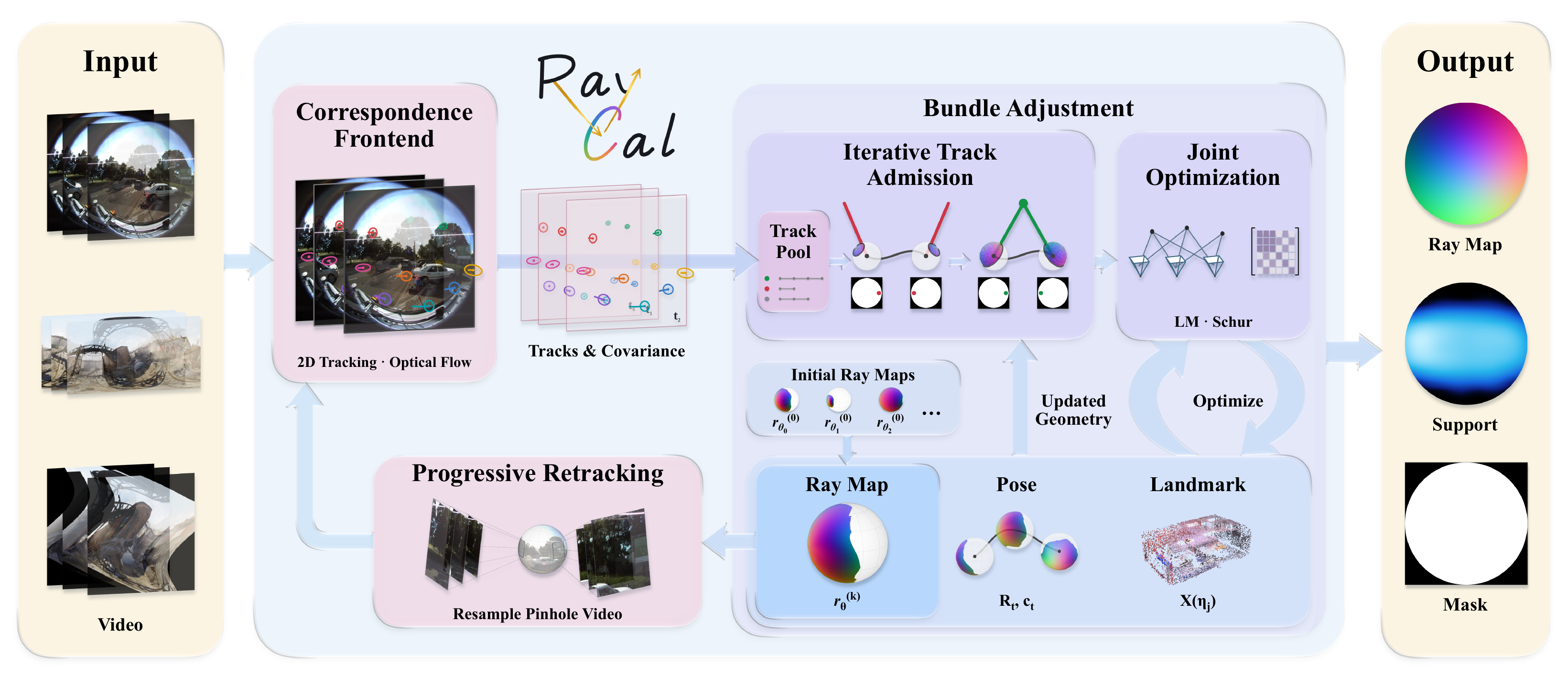}
	\caption{\textbf{RayCal.} A pretrained correspondence frontend tracks the input video, and bundle adjustment jointly recovers the ray map, camera poses, and 3D landmarks. In the inner loop, Iterative Track Admission re-tests pending tracks against the updated geometry, and joint optimization refines the geometry with the admitted tracks. In the outer loop, Progressive Retracking resamples the video into pinhole views through the current ray map and feeds new tracks back to the frontend. Iterating both loops jointly improves the tracks and the ray map, supporting highly complex distortion and wide fields of view.}
	\label{fig:pipeline}
\end{figure*}

Calibrating generic ray models without a target, however, faces two main challenges.
First, every pixel's ray is a free parameter, so the model needs accurate correspondences covering the whole image; target-based generic calibration uses over 1,000 images for this purpose~\cite{schopsWhyHaving100002020}.
Yet correspondence quality degrades in challenging scenes, such as weak texture, low light, or repetitive structures, and under strong distortion, which is most severe toward the image boundary of large-FoV cameras.
Second, a calibration is only useful if one knows how far to trust it.
Target-based methods can check their result against the known pattern, but target-free calibration has no such reference.
For a generic ray model, this is particularly critical: its rays in different regions are constrained by different parts of the video, so a calibration can be accurate in some regions and unreliable in others.

Existing target-free methods sidestep these challenges by restricting the problem to special cases: they constrain the camera model or the motion, or rely on learned priors.
Traditional methods assume a parametric or radially symmetric camera model~\cite{kannalaSelfcalibrationCentralCameras2009,sinitsyn2025prada,wangStructureFromMotionNonParametricCamera2025}, or keep the ray model generic but require restricted motion, such as pure rotations or translations~\cite{nisterNonparametricSelfcalibration2005,ramalingamGenericSelfcalibrationCentral2010,espunyGlobalSelfcalibrationCentral2013}.
These methods make simplified geometric assumptions and fail for cameras or videos that violate them, and they still rely on reliable correspondences, which are difficult to obtain outside controlled settings.
End-to-end methods instead predict calibration directly from images or video~\cite{bogdan2018deepcalib,zhu2023wildcamera,jin_perspective_2023,veicht_geocalib_2024,tirado-garinAnyCalibOnManifoldLearning2025,li2026calibanyview,piccinelliUniK3DUniversalCamera2025}, but they are inaccurate and generalize poorly to unseen cameras and distortions.

We propose RayCal for the general, superset problem: calibrating any central camera with unknown distortion from in-the-wild video, without a calibration target and prescribed motions.
Recent dense matchers and point trackers~\cite{edstedt2026romav2,zhangUFMSimplePath2026,karaev2025cotracker3,leeMVRoMaPairwiseMatching2026} provide exactly what generic ray models need: accurate correspondences that cover the whole image, even in visually challenging scenes where sparse geometric features fail. This motivates us to utilize dense matchers for the calibration of generic ray models.
However, these matchers work best on pinhole images and degrade under strong distortion (\cref{fig:retracking}).
Tracking and calibration thus form a chicken-and-egg problem: removing the distortion enables more accurate tracking, but removing it requires the calibration, which in turn requires accurate tracks.
Our key insight is that neither has to be accurate at the start: beginning from an imperfect estimate, tracking and calibration can improve each other step by step.
\emph{Progressive Retracking} realizes this idea.
Using the current ray map, we resample each frame into less distorted views, which produces more accurate tracks; the resulting tracks refine the ray map, which yields less distorted views and better tracks in the next round.

A similar insight applies inside the optimization. An inaccurate ray map can also reject correct tracks: under the current geometry, they may triangulate behind the cameras and fail the admission test.
\emph{Iterative Track Admission (ITA)} keeps such tracks pending and re-tests them as the geometry improves, admitting them once they pass. Progressive Retracking acquires new tracks through the frontend, while ITA recovers existing tracks in the backend (Fig. 2), jointly improving the tracks and the ray map in tandem.

To assess calibration quality without ground truth, RayCal reports a per-pixel \emph{support} map that aggregates observations admitted by the backend after matcher-uncertainty and geometric checks, accounting for their influence on nearby ray estimates.
Error tends to be higher where support is low (\cref{fig:support}), so the map indicates which rays to trust and where additional observations would improve the calibration.

Our main contributions are:
\begin{itemize}
	\item \textbf{Target-free calibration of generic ray models.} RayCal calibrates any central camera with unknown distortion, without a calibration target, a prescribed camera model, or restrictions on camera motion. It needs only tens of images rather than the 1,000 or more images typically used in target-based generic calibration.
	\item \textbf{Geometry-guided correspondence feedback.} Progressive Retracking and Iterative Track Admission gradually improve track quality and ray map accuracy, each benefiting from the other.
	\item \textbf{Support maps reflecting calibration quality.} Our support map reflects local calibration quality without ground truth and identifies regions that need more observations.
	\item \textbf{Accurate calibration across camera families.} Across pinhole, fisheye, ERP, and catadioptric cameras with highly complex distortion, RayCal reaches mean angular errors as low as $0.02^\circ$ and reduces mean error by up to an order of magnitude over the best baseline.
\end{itemize}

\setcounter{dbltopnumber}{1}
\setcounter{topnumber}{1}
\section{Related Work}
\label{sec:related-work}

\paragraph{Camera Model Parameterization.}
Parametric models represent camera projection and distortion with predefined functions~\cite{brown1966decentering,zhang2000calibration,fitzgibbon2001simultaneous,kannala2006generic,geyer2000unifying,mei2007single,khomutenko2016enhanced,usenko2018double,scaramuzza2006toolbox}, limiting their accuracy when the camera does not fit the model.
Generic ray models directly associate pixels with rays~\cite{grossbergRaxelImagingModel2005,sturmGenericConceptCamera2004,ramalingamUnifyingModelCamera2017}; spline interpolation~\cite{rosebrockGenericCameraCalibration2012,schopsWhyHaving100002020} and neural lens modeling~\cite{xianNeuralLensModeling2023} provide continuous mappings.
Sch\"ops \etal~\cite{schopsWhyHaving100002020} show that generic models improve accuracy over parametric models, with similar accuracy for central and non-central variants.
We adopt a continuous central ray map on the unit sphere, whose depth-independent rays let us resample frames into virtual views.

\paragraph{Target-Based Calibration.}
Target-based methods use known patterns such as checkerboards, usually with a user-selected parametric model~\cite{zhang2000calibration,furgale2013unified}.
Generic ray models can also be calibrated from such targets~\cite{ramalingam2005complete,rosebrockGenericCameraCalibration2012,schopsWhyHaving100002020}, but require dense observations.
Sch\"ops \etal~\cite{schopsWhyHaving100002020} use over 2,000 target images for several cameras.
Obtaining sufficient target coverage is difficult for wide-FoV cameras, and these methods cannot calibrate from in-the-wild video without a target.

\paragraph{Target-Free Calibration.}
Traditional geometric methods estimate parametric models from general motion~\cite{schonberger2016sfm,kannalaSelfcalibrationCentralCameras2009,sinitsyn2025prada,wangStructureFromMotionNonParametricCamera2025}, or generic ray models from restricted motion~\cite{nisterNonparametricSelfcalibration2005,ramalingamGenericSelfcalibrationCentral2010,espunyGlobalSelfcalibrationCentral2013}.
End-to-end methods predict camera parameters or dense geometry from images~\cite{bogdan2018deepcalib,zhu2023wildcamera,jin_perspective_2023,veicht_geocalib_2024,tirado-garinAnyCalibOnManifoldLearning2025,li2026calibanyview,piccinelliUniK3DUniversalCamera2025}, but have limited accuracy and generalizability beyond their training distribution.
Self-supervised methods also estimate camera parameters~\cite{fang2022selfcalib} or per-pixel rays~\cite{vasiljevic2020nrs} through depth and motion learning.
Hybrid methods combine learning with geometric optimization: DroidCalib uses a parametric camera in learned SLAM~\cite{hagemann2023droidcalib}, while SC-NeRF augments a parametric camera with ray residuals in a neural radiance field~\cite{jeong2021scnerf}.
RayCal optimizes a generic ray model from pretrained correspondences, without prescribed motion or camera family.

\section{Method}
\label{sec:method}
We jointly estimate a ray map, camera poses, and 3D landmarks from video (\cref{fig:pipeline}).

\subsection{Ray Representation}
\label{sec:ray-map}
\paragraph{Camera Geometry.}
For a 2D sensor domain $D$ with local pixel coordinates in $\R^2$, define
\begin{equation}
	r_\theta:D\longrightarrow\sphere,\qquad
	\Omega_\theta=r_\theta(D).
	\label{eq:camera}
\end{equation}
The continuous ray map assigns a unit viewing direction to every valid image coordinate, including non-integer pixels; $\Omega_\theta$ is its footprint on the sphere.
Let $R_t$ be the world-to-camera rotation, $c_t$ the camera center, and $X_j$ a static 3D landmark.
Every noiseless observation $p_{tj}$ satisfies
\begin{equation}
	R_t(X_j-c_t)=\lambda_{tj}r_\theta(p_{tj}),\qquad\lambda_{tj}>0,
	\label{eq:viewing-ray}
\end{equation}
where $\lambda_{tj}$ is the landmark distance to the camera center.

\paragraph{Geometric Admissibility.}
\label{sec:parameterization}
For a central camera, $r_\theta:D\to\Omega_\theta$ must be a \emph{homeomorphism}: a continuous bijection with a continuous inverse.
This excludes overlapping image regions on the sphere and makes projection the unique inverse $\pi_\theta=r_\theta^{-1}$.
Within the valid image domain, we require continuous differentiability and a nondegenerate derivative:
\begin{equation}
	J_\theta(p)=\frac{\partial r_\theta(p)}{\partial p},\qquad
	\det\!\bigl(J_\theta(p)^\top J_\theta(p)\bigr)>0.
	\label{eq:regularity}
\end{equation}
These conditions constrain deformation to preserve continuity, avoid folds and overlaps, and keep projection locally regular.\footnote{Panoramic boundary conventions are given in \cref{sec:supp-reference-bspline}.}

\begin{table}[t]
	\centering\footnotesize
	\setlength{\tabcolsep}{3pt}
	\renewcommand{\arraystretch}{1.0}
	\newlength{\representationnamewidth}
	\settowidth{\representationnamewidth}{Spherical Harmonics}
	\begin{tabular}{@{}>{\raggedright\arraybackslash}m{\representationnamewidth}m{18.6mm}>{\raggedright\arraybackslash}m{\dimexpr\columnwidth-\representationnamewidth-18.6mm-4\tabcolsep\relax}@{}}
		\toprule
		Representation      & Structure                              & Spatial Coupling                                                     \\
		\midrule
		Independent Rays    & \input{fig/representation-independent} & Independently parameterized; no neighbor coupling.                   \\
		B-Spline            & \input{fig/representation-bspline}     & Compact basis support; limited-range neighbor coupling.              \\
		Spherical Harmonics & \input{fig/representation-sh}          & Global basis support; global coupling.                               \\
		Neural              & \input{fig/representation-neural}      & Global, weight-dependent support; complicated, non-trivial coupling. \\
		\bottomrule
	\end{tabular}
	\caption{\textbf{Spatial Coupling of Various Ray Representations.} \textcolor{gray}{Gray}: original; \textcolor{blue}{blue}: updated direction; \textcolor{orange}{orange}: propagated coupling. Independent Rays is the most flexible and trivial model, but it needs reliable tracks at every pixel, which is hard to satisfy in practice; Spherical Harmonics and Neural maps instead couple rays across the whole image, leading to complex track-ray relationship. We use a cubic B-spline on a regular control grid, whose compact support couples rays but only within a limited neighborhood, so each observation constrains nearby rays.}
	\label{tab:representation-properties}
\end{table}

A suitable ray-map function must represent unknown distortion continuously and propagate observation constraints to unobserved pixels.
\cref{tab:representation-properties} compares how common representations couple ray directions.
We choose B-splines~\cite{schopsWhyHaving100002020}: shared controls provide local, quantifiable influence through their basis weights, so observations need not cover every pixel individually.
Sampled geometric constraints preserve local orientation and non-collapse.\footnote{The spline construction and fold checks are in \cref{sec:supp-representation,sec:supp-validity}.}
A common rotation $r'_\theta=Qr_\theta$, $R'_t=QR_t$ leaves \cref{eq:viewing-ray} unchanged.
We fix this camera-axis rotation gauge with a shared camera frame and use a proper-rotation alignment for evaluation.

\paragraph{Effective Support.}
\label{sec:support}
We measure the observations contributing to each ray estimate to assess local calibration quality without ground truth.
Only observations from tracks actually admitted to the backend contribute to support.
Let $G\subset D$ be the valid discrete pixels, and let $n_p$ count these observations assigned to their nearest integer pixel $p$ across all frames.
%
Direct counts $n_p$ ignore that an observation also constrains neighboring rays through shared spline controls.
With the nonnegative B-spline weights $w_k(p)$, effective support is
\begin{equation}
	m_k=\sum_{i\in\mathcal O_{\mathrm{ret}}}w_k(\hat p_i),\qquad
	s_{\mathrm{eff}}(p)=\sum_k w_k(p)m_k,
	\label{eq:effective-support}
\end{equation}
where $\hat p_i$ is the pixel of admitted observation $i\in\mathcal O_{\mathrm{ret}}$.
Each observation thus distributes its weight among its active controls, and a pixel receives support from all observations sharing those controls, so $s_{\mathrm{eff}}(p)$ can be positive even where $n_p=0$.\footnote{The support calculation is detailed in \cref{sec:supp-support}.}
Support provides an \emph{a posteriori} indicator of local calibration quality: after calibration, it identifies regions needing more observations (\cref{fig:support}).

\subsection{Correspondence Frontend}
\label{sec:tracks}
We leverage pretrained RoMa v2~\cite{edstedt2026romav2} to obtain persistent pixel tracks $\{(t,j,\hat p_{tj})\}$ and their covariances $\Sigma_{tj}$ in original image coordinates.
Other dense matchers or point trackers can supply the same interface.\footnote{Alternative track sources are listed in \cref{sec:supp-settings}.}
These original-image tracks let the backend screen candidate ray maps and estimate a first calibration. Under strong distortion, however, the matcher can miss or mislocalize features across large parts of the image. We use this first calibration to revisit those regions rather than treating the initial tracks as final.

\ifdefined\retrackingkeywidth\else
	\newlength{\retrackingkeywidth}\newlength{\retrackingcapwidth}\newlength{\retrackingcapheight}\newsavebox{\retrackingkeybox}\newsavebox{\retrackingcapbox}
\fi
\begin{figure*}[t]
	\centering
	\includegraphics[width=\textwidth]{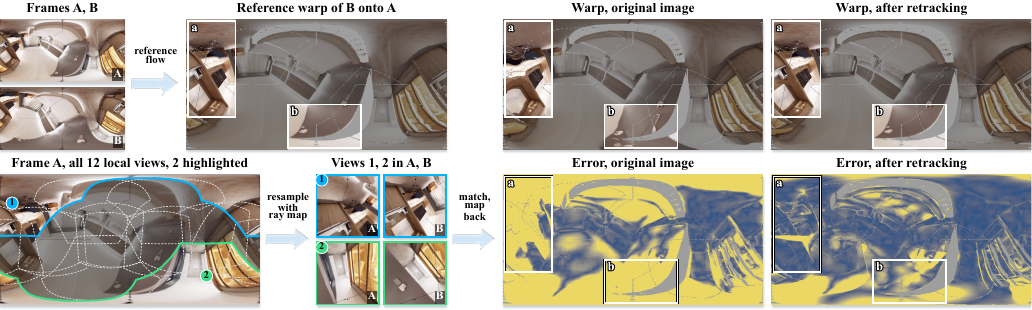}\par\smallskip
	\newcommand{\retrackingcaption}{\textbf{Progressive Retracking on a Rotated Panoramic Camera.} A matcher applied to the original distorted image yields inaccurate correspondences where distortion is the strongest. Progressive Retracking uses the current ray map to resample each frame into pinhole views (bottom left: the 12 views of frame A, 2 highlighted), matches these views across frames (bottom middle), and maps the new tracks back to the original pixels. Example on a rotated panorama: the top row shows the reference warp of frame B onto A and the warps obtained from matches in the original image and after retracking; the bottom right shows their angular errors (legend on the left). At the image seam (a) and near the pole (b), where matching in the original image is inaccurate, the median error in the pinhole views falls from $5.5^\circ$ to $0.06^\circ$ and from $15^\circ$ to $0.33^\circ$.}%
	\sbox{\retrackingkeybox}{\includegraphics{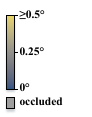}}%
	\setlength{\retrackingkeywidth}{\wd\retrackingkeybox}%
	\newcommand{\retrackingtrial}{%
		\setlength{\retrackingcapwidth}{\dimexpr\textwidth-\retrackingkeywidth-0.8em\relax}%
		\sbox{\retrackingcapbox}{\begin{minipage}[c]{\retrackingcapwidth}\setlength{\abovecaptionskip}{0pt}\setlength{\belowcaptionskip}{0pt}\caption{\retrackingcaption}\end{minipage}}%
		\addtocounter{figure}{-1}%
		\setlength{\retrackingcapheight}{\dimexpr\ht\retrackingcapbox+\dp\retrackingcapbox\relax}%
		\setlength{\retrackingkeywidth}{\numexpr\wd\retrackingkeybox*\retrackingcapheight/\dimexpr\ht\retrackingkeybox+\dp\retrackingkeybox\relax\relax sp}%
	}%
	\retrackingtrial\retrackingtrial\retrackingtrial
	\setlength{\retrackingcapwidth}{\dimexpr\textwidth-\retrackingkeywidth-0.8em\relax}%
	\begin{minipage}[c]{\retrackingkeywidth}\includegraphics[height=\retrackingcapheight]{fig/retracking-key.pdf}\end{minipage}\hfill
	\begin{minipage}[c]{\retrackingcapwidth}
		\setlength{\abovecaptionskip}{0pt}\setlength{\belowcaptionskip}{0pt}%
		\caption{\retrackingcaption}
		\label{fig:retracking}%
	\end{minipage}
\end{figure*}

\paragraph{Progressive Retracking.}
\label{sec:retracking}
We use the current ray map to obtain new correspondences in virtual pinhole views (\cref{fig:pipeline}).
We adaptively select regions using effective support, track density, and correspondence quality, prioritizing regions with low support, few tracks, or poor matches.
We orient the views toward these regions so that the matcher sees them with less distortion.
We then map these tracks back to original pixel coordinates and optimize the geometry again.

Let $b$ be the ray map of a virtual pinhole camera, with $b(q)$ the unit viewing direction at pixel $q$, and let $Q_k$ rotate these directions into the original camera frame.
Resampling and backmapping use the same warp:
\begin{equation}
	w_{\theta,k}(q)=\pi_\theta(Q_kb(q)),
	\label{eq:retracking-warp}
\end{equation}
where the inverse is valid and lies in the source image.
All observations enter the backend in original pixel coordinates, including those obtained by retracking.
In \cref{fig:retracking}, the median and 90th-percentile (P90) correspondence angular errors fall from $0.75^\circ/16.5^\circ$ to $0.11^\circ/0.76^\circ$.\footnote{View layouts and covariance transport are given in \cref{sec:supp-screen-retrack}.}

\subsection{Optimization Backend}
\label{sec:objective}
\paragraph{Joint Optimization.}
Let $z$ contain camera poses, and 3D landmarks, and $d_{tj}=R_t(X_j-c_t)/\norm{X_j-c_t}$ be the predicted viewing direction.
We minimize a robust pixel-reprojection objective~\cite{triggsBundleAdjustmentModern2000}:
\begin{align}
	\min_{\theta,z}\; & \sum_{(t,j)\in\mathcal O_{\mathrm{ret}}}\rho\!\left(\norm{e_{tj}}^2\right)+\mathcal R(\theta,z),
	\label{eq:calibration-objective}                                                                                     \\
	e_{tj}={}         & L_{tj}^{-1}\bigl[\pi_\theta(d_{tj})-\hat p_{tj}\bigr],
	\label{eq:reprojection}
\end{align}
with fixed $\Sigma_{tj}=L_{tj}L_{tj}^\top$, regularization $\mathcal R$, and geometric admissibility as above.

\paragraph{Initial Ray Map Screening.}
\label{sec:ray-initialization}
Before the full solve, we use the original-image tracks to compare candidate ray maps spanning different fields of view. On bounded domains, we use equidistant maps with half-angles of $30^\circ,40^\circ,50^\circ,60^\circ,75^\circ,100^\circ,125^\circ$ and rectilinear maps with half-angles of $35^\circ,45^\circ,55^\circ$. For wrapped domains, we use cylindrical maps with edge latitudes of $90^\circ,70^\circ,50^\circ$. A $2{:}1$ raster can prompt a test for horizontal periodicity even when wrapping was not detected.

We refine each candidate for 30 iterations. Each admits tracks as they become triangulable, so candidates can be scored on different observations. We rank them by the data term in \cref{eq:calibration-objective}, excluding candidate-specific priors. If the runner-up scores at most 3 times the best, we continue both to 90 iterations and rank them again. The winning ray map, not a fixed lens model, initializes the full B-spline solve.

\paragraph{Ray Map Update.}
The ray map changes how a 3D landmark projects into every frame, so reprojection residuals jointly constrain its shape, the poses, and the landmarks~\cite{schopsWhyHaving100002020}.
At $p_{tj}=\pi_\theta(d_{tj})$, differentiating $r_\theta(p_{tj})=d_{tj}$ gives
\begin{equation}
	\delta e_{tj}=L_{tj}^{-1}J_\theta(p_{tj})^\dagger
	\bigl[\delta d_{tj}-D_\theta r_\theta(p_{tj})\,\delta\theta\bigr].
	\label{eq:ray-map-update}
\end{equation}
Here $J_\theta^\dagger$ is the local inverse differential on the sphere's tangent plane.
The residual can decrease through changes in scene geometry and motion, through changes in the viewing rays, or both.
For our B-spline map, camera gradients accumulate on shared local controls rather than independent pixel rays.
Updating 1 control thus changes a neighborhood of rays, including unobserved ones.
Spatial regularization controls how the map bends; geometric constraints separately retain local orientation and prevent sampled cells from collapsing or flipping.
We solve the joint objective using Levenberg-Marquardt with Schur elimination of landmarks.\footnote{The derivations and Schur solver are in \cref{sec:supp-likelihood,sec:supp-inverse,sec:supp-gauges,sec:supp-schur}.}

\paragraph{Iterative Track Admission (ITA).}
\label{sec:track-admission}
An inaccurate ray map can make a correct track fail triangulation, even though the image observations themselves are valid.
We retain these tracks and refit their landmarks under updated rays and poses, admitting them to joint optimization once triangulation becomes valid.
This extends the re-triangulation used in incremental SfM~\cite{schonberger2016sfm} to a camera whose ray map is itself being recovered.
ITA applies to changes in local distortion and pose as well as FoV.
For example, when the initial map underestimates the FoV, the rays assigned to a track can fail to produce a valid positive-range landmark.
In \cref{fig:pipeline}, the updated map expands the FoV, and the same pixel observations now triangulate and enter optimization.
The observations do not change; their geometric interpretation does.

\par\addvspace{8pt}\noindent
In tandem, ITA reuses existing tracks within a solve, while Progressive Retracking obtains new tracks between solves.

\renewcommand{\dbltopfraction}{0.85}\setcounter{dbltopnumber}{2}
\begingroup
\hmSamples{\textbf{0.02}}{\textbf{0.22}}{18}{}{}{}
\hmTightRules
\begin{table*}[t]
	\centering
	\footnotesize
	\setlength{\tabcolsep}{3pt}
	\newcommand{\baselinesbody}{%
		\toprule
		\multirow[c]{3}{*}[-\dimexpr\aboverulesep+\belowrulesep+\cmidrulewidth\relax]{Method} & \multicolumn{3}{c}{Real}          & \multicolumn{6}{c}{Synthetic}                                                                                                                                                                                                                                               \\
		\cmidrule(lr){2-4}\cmidrule(lr){5-10}
		& EuRoC~\cite{burri2016euroc}                             & TUM-VI~\cite{schubert2018tumvi}                        & KITTI-360~\cite{liao2023kitti360}                    & \multicolumn{3}{c}{TartanAir V2~\cite{wang2020tartanair,tartanairV2tools}}  & \multicolumn{3}{c}{Replica~\cite{straub2019replica}}                                                                                                                                              \\
		\cmidrule(lr){5-7}\cmidrule(lr){8-10}
		& Pinhole                           & Fisheye                       & Pinhole                      & Pinhole                           & Fisheye                        & ERP                               & Pinhole                           & Fisheye                     & ERP                               \\
		\midrule
		COLMAP~\cite{schonberger2016sfm}            & \cellcolor{rk038}\hmPair{0.37}{0.64}{}                         & \cellcolor{rk071}\hmPair{13.0}{0.35}{}         & \cellcolor{rk012}\hmPair{2.92}{4.86}{}        & \cellcolor{rk025}\hmPair{0.52}{0.61}{}                         & \cellcolor{rk043}\hmPair{1.27}{\textbf{0.22}}{}             & \cellcolor{hu}U                                 & \cellcolor{rk000}\hmPair{\textbf{0.02}}{\textbf{0.02}}{}       & \cellcolor{rk043}\hmPair{1.12}{0.08}{}       & \cellcolor{hu}U                                 \\
		GenSfM~\cite{wangStructureFromMotionNonParametricCamera2025} & \cellcolor{rk088}\hmPair{7.57}{10.2}{}                         & \cellcolor{rk100}\hmPair{41.2}{174}{\hmFail{044}{3}}   & \cellcolor{rk100}\hmPair{32.0}{67.1}{\hmFail{062}{6}} & \cellcolor{rk088}\hmPair{11.1}{15.4}{\hmFail{108}{18}}     & \cellcolor{rk100}\hmPair{46.9}{136}{\hmFail{140}{30}}   & \cellcolor{hu}U                                 & \cellcolor{rk100}\hmPair{37.0}{44.9}{\hmFail{081}{10}}     & \cellcolor{rk100}\hmPair{32.9}{126}{}                    & \cellcolor{hu}U                                 \\
		DroidCalib~\cite{hagemann2023droidcalib}        & \cellcolor{rk000}\hmPair{\textbf{0.09}}{\textbf{0.13}}{}       & \cellcolor{rk014}\hmPair{0.48}{0.49}{}         & \cellcolor{rk038}\hmPair{4.43}{6.41}{}                    & \cellcolor{rk000}\hmPair{\textbf{0.10}}{\textbf{0.16}}{}       & \cellcolor{rk014}\hmPair{0.36}{0.62}{}          & \cellcolor{hu}U                                 & \cellcolor{rk025}\hmPair{0.06}{0.09}{}                         & \cellcolor{rk029}\hmPair{0.35}{0.60}{}                   & \cellcolor{hu}U                                 \\
		PRaDA~\cite{sinitsyn2025prada}             & \cellcolor{rk025}\hmPair{0.22}{0.32}{}                         & \cellcolor{rk029}\hmPair{1.02}{1.16}{}                     & \cellcolor{rk050}\hmPair{5.39}{6.52}{\hmFail{062}{6}} & \cellcolor{rk075}\hmPair{7.88}{11.1}{\hmFail{144}{32}}     & \cellcolor{rk029}\hmPair{0.72}{1.06}{\hmFail{067}{7}}   & \cellcolor{hu}U                                 & \cellcolor{rk062}\hmPair{3.10}{4.43}{\hmFail{140}{30}}     & \cellcolor{rk014}\hmPair{0.15}{0.21}{}       & \cellcolor{hu}U                                 \\
		GeoCalib~\cite{veicht_geocalib_2024}          & \cellcolor{rk062}\hmPair{2.69}{4.04}{}                         & \cellcolor{rk086}\hmPair{19.3}{29.3}{}                     & \cellcolor{rk025}\hmPair{3.05}{4.28}{}        & \cellcolor{rk062}\hmPair{4.21}{5.01}{}                         & \cellcolor{rk086}\hmPair{44.5}{66.3}{}                      & \cellcolor{hu}U                                 & \cellcolor{rk038}\hmPair{1.14}{1.33}{}                         & \cellcolor{rk086}\hmPair{29.5}{45.7}{}                   & \cellcolor{hu}U                                 \\
		WildCamera~\cite{zhu2023wildcamera}        & \cellcolor{rk100}\hmPair{9.72}{17.3}{}                         & \cellcolor{hu}U                             & \cellcolor{rk075}\hmPair{8.17}{15.3}{}                    & \cellcolor{rk100}\hmPair{14.5}{18.2}{}                         & \cellcolor{hu}U                              & \cellcolor{hu}U                                 & \cellcolor{rk088}\hmPair{13.4}{16.7}{}                         & \cellcolor{hu}U                           & \cellcolor{hu}U                                 \\
		AnyCalib~\cite{tirado-garinAnyCalibOnManifoldLearning2025}          & \cellcolor{rk050}\hmPair{0.41}{0.70}{}                         & \cellcolor{rk043}\hmPair{1.50}{2.18}{}                     & \cellcolor{rk062}\hmPair{6.67}{23.0}{}                    & \cellcolor{rk050}\hmPair{3.46}{4.03}{}                         & \cellcolor{rk057}\hmPair{5.22}{8.45}{}                      & \cellcolor{hu}U                                 & \cellcolor{rk050}\hmPair{1.66}{1.91}{}                         & \cellcolor{rk057}\hmPair{2.55}{5.31}{}                   & \cellcolor{hu}U                                 \\
		UniK3D~\cite{piccinelliUniK3DUniversalCamera2025}            & \cellcolor{rk075}\hmPair{4.50}{8.92}{}                         & \cellcolor{rk057}\hmPair{4.75}{11.7}{}                     & \cellcolor{rk088}\hmPair{8.69}{16.0}{}                    & \cellcolor{rk038}\hmPair{3.22}{3.87}{}                         & \cellcolor{rk071}\hmPair{19.8}{31.5}{}                      & \cellcolor{rk100}\hmPair{38.9}{61.9}{} & \cellcolor{rk075}\hmPair{6.32}{7.60}{}                         & \cellcolor{rk071}\hmPair{13.2}{23.8}{}                   & \cellcolor{rk100}\hmPair{12.9}{20.6}{} \\
		\midrule
		Ours              & \cellcolor{rk012}\hmPair{0.13}{0.21}{} & \cellcolor{rk000}\hmPair{\textbf{0.11}}{\textbf{0.18}}{}   & \cellcolor{rk000}\hmPair{\textbf{0.59}}{\textbf{1.04}}{}  & \cellcolor{rk012}\hmPair{0.11}{0.16}{} & \cellcolor{rk000}\hmPair{\textbf{0.19}}{0.41}{} & \cellcolor{rk000}\hmPair{\textbf{0.23}}{\textbf{0.35}}{}       & \cellcolor{rk012}\hmPair{0.04}{0.06}{} & \cellcolor{rk000}\hmPair{\textbf{0.02}}{\textbf{0.03}}{} & \cellcolor{rk000}\hmPair{\textbf{0.07}}{\textbf{0.08}}{}       \\
		\bottomrule
	}%
	\sbox0{\begin{tabular}{@{}l ccc ccc cc>{\columncolor{white}[\tabcolsep][0pt]}c@{}}\baselinesbody\end{tabular}}%
	\ifdim\wd0<\textwidth
		\addtolength{\tabcolsep}{\dimexpr(\textwidth-\wd0)/18\relax}
		\sbox0{\begin{tabular}{@{}l ccc ccc cc>{\columncolor{white}[\tabcolsep][0pt]}c@{}}\baselinesbody\end{tabular}}%
	\else
		\ifdim\wd0>\textwidth\sbox0{\resizebox{\textwidth}{!}{\usebox0}}\fi
	\fi
	\usebox0

	\caption{\textbf{Calibration across Synthetic and Real Datasets on Non-Distorted Cameras.} Mean and P90 angular error are reported; superscript denotes percentage of \textcolor{RedOrange}{failed} calibration; \textcolor{Gray}{U} denotes unsupported. Our method substantially improves wide-FoV calibration accuracy.}
	\label{tab:baselines}
\end{table*}
\endgroup

\begingroup
\hmSamples{\textbf{0.12}}{\textbf{0.21}}{65}{}{}{}
\hmTightRules
\begin{table*}[t]
	\centering\footnotesize
	\setlength{\tabcolsep}{1pt}
	\newcommand{\bankthumb}[1]{\hmImagePad{\parbox[c][3.6mm][c]{4.6mm}{\centering\includegraphics[trim=3.3bp 3.3bp 3.3bp 3.3bp,width=4.6mm,height=3.6mm,keepaspectratio]{assets/table-shadow/main-#1.pdf}}}}
	\newcommand{\banktriplet}[1]{\makebox[16mm][c]{\bankthumb{#1-sphere}\,\bankthumb{#1-map}\,\bankthumb{#1-scene}}}
	\newcommand{\distortionbody}{%
		\toprule
		GT Camera          & Base         & Distortion                 & COLMAP~\cite{schonberger2016sfm}                                        & DroidCalib~\cite{hagemann2023droidcalib}                                            & PRaDA~\cite{sinitsyn2025prada}                         & UniK3D~\cite{piccinelliUniK3DUniversalCamera2025}                        & Ours                                            \\
		\midrule
		\banktriplet{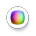} &       & Radial                     & \cellcolor{rk025}\hmPair{0.23}{0.31}{\hmFail{036}{2}} & \cellcolor{rk100}\hmPair{4.82}{6.53}{\hmFail{206}{65}}                         & \cellcolor{rk050}\hmPair{1.13}{1.55}{\hmFail{117}{21}} & \cellcolor{rk075}\hmPair{1.90}{3.19}{\hmFail{051}{4}}  & \cellcolor{rk000}\hmPair{\textbf{0.12}}{\textbf{0.21}}{\hmFail{026}{1}}  \\
		\banktriplet{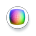} & Pinhole      & Tangential                 & \cellcolor{rk025}\hmPair{0.22}{0.28}{\hmFail{036}{2}} & \cellcolor{rk050}\hmPair{0.93}{1.60}{}                                             & \cellcolor{rk100}\hmPair{3.13}{4.98}{\hmFail{230}{81}} & \cellcolor{rk075}\hmPair{3.33}{4.65}{\hmFail{125}{24}} & \cellcolor{rk000}\hmPair{\textbf{0.12}}{\textbf{0.19}}{}                     \\
		\banktriplet{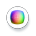} &       & Radial + Tangential        & \cellcolor{rk025}\hmPair{0.20}{\textbf{0.26}}{\hmFail{036}{2}}    & \cellcolor{rk100}\hmPair{4.89}{6.62}{\hmFail{212}{69}}                         & \cellcolor{rk075}\hmPair{2.16}{3.31}{\hmFail{130}{26}} & \cellcolor{rk050}\hmPair{1.94}{3.23}{\hmFail{062}{6}}  & \cellcolor{rk000}\hmPair{\textbf{0.15}}{0.27}{}                  \\
		\midrule
		\banktriplet{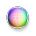} &       & Radial                     & \cellcolor{rk067}\hmPair{0.41}{\textbf{0.12}}{\hmFail{163}{41}}               & \cellcolor{rk033}\hmPair{0.30}{0.52}{}                                 & \cellcolor{rk100}\hmPair{0.62}{0.83}{\hmFail{062}{6}}  & \cellcolor{rk100}F                             & \cellcolor{rk000}\hmPair{\textbf{0.23}}{0.41}{}                  \\
		\banktriplet{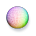} & Fisheye      & Tangential                 & \cellcolor{rk100}\hmPair{4.41}{3.80}{\hmFail{231}{82}}                        & \cellcolor{rk033}\hmPair{2.70}{4.27}{\hmFail{175}{47}} & \cellcolor{rk067}\hmPair{2.99}{5.06}{\hmFail{120}{22}} & \cellcolor{rk100}F                             & \cellcolor{rk000}\hmPair{\textbf{0.24}}{\textbf{0.45}}{}                     \\
		\banktriplet{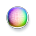} &       & Radial + Tangential        & \cellcolor{rk100}\hmPair{2.05}{2.13}{\hmFail{157}{38}}            & \cellcolor{rk033}\hmPair{1.35}{2.35}{}                                 & \cellcolor{rk067}\hmPair{1.90}{3.01}{\hmFail{081}{10}} & \cellcolor{rk100}F                             & \cellcolor{rk000}\hmPair{\textbf{0.17}}{\textbf{0.27}}{\hmFail{026}{1}}  \\
		\midrule
		\banktriplet{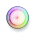} & \raisebox{-0.5\dimexpr3.6mm+2pt\relax}[0pt][0pt]{Fisheye}      & Multimodal Radial Density  & \cellcolor{rk075}\hmPair{3.80}{7.18}{\hmFail{243}{91}}                        & \cellcolor{rk025}\hmPair{4.56}{8.47}{\hmFail{180}{50}} & \cellcolor{rk050}\hmPair{3.74}{8.04}{\hmFail{246}{93}} & \cellcolor{rk100}\hmPair{4.10}{7.25}{\hmFail{213}{70}} & \cellcolor{rk000}\hmPair{\textbf{1.31}}{\textbf{2.64}}{\hmFail{085}{11}} \\
		\banktriplet{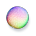} &       & Non-Radial Shear           & \cellcolor{rk100}F                                                    & \cellcolor{rk100}F                                                     & \cellcolor{rk100}F                             & \cellcolor{rk100}F                             & \cellcolor{rk000}\hmPair{\textbf{0.33}}{\textbf{0.41}}{\hmFail{099}{15}} \\
		\midrule
		\banktriplet{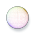} & ERP          & Rotated, $-135^\circ$ Roll & \cellcolor{hu}U                                                    & \cellcolor{hu}U                                                     & \cellcolor{hu}U                             & \cellcolor{rk100}F                             & \cellcolor{rk000}\hmPair{\textbf{0.16}}{\textbf{0.28}}{}                     \\
		\banktriplet{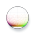} & Catadioptric & Hyperbolic Mirror    & \cellcolor{rk100}F                                                    & \cellcolor{rk100}F                                                     & \cellcolor{rk100}\hmPair{1.11}{1.61}{\hmFail{212}{69}} & \cellcolor{rk100}F                             & \cellcolor{rk000}\hmPair{\textbf{0.18}}{\textbf{0.22}}{\hmFail{051}{4}}  \\
		\bottomrule
	}%
	\sbox0{\begin{tabular}{@{}c l l ccccc}\distortionbody\end{tabular}}%
	\ifdim\wd0<\textwidth
		\addtolength{\tabcolsep}{\dimexpr(\textwidth-\wd0)/15\relax}
		\begin{tabular}{@{}c l l ccccc}\distortionbody\end{tabular}%
	\else
		\ifdim\wd0>\textwidth\resizebox{\textwidth}{!}{\usebox0}\else\usebox0\fi
	\fi

	\caption{\textbf{Calibration with Distortion.} Same notation as \cref{tab:baselines}; \textcolor{RedOrange}{F} indicates all results have mean angular error > 5$^\circ$. Our method achieves the lowest Mean angular error in all distortion conditions.}
	\label{tab:distortion}
\end{table*}
\endgroup

\begin{figure*}[t]
	\centering
	\includegraphics[width=\textwidth]{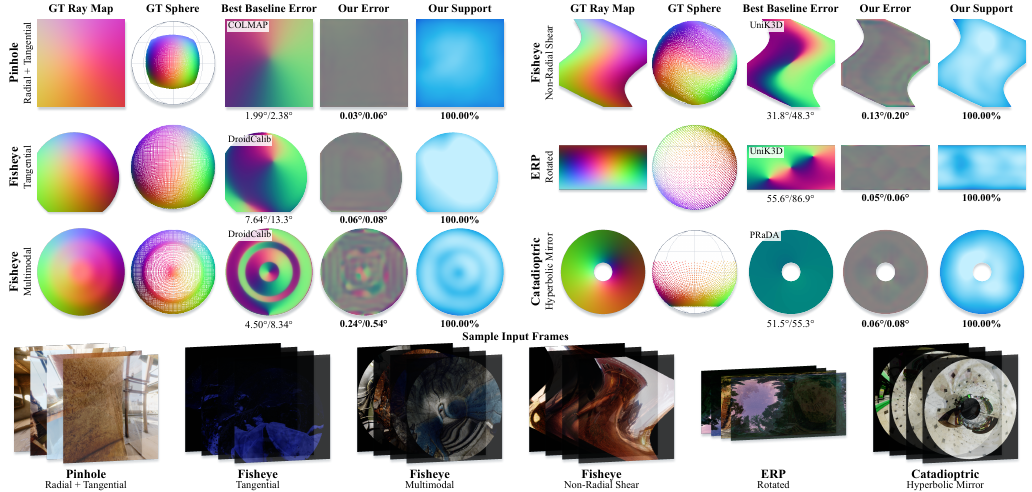}\par\smallskip
	\sbox2{\includegraphics{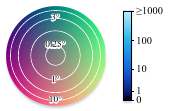}}%
	\begin{minipage}[c]{\wd2}\usebox2\end{minipage}\hfill
	\begin{minipage}[c]{\dimexpr\textwidth-\wd2-0.8em\relax}
		\setlength{\abovecaptionskip}{0pt}\setlength{\belowcaptionskip}{0pt}%
		\caption{\textbf{Calibration Accuracy and Support.} Visualizations from runs in \cref{tab:distortion}. Columns: GT ray map and sphere, angular errors of the best baseline and of ours with Mean/P90 ($^\circ$) below, and our support with percentage of effective support $\geq$ 1. Bottom: sample input frames of each sequence. Legends on the left: angular error direction by hue and magnitude by saturation (wheel of~\cite{schopsWhyHaving100002020}); track observations per B-spline control point.}
		\label{fig:qualitative}%
	\end{minipage}
\end{figure*}

\begin{figure}[!t]
	\centering
	\includegraphics[width=\linewidth]{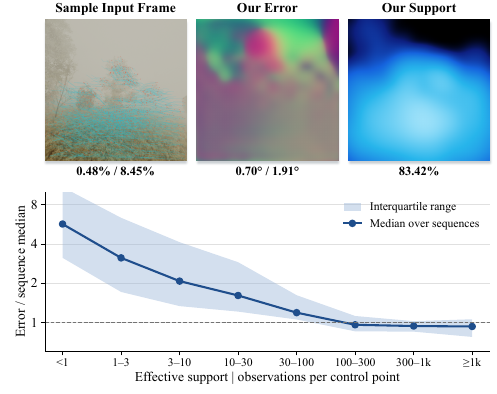}
	\caption{\textbf{Correlation between Support and Error.} Top: \textcolor{orange}{observations}, \textcolor{cyan}{tracks}, error, and \textcolor{blue}{effective support} (legends in \cref{fig:qualitative}). Numbers: directly observed pixels (frame/32-frame window), angular Mean/P90, and effective-support-$\geq1$ pixels. Bottom: error/sequence median versus effective support over 1,079 sequences calibrated below $5^\circ$.}
	\label{fig:support}
\end{figure}

\section{Experiments}
\label{sec:experiments}

We evaluate calibration accuracy, effective support, downstream visual odometry, and both feedback mechanisms.

\subsection{Datasets, Baselines, and Protocol}
\label{sec:datasets}
\label{sec:protocol}
\label{sec:baselines}
We use EuRoC, TUM-VI, and KITTI-360 for real cameras~\cite{burri2016euroc,schubert2018tumvi,liao2023kitti360}, and TartanAir V2 and Replica for synthetic cameras~\cite{wang2020tartanair,tartanairV2tools,straub2019replica}.
The synthetic benchmark uses 44 trajectories from 22 TartanAir V2 environments absent from RoMa v2 training and 10 Replica scenes, each with pinhole, fisheye, and ERP cameras.
TartanAir V2 images are resampled from synchronized cube faces; Replica images are rendered from the released meshes.
The first benchmark contains 234 sequence-camera pairs (\cref{tab:baselines}).
We further evaluate 16 camera configurations on the same 54 synthetic trajectories, producing 864 pairs with radial, tangential, mixed, multimodal-density, and non-radial distortion, a rotated panorama, and a central catadioptric camera (\cref{tab:distortion}).
Each Brown-distortion~\cite{brown1966decentering} row pools 2 severity levels (108 pairs); other rows contain 54 pairs.
The supplement provides complete per-sequence results and aggregation protocols for all main-paper tables.

We compare optimization-based methods (COLMAP and GenSfM), learning-optimization hybrids (DroidCalib and PRaDA), and image-based methods (GeoCalib, WildCamera, AnyCalib, and UniK3D).
The distortion study uses the strongest baselines: COLMAP, DroidCalib, PRaDA, and UniK3D (geometric, hybrid, and learned).

During the experiments, all methods are fed the first 60 s of the sequence videos.
Our method selects 32-keyframe calibration windows from pools of the 60 s video, with retracking and joint multi-window refinement.
GenSfM uses our selected window; other baselines retain their native frame selection, so frame counts and compute differ.\footnote{Sampling, settings, and timing: \cref{sec:supp-data-selection,sec:supp-settings,sec:supp-baseline-runtime}.}

The estimator receives raster dimensions and the valid-pixel mask, then screens generic reference maps over FoV and domain hypotheses before B-spline refinement.
For $2{:}1$ images, we also test horizontally wrapping cylindrical starts.

\subsection{Evaluation Metrics}
\label{sec:metrics}
We report the mean (Mean) and 90th-percentile (P90) geodesic ray error in degrees after a whole-map proper SO(3) alignment.
This resolution-independent metric compares viewing directions across camera types; missing rays receive a $180^\circ$ penalty, so Mean reflects both directional accuracy and domain completeness.
Dataset summaries average per-sequence statistics.
Accuracy and success rate are reported together. Reprojection error (RE) is unfair without identical frame selection and frontend tracks.\footnote{Reprojection and VO metrics are defined in \cref{sec:supp-nre,sec:supp-downstream}.}


\subsection{Calibration Accuracy and Camera Coverage}
\label{sec:distortion-experiments}
In \cref{tab:baselines}, our Mean error is about $4\times$ lower on TUM-VI and more than $5\times$ lower on Replica fisheye than the strongest baseline.
Our method has the lowest mean angular error in all 10 categories (\cref{tab:distortion}). Errors are averaged over each method's successful trajectories; failure rates use all 54 attempts per camera.

\paragraph{Calibration from Visually Challenging Video.}
\cref{fig:qualitative} shows 6 sequences from the distortion benchmark in \cref{tab:distortion}.
Their input frames reveal the difficulty beyond the lens model: a dark winter forest, strongly uneven illumination in a sewer, repeated supermarket structures, and severe spatial warping.
Our Mean errors range from $0.03^\circ$ to $0.24^\circ$; the night forest reaches $0.06^\circ$ versus $7.64^\circ$ for its best baseline, and the sewer $0.24^\circ$ versus $4.50^\circ$.
Accuracy thus holds when visual difficulty and projection distortion coexist.

\begingroup
\hmSamples{\textbf{0.002}}{\textbf{0.003}}{}{}{}{}
\hmTightRules
\begin{table*}[t]
	\centering\footnotesize
	\setlength{\tabcolsep}{2.5pt}
	\renewcommand{\arraystretch}{0.95}

	\captionsetup{skip=2pt}
	\newcommand{\dsimg}[2]{\hmImagePad{\raisebox{-.45\height}{\includegraphics[trim=3.3bp 3.3bp 3.3bp 3.3bp,width=5mm]{assets/table-shadow/main-#1-#2.pdf}}}}
	\newlength{\dshalfwidth}
	\settowidth{\dshalfwidth}{\textbf{0.000}}
	\def\dspair#1/#2\relax{\makebox[\dshalfwidth][r]{#1}/\makebox[\dshalfwidth][l]{#2}}
	\newcommand{\dserror}[3]{\dsimg{#1}{#2}\hspace{0.8mm}\dspair#3\relax}
	\newcommand{\downstreambody}{%
		\toprule
		\multirow{2}{*}[-0.75pt]{Camera Model} & \multicolumn{4}{c}{\textbf{Multimodal Density}} & \multicolumn{4}{c}{\textbf{Non-Radial Shear}} \\
		\cmidrule(lr){2-5}\cmidrule(l){6-9}
		& Angular Error & ATE (m) $\downarrow$ & RPE (m/$^\circ$) $\downarrow$ & Complete (\%) $\uparrow$ & Angular Error & ATE (m) $\downarrow$ & RPE (m/$^\circ$) $\downarrow$ & Complete (\%) $\uparrow$ \\
		\midrule
		RadTan~\cite{brown1966decentering} & \cellcolor{rk100}\dsimg{c016}{radtan}\hspace{0.8mm}\hmPair{11.8}{22.5}{} & \cellcolor{rk100}3.79 & \cellcolor{rk100}\hmPair{2.77}{14.1}{} & \cellcolor{rk033}80.6 & \cellcolor{rk100}\dsimg{c019}{radtan}\hspace{0.8mm}\hmPair{15.1}{27.0}{} & \cellcolor{rk100}4.15 & \cellcolor{rk100}\hmPair{3.79}{19.5}{} & \cellcolor{rk033}15.8 \\
		KB Fisheye~\cite{kannala2006generic} & \cellcolor{rk033}\dsimg{c016}{kb}\hspace{0.8mm}\hmPair{1.9}{4.5}{} & \cellcolor{rk033}1.97 & \cellcolor{rk033}\hmPair{1.46}{4.68}{} & \cellcolor{rk067}71.0 & \cellcolor{rk033}\dsimg{c019}{kb}\hspace{0.8mm}\hmPair{13.8}{23.4}{} & \cellcolor{rk067}2.70 & \cellcolor{rk033}\hmPair{2.83}{16.3}{} & \cellcolor{rk067}13.2 \\
		Fisheye + Prism~\cite{schonberger2016sfm} & \cellcolor{rk033}\dsimg{c016}{tp}\hspace{0.8mm}\hmPair{1.9}{4.5}{} & \cellcolor{rk033}1.97 & \cellcolor{rk033}\hmPair{1.46}{4.68}{} & \cellcolor{rk067}71.0 & \cellcolor{rk033}\dsimg{c019}{tp}\hspace{0.8mm}\hmPair{13.8}{23.4}{} & \cellcolor{rk033}2.67 & \cellcolor{rk033}\hmPair{2.83}{16.4}{} & \cellcolor{rk067}13.2 \\
		Ray Map (Ours) & \cellcolor{rk000}\dsimg{c016}{ours}\hspace{0.8mm}\hmPair{\textbf{0.002}}{\textbf{0.003}}{} & \cellcolor{rk000}\textbf{1.05} & \cellcolor{rk000}\hmPair{\textbf{0.67}}{\textbf{1.60}}{} & \cellcolor{rk000}\textbf{87.1} & \cellcolor{rk000}\dsimg{c019}{ours}\hspace{0.8mm}\hmPair{\textbf{0.014}}{\textbf{0.038}}{} & \cellcolor{rk000}\textbf{0.36} & \cellcolor{rk000}\hmPair{\textbf{0.30}}{\textbf{0.79}}{} & \cellcolor{rk000}\textbf{100.0} \\
		\midrule
		GT & \dsimg{c016}{gt}\hspace{0.8mm}\hmPair{0.00}{0.00}{} & 1.04 & \hmPair{0.65}{1.58}{} & 87.1 & \dsimg{c019}{gt}\hspace{0.8mm}\hmPair{0.00}{0.00}{} & 0.36 & \hmPair{0.30}{0.80}{} & 100.0 \\
		\bottomrule
	}%
	\sbox0{\begin{tabular}{@{}lccccccc>{\columncolor{white}[\tabcolsep][0pt]}c@{}}\downstreambody\end{tabular}}%
	\ifdim\wd0<\textwidth
		\addtolength{\tabcolsep}{\dimexpr(\textwidth-\wd0)/16\relax}
		\begin{tabular}{@{}lccccccc>{\columncolor{white}[\tabcolsep][0pt]}c@{}}\downstreambody\end{tabular}%
	\else
		\ifdim\wd0>\textwidth\resizebox{\textwidth}{!}{\usebox0}\else\usebox0\fi
	\fi

	\caption{\textbf{GT-Fitted Camera VO.} Models are fitted to the GT camera with minimal angular error; our ray map avoids model mismatch.}
	\label{tab:downstream}
\end{table*}
\endgroup

\begingroup
\hmTightRules
\begin{table*}[t]
	\centering\footnotesize
	\setlength{\tabcolsep}{3.2pt}\renewcommand{\arraystretch}{0.92}
	\makeatletter
	\newcommand{\cameraGroupDivider}[1]{%
		\tikz[overlay]{%
			\draw[line width=\arrayrulewidth]
			(-\tabcolsep,\dimexpr\ht\@arstrutbox-1pt\relax) to
			(-\tabcolsep,\dimexpr\ht\@arstrutbox-#1\ht\@arstrutbox-#1\dp\@arstrutbox+1pt\relax);
		}%
	}
	\makeatother
	\resizebox{\textwidth}{!}{%
		\begin{tabular}{@{}llccccccc@{}}
			\toprule
			\multirow{2}{*}{Camera} & \multirow{2}{*}{Distortion} & \multicolumn{3}{c}{Calibration Error, Mean/P90 ($^\circ$)} & \multicolumn{2}{c}{PR on Video, Full / w/o} & \multicolumn{2}{c}{ITA, Distant Start, Full / w/o} \\
			\cmidrule(lr){3-5}\cmidrule(lr){6-7}\cmidrule(l){8-9}
			& & Full & w/o PR ($\Delta$) & w/o ITA ($\Delta$) & Inner ($^\circ$)$\downarrow$ & Outer ($^\circ$)$\downarrow$ & General (\%)$\uparrow$ & Low Par.\ (\%)$\uparrow$ \\
			\midrule
			\multirow[c]{3}{*}{Pinhole} & \cameraGroupDivider{3}Radial & {\hmSamples{$-$0.57}{$-$1.19}{22}{}{}{}\hmPair{0.10}{0.17}{\hmFail{036}{2}}} & \cellcolor{rk060}{\hmSamples{$-$0.57}{$-$1.19}{22}{}{}{}\hmPair{+0.04}{+0.06}{}} & \cellcolor{rk059}{\hmSamples{$-$0.57}{$-$1.19}{22}{}{}{}\hmPair{+0.04}{+0.04}{}} & \cellcolor{rk058}{\hmSamples{0.00}{0.00}{}{}{}{}\hmPair{0.09}{0.12}{}} & \cellcolor{rk062}{\hmSamples{0.00}{0.00}{}{}{}{}\hmPair{0.15}{0.21}{}} & \cellcolor{rk058}{\hmSamples{0.00}{0.00}{}{}{}{}\hmPair{5}{0}{}} & \cellcolor{rk058}{\hmSamples{0.00}{0.00}{}{}{}{}\hmPair{5}{0}{}} \\
			 & Tangential & {\hmSamples{$-$0.57}{$-$1.19}{22}{}{}{}\hmPair{0.10}{0.16}{}} & \cellcolor{rk050}{\hmSamples{$-$0.57}{$-$1.19}{22}{}{}{}\hmPair{0.00}{0.00}{}} & \cellcolor{rk060}{\hmSamples{$-$0.57}{$-$1.19}{22}{}{}{}\hmPair{+0.04}{+0.08}{\hmFail{036}{2}}} & \cellcolor{rk050}{\hmSamples{0.00}{0.00}{}{}{}{}\hmPair{0.08}{0.08}{}} & \cellcolor{rk049}{\hmSamples{0.00}{0.00}{}{}{}{}\hmPair{0.16}{0.15}{}} & \cellcolor{rk100}{\hmSamples{0.00}{0.00}{}{}{}{}\hmPair{52}{0}{}} & \cellcolor{rk071}{\hmSamples{0.00}{0.00}{}{}{}{}\hmPair{15}{2}{}} \\
			 & Radial + Tangential & {\hmSamples{$-$0.57}{$-$1.19}{22}{}{}{}\hmPair{0.16}{0.28}{}} & \cellcolor{rk047}{\hmSamples{$-$0.57}{$-$1.19}{22}{}{}{}\hmPair{$-$0.01}{$-$0.01}{}} & \cellcolor{rk051}{\hmSamples{$-$0.57}{$-$1.19}{22}{}{}{}\hmPair{0.00}{+0.03}{}} & \cellcolor{rk048}{\hmSamples{0.00}{0.00}{}{}{}{}\hmPair{0.14}{0.13}{}} & \cellcolor{rk048}{\hmSamples{0.00}{0.00}{}{}{}{}\hmPair{0.24}{0.22}{}} & \cellcolor{rk067}{\hmSamples{0.00}{0.00}{}{}{}{}\hmPair{10}{0}{}} & \cellcolor{rk058}{\hmSamples{0.00}{0.00}{}{}{}{}\hmPair{5}{0}{}} \\
			\midrule
			\multirow[c]{5}{*}{Fisheye} & \cameraGroupDivider{5}Radial & {\hmSamples{$-$0.57}{$-$1.19}{22}{}{}{}\hmPair{0.17}{0.20}{}} & \cellcolor{rk063}{\hmSamples{$-$0.57}{$-$1.19}{22}{}{}{}\hmPair{+0.05}{+0.13}{}} & \cellcolor{rk038}{\hmSamples{$-$0.57}{$-$1.19}{22}{}{}{}\hmPair{$-$0.05}{$-$0.04}{\hmFail{036}{2}}} & \cellcolor{rk062}{\hmSamples{0.00}{0.00}{}{}{}{}\hmPair{0.12}{0.18}{}} & \cellcolor{rk052}{\hmSamples{0.00}{0.00}{}{}{}{}\hmPair{0.30}{0.32}{}} & \cellcolor{rk100}{\hmSamples{0.00}{0.00}{}{}{}{}\hmPair{56}{18}{}} & \cellcolor{rk100}{\hmSamples{0.00}{0.00}{}{}{}{}\hmPair{44}{4}{}} \\
			 & Tangential & {\hmSamples{$-$0.57}{$-$1.19}{22}{}{}{}\hmPair{0.22}{0.31}{}} & \cellcolor{rk097}{\hmSamples{$-$0.57}{$-$1.19}{22}{}{}{}\hmPair{+0.19}{+0.31}{}} & \cellcolor{rk052}{\hmSamples{$-$0.57}{$-$1.19}{22}{}{}{}\hmPair{+0.01}{+0.05}{\hmFail{036}{2}}} & \cellcolor{rk070}{\hmSamples{0.00}{0.00}{}{}{}{}\hmPair{0.16}{0.28}{}} & \cellcolor{rk073}{\hmSamples{0.00}{0.00}{}{}{}{}\hmPair{0.41}{0.79}{}} & \cellcolor{rk083}{\hmSamples{0.00}{0.00}{}{}{}{}\hmPair{70}{50}{}} & \cellcolor{rk063}{\hmSamples{0.00}{0.00}{}{}{}{}\hmPair{26}{18}{}} \\
			 & Radial + Tangential & {\hmSamples{$-$0.57}{$-$1.19}{22}{}{}{}\hmPair{0.15}{0.23}{}} & \cellcolor{rk055}{\hmSamples{$-$0.57}{$-$1.19}{22}{}{}{}\hmPair{+0.02}{+0.05}{\hmFail{036}{2}}} & \cellcolor{rk050}{\hmSamples{$-$0.57}{$-$1.19}{22}{}{}{}\hmPair{0.00}{$-$0.01}{}} & \cellcolor{rk056}{\hmSamples{0.00}{0.00}{}{}{}{}\hmPair{0.11}{0.13}{}} & \cellcolor{rk049}{\hmSamples{0.00}{0.00}{}{}{}{}\hmPair{0.28}{0.28}{}} & \cellcolor{rk100}{\hmSamples{0.00}{0.00}{}{}{}{}\hmPair{70}{26}{}} & \cellcolor{rk100}{\hmSamples{0.00}{0.00}{}{}{}{}\hmPair{48}{2}{}} \\
			 & Multimodal & {\hmSamples{$-$0.57}{$-$1.19}{22}{}{}{}\hmPair{1.29}{2.62}{\hmFail{085}{11}}} & \cellcolor{rk100}{\hmSamples{$-$0.57}{$-$1.19}{22}{}{}{}\hmPair{+0.57}{+1.19}{\hmFail{076}{9}}} & \cellcolor{rk079}{\hmSamples{$-$0.57}{$-$1.19}{22}{}{}{}\hmPair{+0.11}{+0.22}{\hmFail{105}{17}}} & \cellcolor{rk063}{\hmSamples{0.00}{0.00}{}{}{}{}\hmPair{1.19}{1.78}{}} & \cellcolor{rk057}{\hmSamples{0.00}{0.00}{}{}{}{}\hmPair{1.62}{2.10}{}} & \cellcolor{rk058}{\hmSamples{0.00}{0.00}{}{}{}{}\hmPair{17}{12}{}} & \cellcolor{rk069}{\hmSamples{0.00}{0.00}{}{}{}{}\hmPair{12}{0}{}} \\
			 & Non-Radial Shear & {\hmSamples{$-$0.57}{$-$1.19}{22}{}{}{}\hmPair{0.24}{0.33}{\hmFail{099}{15}}} & \cellcolor{rk100}{\hmSamples{$-$0.57}{$-$1.19}{22}{}{}{}\hmPair{+0.44}{+0.84}{\hmFail{092}{13}}} & \cellcolor{rk100}{\hmSamples{$-$0.57}{$-$1.19}{22}{}{}{}\hmPair{+0.31}{+0.56}{\hmFail{120}{22}}} & \cellcolor{rk100}{\hmSamples{0.00}{0.00}{}{}{}{}\hmPair{0.16}{0.51}{}} & \cellcolor{rk089}{\hmSamples{0.00}{0.00}{}{}{}{}\hmPair{0.45}{1.14}{}} & \cellcolor{rk100}{\hmSamples{0.00}{0.00}{}{}{}{}\hmPair{36}{3}{}} & \cellcolor{rk074}{\hmSamples{0.00}{0.00}{}{}{}{}\hmPair{14}{0}{}} \\
			\midrule
			ERP & Rotated & {\hmSamples{$-$0.57}{$-$1.19}{22}{}{}{}\hmPair{0.14}{0.25}{}} & \cellcolor{rk100}{\hmSamples{$-$0.57}{$-$1.19}{22}{}{}{}\hmPair{+0.25}{+0.53}{\hmFail{036}{2}}} & \cellcolor{rk058}{\hmSamples{$-$0.57}{$-$1.19}{22}{}{}{}\hmPair{+0.03}{+0.02}{}} & \cellcolor{rk095}{\hmSamples{0.00}{0.00}{}{}{}{}\hmPair{0.15}{0.43}{}} & \cellcolor{rk096}{\hmSamples{0.00}{0.00}{}{}{}{}\hmPair{0.09}{0.27}{}} & \cellcolor{rk060}{\hmSamples{0.00}{0.00}{}{}{}{}\hmPair{6}{0}{}} & \cellcolor{rk050}{\hmSamples{0.00}{0.00}{}{}{}{}\hmPair{0}{0}{}} \\
			Catadioptric & Hyperbolic Mirror & {\hmSamples{$-$0.57}{$-$1.19}{22}{}{}{}\hmPair{0.18}{0.23}{\hmFail{051}{4}}} & \cellcolor{rk100}{\hmSamples{$-$0.57}{$-$1.19}{22}{}{}{}\hmPair{+0.51}{+0.72}{\hmFail{067}{7}}} & \cellcolor{rk053}{\hmSamples{$-$0.57}{$-$1.19}{22}{}{}{}\hmPair{+0.01}{+0.03}{\hmFail{051}{4}}} & \cellcolor{rk100}{\hmSamples{0.00}{0.00}{}{}{}{}\hmPair{0.20}{0.77}{}} & \cellcolor{rk100}{\hmSamples{0.00}{0.00}{}{}{}{}\hmPair{0.13}{0.46}{}} & \cellcolor{rk050}{\hmSamples{0.00}{0.00}{}{}{}{}\hmPair{6}{6}{}} & \cellcolor{rk050}{\hmSamples{0.00}{0.00}{}{}{}{}\hmPair{1}{1}{}} \\
			\bottomrule
		\end{tabular}}
	\caption{\textbf{Ablation of Progressive Retracking (PR) and Iterative Track Admission (ITA).} Left: Mean/P90 calibration error on the distortion-study videos, over sequences all 3 variants calibrate below $5^\circ$; $\Delta$: change after removing the component (red: worse); superscript: failure rate (\%). Middle, PR on the same sequences: Mean over the inner 75\% and the outer 25\% of valid pixels, by angle from the central ray. Right, ITA in a controlled test: percentage of solves ending below $0.5^\circ$ Mean, from exact GT correspondences and a start over $10^\circ$ off.}
	\label{tab:ablation}
\end{table*}
\endgroup

\paragraph{Support and Calibration Error.}
Low support marks where a calibration is least reliable.
In \cref{fig:support}, few tracks reach the upper image, where support is low and ray error is high.
Across 1,079 calibrated sequences, per-pixel support and error are negatively rank-correlated in 89\% of them.
Support thus shows where more observations would help, though their benefit depends on motion and correspondence quality.


\subsection{Downstream Task: Visual Odometry}
\label{sec:downstream}
To study the impact of camera-model mismatch on visual odometry (VO), we freeze fits to the same ground-truth ray map in a shared ray-aware VO (\cref{tab:downstream}).
We compare radial-tangential pinhole (Radtan)~\cite{brown1966decentering}, Kannala-Brandt (KB) fisheye~\cite{kannala2006generic}, and COLMAP's fisheye with tangential and thin-prism distortion~\cite{schonberger2016sfm}.
The added terms model asymmetric image-plane displacement; they vanish on these point-symmetric maps, matching KB within numerical precision.
Ours uses $32\times32$ B-spline controls; GT denotes the generating map.
We report Sim(3)-aligned absolute trajectory error (ATE) and 1\,s translation/rotation relative pose error (RPE)~\cite{zhang2018trajectory}, averaging each model's completed trajectories.
Completion uses the union completed by at least 1 model (31 and 38 trajectories); bold marks the best fitted model.\footnote{Matched-trajectory comparisons and exclusions are in \cref{sec:supp-downstream}.}

Ours nearly matches the generating camera's VO, while parametric fits incur large trajectory error and tracking failures under the shared $2^\circ$ outlier threshold.
At the estimator's $16\times16$ resolution, direct fits attain $0.05^\circ$ and $0.06^\circ$ Mean on the multimodal and shear cameras.
Larger video-recovery errors thus involve more than capacity: correspondence quality, initialization, and motion also matter.

\begin{figure}[t]
	\centering
	\includegraphics[width=\columnwidth]{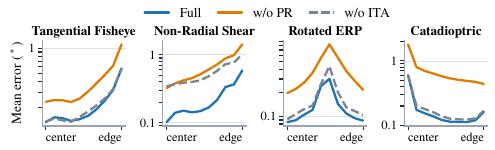}
	\caption{\textbf{Error across the Field of View.} Mean error over 10 equal-size pixel rings, center to edge.}
	\label{fig:ablation-field}
\end{figure}

\subsection{Correspondence Feedback Ablation}
\label{sec:ablation}
We disable each feedback mechanism in turn on our test videos (\cref{tab:ablation}, left).
To isolate ITA, we also solve exact GT correspondences from a distant start (right).
Removing Progressive Retracking raises the Mean on every wide-FoV camera, by up to $0.57^\circ$.
With retracking, the Mean on the shear camera falls from $0.51^\circ$ to $0.16^\circ$ in the inner field and from $1.14^\circ$ to $0.45^\circ$ in the outer field, and the error drops across the whole field of view (\cref{fig:ablation-field}).
On the third of wide-FoV sequences with the sparsest original-view observations, the median error falls from $0.79^\circ$ to $0.23^\circ$.
On videos, removing ITA mainly hurts the shear camera ($+0.31^\circ$ Mean, failures from 15\% to 22\%).
ITA matters most when the initial geometry is poor: from these distant starts, it raises the solves within $0.5^\circ$ from 13\% to 35\% under general motion and from 3\% to 19\% under low parallax on 9 bounded cameras; the gap holds at every threshold from $0.1^\circ$ to $5^\circ$.\footnote{Details in \cref{sec:supp-ablation-track-admission,sec:supp-ablation-retracking}.}

\section{Discussion and Conclusion}
\label{sec:conclusion}
RayCal recovers generic central-camera ray maps from in-the-wild video by coupling pretrained correspondences with geometric optimization.
Progressive Retracking and Iterative Track Admission work in tandem to deliver high-precision calibration across camera families, while spatial support identifies where further observations are needed.
We envision a new era of computer vision where cameras learn their own imaging geometry from everyday video, making precise calibration a seamless part of visual perception.

\paragraph{Limitations and Future Work.}
The optimization backend cannot handle infinite depth, dynamic scenes, or motionless camera trajectories, which are intended for future work.

\FloatBarrier
\setcounter{dbltopnumber}{3}
\setcounter{topnumber}{3}
\clearpage
\makeatletter
\@fptop=\mainSavedFloatTop
\immediate\write\@auxout{\string\newlabel{page:main-end}{{}{\number\numexpr\value{page}-1\relax}{}{}{}}}
\makeatother
\section*{Acknowledgments}
\label{sec:acknowledgments}
We used AIST's ABCI cluster, AirLab Cloud, CUBE Lab clusters, Bridges-2 at the Pittsburgh Supercomputing Center~\cite{brownBridges2PlatformRapidlyEvolving2021}, and GPUs provided by NVIDIA through academic hardware grants.
This work was conducted in part under FRONTia, a Japanese national program led by METI and NEDO.

\section*{LLM Usage Statement}
\label{sec:llm-usage}
We used LLM coding agents to help write code, prepare figures, and revise the manuscript for clarity and grammar.
The agents used the following models: Opus 5.5 and Fable 5.2 from Anthropic, and GPT-6.1 Sol, GPT-6.2 Sol, Astra 6, and Astra 6.2 from OpenAI.
We reviewed and validated all agent-assisted code and checked the final text, tables, and figures.
We take full responsibility for the manuscript, code, and reported results.

{\small
	\bibliographystyle{ieeenat_fullname}
	\bibliography{main}
}
\label{page:references-end}
\FloatBarrier
\clearpage
\renewcommand{\dbltopfraction}{0.99}
\appendix
\setcounter{equation}{0}
\setcounter{figure}{0}
\setcounter{table}{0}
\renewcommand{\theequation}{S\arabic{equation}}
\renewcommand{\thefigure}{S\arabic{figure}}
\renewcommand{\thetable}{S\arabic{table}}
\renewcommand{\theHequation}{S\arabic{equation}}
\renewcommand{\theHfigure}{S\arabic{figure}}
\renewcommand{\theHtable}{S\arabic{table}}
\maketitlesupplementary
\label{page:supplement-start}
\setlength{\heavyrulewidth}{1pt}
\setlength{\lightrulewidth}{0.9pt}
\setlength{\cmidrulewidth}{0.8pt}
\renewcommand{\hmTightRules}{%
	\renewcommand{\arraystretch}{0.95}
	\setlength{\aboverulesep}{0.4pt}%
	\setlength{\belowrulesep}{0.4pt}%
}

\newcommand{\suppPrintedPair}[3]{#1/#2#3}
\newcommand{\suppPrintedTriple}[3]{#1/#2/#3}
\newsavebox{\suppwidthbox}
\newlength{\suppwidthpadding}
\newcommand{\suppwidthtable}[3]{%
	\begingroup
	\sbox{\suppwidthbox}{\begin{tabular}{#2}#3\end{tabular}}%
	\setlength{\suppwidthpadding}{\dimexpr(\linewidth-\wd\suppwidthbox)/#1\relax}%
	\addtolength{\tabcolsep}{\suppwidthpadding}%
	\ifdim\tabcolsep<0pt
		\PackageError{supp-layout}{Table content exceeds available width at 0 padding}{Reduce column widths rather than scaling row height.}%
	\fi
	\begin{tabular}{#2}#3\end{tabular}%
	\endgroup
}

\setlength{\textfloatsep}{10pt plus 2pt minus 2pt}
\setlength{\dbltextfloatsep}{10pt plus 2pt minus 2pt}
\setlength{\dblfloatsep}{8pt plus 2pt minus 2pt}
\setlength{\abovedisplayskip}{6pt plus 2pt minus 2pt}
\setlength{\belowdisplayskip}{6pt plus 2pt minus 2pt}
\setlength{\belowdisplayshortskip}{4pt plus 2pt minus 2pt}
\setlength{\jot}{2pt}
\renewcommand{\paragraph}[1]{\vspace{.3em}\noindent\textbf{#1}}
\newcommand{\suppmainref}[2]{\ifdefined\supplementreferences#2\else\cref{#1}\fi}

Sections~\ref{sec:supp-formulation} and~\ref{sec:supp-representation} derive the calibration objective and describe how we represent, validate, and optimize the ray map. Section~\ref{sec:supp-experiments} describes how we construct the controlled experiments and evaluate calibration accuracy; Section~\ref{sec:supp-metrics-data} defines the metrics and dataset protocol. Section~\ref{sec:supp-ablations} isolates the effects of individual pipeline components, and Section~\ref{sec:supp-reproducibility} gives implementation and timing details. Section~\ref{sec:supp-qualitative} shows qualitative comparisons across cameras in the main benchmark and distortion study; Section~\ref{sec:supp-benchmark-tables} breaks down the benchmark results by dataset and sequence.

\section{Geometric and Statistical Formulation}
\label{sec:supp-formulation}
We specify the mathematical and evaluation formulations omitted from the main paper, building on established generic calibration and BA~\cite{sturmGenericConceptCamera2004,schopsWhyHaving100002020,triggsBundleAdjustmentModern2000}.

\subsection{Viewing-Ray Constraints and Gauge Conventions}
\label{sec:supp-gauges}
Positive range in \suppmainref{eq:viewing-ray}{main-paper Eq.~(2)} is measured along the viewing ray instead of a fixed optical axis.
A common world similarity aligns landmarks and camera centers by the same rotation, translation, and positive scale without changing their pixels.
We fix a reference pose and scale the initial baseline to unit length~\cite{triggsBundleAdjustmentModern2000}.\footnote{Camera-axis conventions are given in \suppmainref{sec:ray-map}{main-paper Sec.~3.1}.}
The ray map, poses, and landmarks enter the reprojection residual jointly. At the current estimate, its first-order change is $A u+B v$, where $u$ is a ray-map increment, $v$ collects pose and landmark increments, and $A,B$ are the corresponding whitened Jacobians. For any $u$, the part of $A u$ in the column space of $B$ can be canceled by adjusting $v$. Minimizing the local squared residual over $v$ therefore gives the reduced data information matrix~\cite{triggsBundleAdjustmentModern2000}
\begin{equation}
	H_{\mathrm{data}}=A^\top(I-BB^\dagger)A,
	\label{eq:supp-information}
\end{equation}
where $B^\dagger$ is the Moore-Penrose inverse. If $A u$ lies entirely in that space, the observations cannot distinguish this ray-map change from a change in scene geometry or pose to first order. This is a property of the local data term, not a separation of the nonlinear problem.

\subsection{Pixel Likelihood and Inverse Projection}
\label{sec:supp-likelihood}
For independent Gaussian localization noise with fixed covariance, the squared norm of the whitened residual in \suppmainref{eq:reprojection}{main-paper Sec.~3.3} equals the negative log likelihood up to a factor of 2 and an additive constant.
Eliminating the noiseless pixel in favor of its predicted location requires a unique, regular inverse on the physical branch; across a periodic seam we take the pixel difference on a common local lift.
The robust objective in \suppmainref{eq:calibration-objective}{main-paper Sec.~3.3} also includes ray-map smoothness and gauge penalties.

\subsection{Anchor-Ray Dependence}
\label{sec:supp-inverse}
For an unnormalized direction $z$ and $d=z/\|z\|$, the variation entering \suppmainref{eq:ray-map-update}{main-paper Sec.~3.3} is $\delta d=(I-dd^\top)\delta z/\|z\|$.
With fixed anchor pixel $\hat p_{aj}$ and positive inverse range $\eta_j$, the landmark is
\begin{equation}
	X_j=c_a+ \frac{R_a^\top r_\theta(\hat p_{aj})}{\eta_j}.
	\label{eq:supp-anchor-point}
\end{equation}
Derivatives with respect to $\theta$ therefore include the anchor ray as well as the observing ray.
The solver adds the anchor and observation covariances and holds the sum fixed during each solve. This neglects transport of the anchor noise through the geometry and correlations between views sharing an anchor.

\subsection{Covariance Weighting and Robust Loss}
\label{sec:supp-kernels}
For Cauchy scale $c$, $\rho(s)=c^2\log(1+s/c^2)$, where $s=\|e\|^2$.
The local least-squares model differentiates the equivalent residual $\sqrt{\rho(s)/s}\,e$, including the dependence of its scale on $s$ (the scale tends to 1 at 0).
Comparisons of ray-map updates use the same loss and covariance approximation; matcher confidence is not a posterior probability.

\section{Representation, Validation, and Numerical Estimation}
\label{sec:supp-representation}

\subsection{B-spline Ray Representation}
\label{sec:supp-reference-bspline}
Let $r_0(p)$ be the initial ray map, $T_0(p)$ an orthonormal basis of its tangent plane, and $w_k(p)$ nonnegative B-spline weights that sum to 1.
Ray-map coefficients $c_k\in\mathbb R^2$ define
\begin{align}
	v_\theta(p) & =T_0(p)\sum_k w_k(p)c_k,\nonumber                  \\
	r_\theta(p) & =Q_\theta\operatorname{Exp}_{r_0(p)}(v_\theta(p)),
	\label{eq:reference-bspline}
\end{align}
where $\operatorname{Exp}$ maps a tangent displacement onto the unit sphere and $Q_\theta$ fixes the common camera-coordinate frame.
Explicitly, $\operatorname{Exp}_{r_0}(v)=\cos(\|v\|)r_0+\operatorname{sinc}(\|v\|)v$.
Here $\operatorname{sinc}(a)=\sin(a)/a$, with $\operatorname{sinc}(0)=1$.
Setting all coefficients to 0 recovers the reference map up to the output-frame rotation.

\paragraph{Panoramic Boundaries.}
On a full-sphere image, the left and right borders are adjacent: the B-spline basis wraps in longitude and the geometric constraints include the seam. The longitude-latitude raster itself is singular at the poles.
Boundary compatibility and the geometric checks below are separate from the unit-length property of the sphere mapping.

\subsection{Alternative Ray Representation}
\label{sec:supp-current-function}
For comparison, an invertible planar transformation $h_\theta$ can be composed with a spherical coordinate map $\chi$:
\begin{equation}
	\pi_\theta=h_\theta\circ\chi,\qquad
	r_\theta=\chi^{-1}\circ h_\theta^{-1}.
	\label{eq:supp-chart}
\end{equation}
An affine-coupling block preserves $x_a$ and transforms $x_b$:
\begin{equation}
	y_a=x_a,\quad y_b=x_b\exp s_\theta(x_a)+t_\theta(x_a).
	\label{eq:supp-coupling}
\end{equation}
Its inverse follows by subtracting $t_\theta$ and dividing by $\exp s_\theta$.
A composition of such invertible blocks defines both projection and ray evaluation on the chosen coordinate domain~\cite{xianNeuralLensModeling2023}.
A single spherical chart cannot cover the entire sphere.

\subsection{Sampled Rays and Interpolation}
\label{sec:supp-current-rays}
For a sampled-ray representation, a pixel's ray is the normalized barycentric interpolation of the 3 vertex rays of its sensor triangle. Local inversion requires a nonsingular ray triple and nonnegative barycentric coordinates. Shared vertices ensure continuity across edges but do not rule out overlap between triangles.

\subsection{Geometric Constraints}
\label{sec:supp-validity}
For each sampled image triangle $\tau=(p_1,p_2,p_3)$, the backend constrains its reference-oriented ray determinant,
\begin{equation}
	\sigma_\tau\det[r_\theta(p_1),r_\theta(p_2),r_\theta(p_3)]\ge\epsilon_\tau,
	\label{eq:supp-area}
\end{equation}
where $\sigma_\tau$ is the reference orientation and $\epsilon_\tau$ the configured numerical margin.
These constraints prevent evaluated cells from collapsing or reversing orientation, i.e., folding; projection also checks the inverse branch.
They are sampled geometric constraints instead of a proof of global injectivity between all image points.

\subsection{Damped Schur Steps}
\label{sec:supp-schur}
For the local model of \suppmainref{eq:calibration-objective}{main-paper Sec.~3.3}, let $U,V$ be the damped camera/pose and landmark blocks, $W$ their cross block, and $g_x,g_y$ the corresponding gradients.
Because no factor couples different landmarks, $V$ is block diagonal. For an unconstrained trial step, eliminating the landmark increments gives~\cite{triggsBundleAdjustmentModern2000}
\begin{align}
	(U-W^\top V^{-1}W)\delta x & =-g_x+W^\top V^{-1}g_y,\nonumber \\
	\delta y                   & =-V^{-1}(g_y+W\delta x).
	\label{eq:supp-schur}
\end{align}
The first line eliminates the landmarks from the joint solve, leaving a system for only the ray map and camera poses; the second recovers each landmark update independently by back-substitution.
Levenberg-Marquardt damping enters before elimination: it increases the diagonals of $U$ and $V$ to limit the current update, not the displacement from the initial estimate.

\subsection{Progressive Retracking}
\label{sec:supp-screen-retrack}
\label{sec:supp-retracking}

\paragraph{View Construction.}
A retracking iteration resamples up to 12 pinhole views of $45^\circ$ half-FoV from the current ray map, choosing each view to cover the largest remaining priority-weighted solid angle.

\paragraph{Covariance Transport.}
For a tracked view pixel $q$, we evaluate the warp in \suppmainref{eq:retracking-warp}{main-paper Sec.~3.2} at its exact bearing rather than interpolating source columns across a seam.
Centered differences at offsets of 0.5 view pixels, with periodic displacements unwrapped, give its Jacobian $J_w$.
Conditional on this warp, the source-pixel covariance is
\begin{equation}
	\Sigma_p\simeq J_w\Sigma_qJ_w^\top.
	\label{eq:supp-retrack-covariance}
\end{equation}
We exclude invalid or out-of-image projections and unusable transported covariances.
New tracks have distinct identifiers; observations in overlapping views are not necessarily independent.
In \suppmainref{fig:retracking}{main-paper Fig.~3}, matches between frames 0 and 4 are fused by covariance for display only, without a confidence threshold.

\paragraph{Refinement after Retracking.}
A triangle already compressed before retracking may violate the usual minimum determinant in \cref{eq:supp-area} before refinement even starts. If the solver rejects the starting state, the relaxed policy retries once. It keeps each checked triangle's pre-retracking orientation and sets the required determinant magnitude to the smaller of the usual minimum and $0.5$ times its pre-retracking magnitude. This admits the compressed starting cell without allowing it to flip.

\subsection{Analytical Jacobians and Computational Acceleration}
\label{sec:supp-acceleration}
For a coefficient block $c_k$, the derivative of \cref{eq:reference-bspline} is
\begin{equation}
	\frac{\partial r_\theta}{\partial c_k}
	=\frac{\partial Q_\theta}{\partial c_k}\tilde r_\theta
	+Q_\theta D_v\operatorname{Exp}_{r_0}(v_\theta)T_0w_k,
	\label{eq:supp-bspline-jacobian}
\end{equation}
where $\tilde r_\theta=\operatorname{Exp}_{r_0}(v_\theta)$.
The first term retains the shared output-frame dependence; omitting it would change the camera Jacobian.
Combining this derivative with \suppmainref{eq:ray-map-update}{main-paper Sec.~3.3} gives the analytical reprojection Jacobian, including the anchor-ray dependence of \cref{eq:supp-anchor-point}.
The compiled solver batches residual evaluation, Jacobian assembly, and Schur elimination without constructing a dense image-by-parameter Jacobian.

\subsection{Effective Support}
\label{sec:supp-support}
In \suppmainref{eq:effective-support}{main-paper Sec.~3.1}, each distinct retained frame-landmark observation contributes once, even if it appears in several graph edges.
We set support to 0 outside the valid domain.
Counts in observations per control point are not divided by their maximum; comparisons across sessions assume the same grid and basis.
They measure neither independent sample count nor posterior variance.

\section{Experimental Construction and Evaluation}
\label{sec:supp-experiments}
\subsection{Camera Generators and Visibility}
\label{sec:supp-generators}
The following are withheld truth generators instead of solver initializers or family hints.
For clarity, this paragraph uses a $+z$-forward, $+y$-up ray $d=(d_x,d_y,d_z)$; a fixed coordinate conversion relates it to the estimator's convention.
With raster width $W$, square pixels, and declared principal point $(c_u,c_v)$, a $90^\circ$ horizontal pinhole uses
\begin{equation}
	\begin{aligned}
		u & =c_u+f\,d_x/d_z,              \\
		v & =c_v-f\,d_y/d_z,\qquad f=W/2,
	\end{aligned}
	\label{eq:supp-pinhole}
\end{equation}
with positive $d_z$ and in-raster visibility.
Image-edge versus pixel-center conventions are fixed in the generator manifest.
For the rendered-video circular fisheye of radius $R$, let $\vartheta=\operatorname{atan2}(\sqrt{d_x^2+d_y^2},d_z)$ and $\varphi=\operatorname{atan2}(d_y,d_x)$.
Then
\begin{equation}
	(u-c_u,v-c_v)=\sqrt{2}R\sin(\vartheta/2)
	(\cos\varphi,-\sin\varphi),
	\label{eq:supp-fisheye}
\end{equation}
for $0\le\vartheta\le\pi/2$; its diameter spans $180^\circ$.
The center is handled continuously.
This equisolid-angle law satisfies $dA=(R^2/2)d\Omega$, giving uniform solid-angle ray density per unit image area.
The fixed distortion bank instead uses an equidistant control, with radius $2R\vartheta/\pi$.
Equal radial angle increments do not give equal solid-angle increments; native-pixel and solid-angle weights are therefore distinct.

For ERP, longitude $\ell=\operatorname{atan2}(d_x,d_z)$ and latitude $\beta=\arcsin(d_y)$ give
\begin{equation}
	u=W\left(\frac{\ell}{2\pi}+\frac12\right),\qquad
	v=H\left(\frac12-\frac{\beta}{\pi}\right).
	\label{eq:supp-erp}
\end{equation}
The scorer handles the seam and poles; the estimator does not receive the generating equation.

\subsection{Perturbations and Distortion Severity}
\label{sec:supp-noise}
Pixel-matched Gaussian tracks use
\begin{equation}
	\hat p_i=p_i+L_i\xi_i,\qquad\xi_i\sim\mathcal N(0,I_2).
	\label{eq:supp-pixel-noise}
\end{equation}
Backends share the perturbation draws and outlier identities. The pixel-noise conditions cross per-axis standard deviations of $0,0.5,1,2$\,px with $0\%$ or $10\%$ outliers.
The generation record includes the boundary policy and counts of rejected and occluded observations.
Clipping perturbations to a mask changes their distribution and cannot still be called the original Gaussian model.

For angular matching, choose an orthonormal tangent basis $U_i$ at the truth ray $d_i$ and sample $\zeta_i\sim\mathcal N(0,\sigma_\alpha^2 I_2)$.
Here $\sigma_\alpha$ is in radians.
Set
\begin{equation}
	\tilde d_i=\operatorname{Exp}_{d_i}(U_i\zeta_i),\qquad
	\hat p_i=\pi_{\mathrm{GT}}(\tilde d_i),
	\label{eq:supp-angular-noise}
\end{equation}
when the same physical inverse branch remains visible.
The induced pixel covariance is spatially varying; locally, with $K_i=U_i^\top D_pr_{\mathrm{GT}}$,
\begin{equation}
	\Sigma_{p,i}\simeq\sigma_\alpha^2K_i^{-1}K_i^{-\top}.
	\label{eq:supp-noise-transport}
\end{equation}
Using a common nominal pixel covariance in that arm is an explicitly misspecified-noise comparison.
The correspondence ablation instead measures residuals on the evaluated sequence and compares 2 ways of perturbing exact pixels.\footnote{Track noise models are described in \cref{sec:supp-backend}.}

For image warps $h$, transform each frame by inverse sampling and each track by $p'=h(p)$.
The valid mask becomes $h(D)$, with interpolation and boundary handling recorded.
Parameterize severity by weighted RMS angular displacement over the common domain, using $r_{\mathrm{base}}(p)$ and $r_{\mathrm{base}}(h^{-1}(p))$ where both exist.
We record lost domain area separately.

\begingroup
\hmSamples{\textbf{0.02}}{\textbf{0.22}}{78}{}{}{}
\hmTightRules
\begin{table*}[t]
	\centering\footnotesize
	\setlength{\tabcolsep}{2.5pt}
	\suppwidthtable{19}{@{}lcccccccc>{\let\hmPair\suppPrintedPair}c}{
		\toprule
		\multirow{2}{*}{Method} & EuRoC~\cite{burri2016euroc}                                                    & TUM-VI~\cite{schubert2018tumvi}                                                   & KITTI-360~\cite{liao2023kitti360}                            & \multicolumn{3}{c}{TartanAir V2~\cite{wang2020tartanair,tartanairV2tools}}                         & \multicolumn{3}{c}{Replica~\cite{straub2019replica}}                                                                                                                                                                                                                                                                                                                                  \\
		\cmidrule(lr){5-7}\cmidrule(lr){8-10}
		& Pinhole                                                  & Fisheye                                                  & Pinhole                                                  & Pinhole                                                  & Fisheye                                               & ERP                                                      & Pinhole                                                  & Fisheye                                                  & ERP                                                      \\
		\midrule
		Coverage (\%)     & 100 (100)                                                & 100 (100)                                                & 97 (72)                                                  & 99 (69)                                                  & 100 (83)                                              & 97 (82)                                                  & 100 (97)                                                 & 100 (100)                                                & 93 (86)                                                  \\
		\midrule
		COLMAP~\cite{schonberger2016sfm}            & \cellcolor{rk038}\hmPair{0.37}{0.64}{}                   & \cellcolor{rk071}\hmPair{12.9}{0.35}{}                   & \cellcolor{rk012}\hmPair{2.86}{4.77}{}                   & \cellcolor{rk025}\hmPair{0.51}{0.61}{}                   & \cellcolor{rk043}\hmPair{1.25}{\textbf{0.22}}{}       & \cellcolor{hu}U                                          & \cellcolor{rk000}\hmPair{\textbf{0.02}}{\textbf{0.02}}{} & \cellcolor{rk043}\hmPair{1.12}{0.08}{}                   & \cellcolor{hu}U                                          \\
		GenSfM~\cite{wangStructureFromMotionNonParametricCamera2025} & \cellcolor{rk088}\hmPair{7.57}{10.2}{}                   & \cellcolor{rk100}\hmPair{41.1}{174}{\hmFail{044}{3}}     & \cellcolor{rk100}\hmPair{31.6}{67.1}{\hmFail{062}{6}}    & \cellcolor{rk088}\hmPair{11.1}{15.4}{\hmFail{108}{18}}   & \cellcolor{rk100}\hmPair{46.9}{136}{\hmFail{140}{30}} & \cellcolor{hu}U                                          & \cellcolor{rk100}\hmPair{37.5}{44.9}{\hmFail{081}{10}}   & \cellcolor{rk100}\hmPair{32.9}{126}{}                    & \cellcolor{hu}U                                          \\
		DroidCalib~\cite{hagemann2023droidcalib}        & \cellcolor{rk000}\hmPair{\textbf{0.09}}{\textbf{0.13}}{} & \cellcolor{rk014}\hmPair{0.47}{0.49}{}                   & \cellcolor{rk038}\hmPair{4.33}{6.35}{}                   & \cellcolor{rk000}\hmPair{\textbf{0.10}}{\textbf{0.16}}{} & \cellcolor{rk014}\hmPair{0.36}{0.62}{}                & \cellcolor{hu}U                                          & \cellcolor{rk025}\hmPair{0.06}{0.09}{}                   & \cellcolor{rk029}\hmPair{0.35}{0.60}{}                   & \cellcolor{hu}U                                          \\
		PRaDA~\cite{sinitsyn2025prada}             & \cellcolor{rk025}\hmPair{0.22}{0.32}{}                   & \cellcolor{rk029}\hmPair{1.02}{1.16}{}                   & \cellcolor{rk050}\hmPair{5.17}{6.60}{\hmFail{062}{6}}    & \cellcolor{rk075}\hmPair{7.88}{11.1}{\hmFail{144}{32}}   & \cellcolor{rk029}\hmPair{0.72}{1.06}{\hmFail{067}{7}} & \cellcolor{hu}U                                          & \cellcolor{rk062}\hmPair{3.09}{4.39}{\hmFail{140}{30}}   & \cellcolor{rk014}\hmPair{0.15}{0.21}{}                   & \cellcolor{hu}U                                          \\
		GeoCalib~\cite{veicht_geocalib_2024}          & \cellcolor{rk062}\hmPair{2.69}{4.04}{}                   & \cellcolor{rk086}\hmPair{19.3}{29.3}{}                   & \cellcolor{rk025}\hmPair{3.05}{4.27}{}                   & \cellcolor{rk062}\hmPair{4.19}{5.02}{}                   & \cellcolor{rk086}\hmPair{44.4}{66.2}{}                & \cellcolor{hu}U                                          & \cellcolor{rk038}\hmPair{1.14}{1.33}{}                   & \cellcolor{rk086}\hmPair{29.5}{45.7}{}                   & \cellcolor{hu}U                                          \\
		WildCamera~\cite{zhu2023wildcamera}        & \cellcolor{rk100}\hmPair{9.72}{17.3}{}                   & \cellcolor{hu}U                                          & \cellcolor{rk075}\hmPair{8.06}{15.1}{}                   & \cellcolor{rk100}\hmPair{14.4}{18.2}{}                   & \cellcolor{hu}U                                       & \cellcolor{hu}U                                          & \cellcolor{rk088}\hmPair{13.4}{16.7}{}                   & \cellcolor{hu}U                                          & \cellcolor{hu}U                                          \\
		AnyCalib~\cite{tirado-garinAnyCalibOnManifoldLearning2025}          & \cellcolor{rk050}\hmPair{0.41}{0.70}{}                   & \cellcolor{rk043}\hmPair{1.49}{2.18}{}                   & \cellcolor{rk062}\hmPair{6.44}{23.0}{}                   & \cellcolor{rk050}\hmPair{3.44}{4.04}{}                   & \cellcolor{rk057}\hmPair{5.21}{8.44}{}                & \cellcolor{hu}U                                          & \cellcolor{rk050}\hmPair{1.66}{1.92}{}                   & \cellcolor{rk057}\hmPair{2.55}{5.31}{}                   & \cellcolor{hu}U                                          \\
		UniK3D~\cite{piccinelliUniK3DUniversalCamera2025}            & \cellcolor{rk075}\hmPair{4.50}{8.92}{}                   & \cellcolor{rk057}\hmPair{4.74}{11.6}{}                   & \cellcolor{rk088}\hmPair{8.57}{15.9}{}                   & \cellcolor{rk038}\hmPair{3.21}{3.88}{}                   & \cellcolor{rk071}\hmPair{19.7}{31.4}{}                & \cellcolor{rk100}\hmPair{38.5}{62.2}{}                   & \cellcolor{rk075}\hmPair{6.31}{7.60}{}                   & \cellcolor{rk071}\hmPair{13.2}{23.8}{}                   & \cellcolor{rk100}\hmPair{12.6}{20.7}{}                   \\
		\midrule
		Ours              & \cellcolor{rk012}\hmPair{0.13}{0.21}{}                   & \cellcolor{rk000}\hmPair{\textbf{0.11}}{\textbf{0.18}}{} & \cellcolor{rk000}\hmPair{\textbf{0.56}}{\textbf{0.98}}{} & \cellcolor{rk012}\hmPair{0.11}{0.16}{}                   & \cellcolor{rk000}\hmPair{\textbf{0.19}}{0.39}{}       & \cellcolor{rk000}\hmPair{\textbf{0.15}}{\textbf{0.23}}{} & \cellcolor{rk012}\hmPair{0.04}{0.06}{}                   & \cellcolor{rk000}\hmPair{\textbf{0.02}}{\textbf{0.03}}{} & \cellcolor{rk000}\hmPair{\textbf{0.05}}{\textbf{0.05}}{} \\
		\bottomrule
	}
	\caption{\textbf{Calibration Accuracy on Observed Sensor Regions.} Unlike the full-domain benchmark, both alignment and scoring use only the observation mask. Coverage gives the mean and minimum percentages of valid support inside the mask across sequences.}
	\label{tab:supp-mask}
\end{table*}
\endgroup

\begin{table*}[t]
	\centering
	\footnotesize
	\setlength{\tabcolsep}{4pt}
	\suppwidthtable{4}{@{}l>{\raggedright\arraybackslash}m{.23\textwidth}>{\raggedright\arraybackslash}m{.47\textwidth}@{}}{
		\toprule
		Metric / Unit                                            & Quantity Measured                                                               & Invariance And Conditions For Comparison                                                                                                                            \\
		\midrule
		RE (px) $\downarrow$ & RMS pixel residual & Match raster scale, domain, poses, observations, and qualification criteria. \\
		NRE (\%) $\downarrow$ & $100\,\mathrm{RMS}(\Delta u/W,\Delta v/H)$ & Invariant to independent axis resizing, not cropping, changes in projection or FoV, or different residual support. \\
		Diagonal RE (\%) $\downarrow$ & $100\,\mathrm{RE}/\sqrt{W^2+H^2}$ & Invariant only to isotropic resizing; unequal axis scales change the weighting of residual directions. \\
		Sensor-Plane RMS (mm) $\downarrow$ & $\mathrm{RMS}(L_u\Delta u/W,L_v\Delta v/H)$ & Known pixel pitches remove raster dependence. Physical sensor distances need not imply equal angular errors. \\
		Mean Angular Error ($^\circ$) $\downarrow$ & Mean aligned angular error over valid reference pixels & Removes projection units and 1 global camera-axis rotation. Each valid reference pixel counts equally. Match the scoring domain and invalid-ray policy. \\
		P90 Angular Error ($^\circ$) $\downarrow$ & 90th percentile of pixel angular errors & Use the same angular conditions as Mean. Averaging trial P90s does not give the pooled P90. \\
		Median Angular Error ($^\circ$) $\downarrow$ & Median pixel angular error & Same angular conditions; can hide a large error tail. Not reported separately. \\
		Angular RMS ($^\circ$) $\downarrow$ & Root mean squared angle & Same angular conditions; weights large errors more than Mean. Chordal alignment minimizes a different loss. \\
		Squared Chordal Loss (Unitless) $\downarrow$ & $\sum_p\|r_{\rm GT}-Qr_{\rm est}\|^2$ & Fits 1 proper rotation; per-ray loss is $2-2\cos\epsilon$, not the mean or squared angle. \\
		Full Exceedance AUC (\%$\!\cdot\!{}^\circ$) $\downarrow$ & $\int_0^{180^\circ}100\Pr(\epsilon>t)\,dt$ & Equals $100\times$ Mean over the same scored pixels; converting angle units also rescales the integration axis. \\
		CDF-AUC (Unitless) $\uparrow$ & $\tau^{-1}\int_0^\tau\Pr(\epsilon\le t)\,dt$ & Match cutoff and support. Equals $1-\mathbb E[\min(\epsilon,\tau)]/\tau$, not generally a rescaling of full-range Mean. \\
		ME (px) / nME (\%) $\downarrow$ & Mean GT-projection displacement of estimated rays & ME scales with pixels. Axis normalization removes resizing, not angular magnification. Omitted as a redundant ray discrepancy. \\
		EME (px$^2$), Root EME (px) $\downarrow$ & Expected rotation-compensated mapping discrepancy & Depends on calibration uncertainty, projection, and sampling; not measured truth error or dense GT ME. \\
		Flow EPE (px) $\downarrow$ & Mean correspondence endpoint distance & Measures frontend error, not intrinsic error. Match raster, domain, observations, and noise. \\
		Angular EPE ($^\circ$) $\downarrow$ & Endpoint discrepancy in reference-ray angles & Removes pixel units, not dependence on angular support, reference geometry, or task. Does not compare estimated and GT rays. \\
		ATE (m) $\downarrow$ & Position RMSE after 1 Sim(3) & Removes global monocular scale and world gauge, not scale drift. Path length and motion difficulty still matter. \\
		RPE Translation (m) $\downarrow$ & Relative translation RMSE at 1~s & Use 1 trajectory scale, camera-axis convention, and interval; do not refit scale per pair. \\
		RPE Rotation ($^\circ$) $\downarrow$ & Relative rotation RMSE at 1~s & Scale-free and invariant to world rotation, not camera-axis changes. Apply 1 fixed ray-map gauge to every pose. \\
		Completion (\%) $\uparrow$ & Completed runs / selected runs & Match the roster and completion criteria; report accuracy separately. \\
		\bottomrule
	}

	\caption{\textbf{Metric Definitions and Invariances.} Some metrics coincide under certain conditions, and many are not comparable across imaging resolutions or distortion patterns.}
	\label{tab:supp-metrics}
\end{table*}

\subsection{Angular Error and Failure Accounting}
\label{sec:supp-evaluation}
All methods are evaluated on a fixed valid sensor domain, independent of the observations admitted during calibration.
Let $a_p=r_{\mathrm{GT}}(p)$ and $b_p=r_\theta(p)$ be unit rays.
Every valid reference pixel counts equally for every method, including on ERP images: we measure error per sensor pixel, not per unit solid angle. To remove the arbitrary camera-axis rotation, we fit a single proper rotation $Q$ by minimizing $\sum_p\|a_p-Qb_p\|^2$ over pixels with an estimated ray.
The aligned geodesic error is $\epsilon_p=\arccos(\operatorname{clip}(a_p^\top Qb_p,-1,1))$, in degrees.
For the $N$ valid reference pixels, Mean is the arithmetic average and P90 is the smallest angle containing at least 90\% of the errors:
\begin{align}
	\mu    & =\frac{1}{N}\sum_p\epsilon_p,\nonumber                                   \\
	q_{.9} & =\inf\!\left\{t:\frac{1}{N}\sum_p\mathbf1[\epsilon_p\le t]\ge.9\right\}.
	\label{eq:supp-angular-summary}
\end{align}
A missing estimate receives $\epsilon_p=180^\circ$ in both summaries; it does not enter the rotation fit.
Whole runs without an output are counted separately as failures, not converted into all-$180^\circ$ maps.
Within a dataset-camera group we average the sequence Means and P90s separately: an averaged P90 is not a percentile of pooled pixels. The distortion and ablation tables use different sets of sequences.\footnote{The sequences included in each average are specified in \cref{sec:supp-benchmark-tables,sec:supp-ablation-track-admission}.}

\paragraph{Visualization.}
Hue indicates tangent error direction and saturation $m/(m+1^\circ)$ indicates angular magnitude $m$, using 1 scale for all methods~\cite{schopsWhyHaving100002020}.
An error of $0^\circ$ is gray; invalid sensor regions are excluded by the fixed mask.
Result-cell backgrounds rank methods within the same comparison group; runtime shading indicates cost magnitude.
\label{sec:supp-table-colors}

\subsection{Observation Mask}
\label{sec:supp-observation-mask}
We construct 1 binary mask per input from its frames and reference camera, independently of every calibration output.
From 48 frame pairs evenly spaced over the pool, each pair 4 pool frames apart, a pixel of the first frame counts as observed in a pair when 3 conditions hold:
the image has structure there (minimum eigenvalue of the $7\times7$ structure tensor at least $10^{-4}$ on $[0,1]$ intensities);
RoMa v2 matches it with overlap above $0.5$ and an endpoint standard deviation of at most 2\,px;
and the match passes a geometric check. For this check we convert both matched pixels to unit rays using the reference camera. RANSAC fits an essential matrix directly to the ray pairs, without projecting them onto a pinhole image plane. We keep a match if the target ray lies within $2\alpha_p$ of its predicted epipolar great circle, where $\alpha_p$ is half the angle between the reference rays 1 pixel to the left and right of the source pixel.
The observed pixels are spread to the region they determine with the same cubic B-spline grid as the reference ray map: a control is constrained once its accumulated B-spline weight from observed pixels reaches that of a single observation at the control itself, $(4/6)^2$, and a pixel enters the mask when at least 50\% of its B-spline weight lies on constrained controls.
Unlike \suppmainref{tab:baselines}{main-paper Table~2}, which uses the full valid sensor domain, \cref{tab:supp-mask} refits the rotation and recomputes Mean/P90 inside this common mask for every method, retaining the missing-ray penalty there. Coverage reports the mean masked fraction across sequences, followed by the minimum; the 9 group means range from 93 to 100\%.
For our method, full-domain versus masked Mean/P90 is $0.23/0.35^\circ$ versus $0.15/0.23^\circ$ on TartanAir ERP, and $0.59/1.04^\circ$ versus $0.56/0.98^\circ$ on KITTI-360.

\section{Metric Definitions and Dataset Protocol}
\label{sec:supp-metrics-data}
\subsection{Evaluation Measures}
\label{sec:supp-metric-survey}
\cref{tab:supp-metrics} distinguishes ray-direction error from correspondence error, pixel prediction error, and trajectory error, and gives their units.

\subsection{Reprojection Diagnostics}
\label{sec:supp-nre}
With the camera and trajectory fixed, triangulate each point from fitting observations and evaluate predictions on separate observations.
For residual $\delta_i=(\Delta u_i,\Delta v_i)$ on the qualified evaluation set $\mathcal H$,
\begin{align}
	\mathrm{RE}  & =\sqrt{\frac1{|\mathcal H|}\sum_i\|\delta_i\|^2},\label{eq:supp-re-pixel} \\
	\mathrm{NRE} & =100\sqrt{\frac1{|\mathcal H|}\sum_i[(\Delta u_i/W)^2+(\Delta v_i/H)^2]}.
	\label{eq:supp-nre}
\end{align}
RE uses original-image pixels; NRE is the percentage RMS displacement in the unit rectangle, with ERP longitude differences wrapped to $[-W/2,W/2)$. Both lenses in \cref{tab:supp-downstream-roster-tartanair-v2} use a $512\times512$ VO raster, so their NRE is exactly $100\,\mathrm{RE}/512$ on the same held-out observations with qualified projections for all 5 cameras. Missing projections reduce coverage rather than contributing 0 error. E denotes estimated poses; G denotes ground truth poses when estimated poses are unavailable. Each lens-camera NRE average uses its E rows across all 44 trajectories, including partial runs; G rows are not pooled with them.

%

\subsection{Comparison Scope}
\label{sec:supp-ray-metrics}
At unchanged physical support and weights, resizing the imaging resolution leaves angular error unchanged. An anisotropic resize also preserves NRE when predictions and observations transform together, but the same normalized pixel displacement can subtend different angles across lenses, especially with different distortion profiles. NRE still depends on the tracks, poses, and triangulation.

\subsection{Downstream Evaluation with GT-Fitted Cameras}
\label{sec:supp-downstream}
For each of the 44 TartanAir trajectories\footnote{Sequence selection criteria are in \cref{sec:supp-data-selection}.}, the multimodal-density and shear generators (\cref{eq:supp-multimodal,eq:supp-shear}) resample the first 128 frames (12.8\,s) at $512\times512$.

\paragraph{Direct Ray Map Fitting.}
We fit each camera once per GT ray map. Radtan, Kannala-Brandt (KB), and COLMAP's 12-parameter thin-prism fisheye use the best angular fit: the largest neighboring-ray angle must not exceed 3 times the target's, and every pixel for which the fitted model returns a valid ray must round-trip within 0.5\,px. These are attained fits instead of certified global minima.
The $32\times32$ B-spline fits 2,048 coefficients by linear least squares at all valid pixel centers and passes the continuity check on both lenses.
At the estimator resolution ($16\times16$), direct fits to the multimodal and shear maps reach Mean errors of $0.05^\circ$ and $0.06^\circ$, respectively; at $24\times24$ the errors are $0.01^\circ$ and $0.03^\circ$. We score all fits on the VO raster using aligned angular error. Fitting the same B-spline on the bank raster gives the same scores to rounding.\footnote{Angular error metrics are defined in \cref{sec:supp-evaluation}.} Point symmetry makes the thin-prism and KB rays identical on multimodal; on shear they differ by at most $4\times10^{-8}$ degrees.

\paragraph{GT-Fitted Camera VO.}
All columns, including the generating-map control, use the same RoMa v2 chained tracks without reference-based rectification. Each camera converts the tracked pixels into unit viewing directions. From directions matched across the initial keyframes, VO estimates camera rotations and positions up to scale, then triangulates the starting landmarks. It uses neither GT poses nor GT depths. VO inserts a keyframe every 3 frames and optimizes an 8-keyframe window with a $0.5^\circ$ Huber scale and a $2^\circ$ outlier threshold. Tracking ends below 12 inlier tracks without restart or relocalization. The 2 oldest window keyframes stay fixed; observations in up to 24 older fixed keyframes act as anchors. On clips of at most 160 frames, including these runs, a final 30-iteration LM adjustment refines tracked poses and landmarks with the first keyframe fixed. Intrinsics remain fixed throughout.

\begin{table*}[t]
	\centering\footnotesize
	\setlength{\tabcolsep}{4pt}
	\suppwidthtable{8}{@{}lccc>{\raggedright\arraybackslash}m{.41\textwidth}@{}}{
		\toprule
		Distortion         & Excluded/Kept & Track Lifespan $\uparrow$  & Epipolar Error (px) $\downarrow$ & Excluded Trajectories                                                                                                                                                               \\
		\midrule
		Multimodal Density & 13/31      & 12.8/38.7 & 0.26/0.21 & AmusementPark, EndofTheWorld, FactoryWeather, HongKong, OldScandinavia, Ruins, SF\,Autumn, SF\,SummerNight, SF\,Winter, Sewerage, Supermarket; \emph{Easy:} SF\,Autumn, Supermarket \\
		Non-Radial Shear   & 6/38       & 17.7/41.5 & 0.09/0.07 & AmusementPark, BrushifyMoon, EndofTheWorld, Ruins, Supermarket; \emph{Easy:} SF\,Autumn                                                                                             \\
		\bottomrule
	}

	\caption{\textbf{Trajectories Completed by No Camera.} On TartanAir V2~\cite{wang2020tartanair,tartanairV2tools}, track lifespan (in frames) and epipolar error (in pixels) report excluded/kept medians. Track lifespan is observation-weighted. Unmarked clips are Data\_hard; SF abbreviates SeasonalForest.}
	\label{tab:supp-downstream-excluded}
\end{table*}

\paragraph{Trajectory Error and Completion.}
For estimated centers $\hat c_t$ and reference centers $c_t^*$ at matched timestamps, fit 1 proper global similarity $(s,H,b)$ to the entire sequence and report
\begin{equation}
	\mathrm{ATE}=\sqrt{\frac{1}{T}\sum_{t=1}^{T}
		\norm{sH\hat c_t+b-c_t^*}^{2}}.
	\label{eq:supp-downstream-ate}
\end{equation}
This alignment removes the monocular world gauge~\cite{zhang2018trajectory}; no relative-pose pair gets its own scale.

\paragraph{Relative Pose Error and the Camera-Axis Gauge.}
Fix $Q$ from rotation alignment on the calibration reference grid.
For camera-to-world rotations $\hat R_t$ and the world-alignment rotation $H$, express the poses as
\begin{equation}
	\tilde R_t=H\hat R_tQ^\top,\qquad
	\tilde c_t=sH\hat c_t+b.
	\label{eq:supp-pose-gauge}
\end{equation}
With $T_t^*=(R_t^*,c_t^*)$ and $\tilde T_t=(\tilde R_t,\tilde c_t)$, define
\begin{equation}
	E_{ij}=\bigl((T_i^*)^{-1}T_j^*\bigr)^{-1}
	\bigl(\tilde T_i^{-1}\tilde T_j\bigr).
	\label{eq:supp-rpe}
\end{equation}
Translation and rotation RPE are $\sqrt{\operatorname{mean}\|\operatorname{trans}E_{ij}\|^2}$ metres and $\sqrt{\operatorname{mean}\angle(\operatorname{rot}E_{ij})^2}$ degrees, respectively.
Pairs use matched timestamps 1\,s apart.

A trajectory is complete only if all 128 frames are posed. F denotes failed VO. The $\ddagger$ rows in \cref{tab:supp-downstream-roster-tartanair-v2} were completed by no camera; removing them gives completion denominators of 31 for multimodal and 38 for shear, but does not change either the ATE or the RPE mean.
\cref{tab:supp-downstream-excluded} lists these trajectories; track lifespan is $\sum L^2/\sum L$ over tracks of length $L$, and epipolar error is converted to pixels with the lens's median angular pitch.

The Average VO columns for the GT-fitted cameras reproduce \suppmainref{tab:downstream}{main-paper Table~4} on each model's own completed trajectories; its NRE columns are separate held-out prediction diagnostics. For a matched comparison, restrict each baseline and ours to the trajectories both complete. On multimodal, KB and thin-prism each share 20 trajectories with ours; their mean ATE is $1.8\times$ ours and their mean rotational RPE is $2.6\times$ ours on those same trajectories. On shear, our mean ATE is 0.69\,m on Radtan's 6 completions and 0.98\,m on the 5 completed by KB and thin-prism, compared with 4.15, 2.70, and 2.67\,m for the respective fits. Ours and the generating map complete identical trajectory sets on both lenses (27 and 38).

\subsection{Sequence Roster}
\label{sec:supp-data-selection}
\paragraph{Selection Rule.}
Sequences are excluded only if RoMa v2, our matcher, was trained on them; training exposure of the baselines is not used as a criterion.
Each sequence contributes its first 60\,s (the whole trajectory if shorter) as the input pool shared by all methods; frame selection within the pool is method-specific.

\paragraph{Synthetic.}
TartanAir V2 contributes the first available easy and hard trajectories from each of 22 held-out environments (44 trajectories). Replica contributes a 600-frame trajectory from each of 10 scenes with complete meshes. Both datasets use the same 3 cameras: a $512\times512$ pinhole, a $512\times512$ fisheye, and a $1024\times512$ ERP. The reference is the ray map used to generate each image.

\paragraph{Real.}
We use both cameras from 11 EuRoC recordings and 16 TUM-VI recordings, and the front stereo pair from 9 KITTI-360 drives. For evaluation we use the released calibrations, not exact ray ground truth. No method receives reference intrinsics, reference poses, or IMU measurements. The per-sequence tables identify each recording and camera (\cref{tab:supp-bench-euroc,tab:supp-bench-tumvi,tab:supp-bench-kitti360}).

\paragraph{Synthetic Distortion Configurations.}
Pinhole and fisheye bases receive radial, tangential, or combined Brown distortion~\cite{brown1966decentering} at 2 levels:
$(k_1,k_2)=(0.10,0.01)/(0.30,0.03)$ and $(p_1,p_2)=(0.015,-0.010)/(0.045,-0.030)$.
For a base map $r_{\mathrm{base}}$ and image-plane warp $h$, the distorted map is $r_{\mathrm{base}}\circ h^{-1}$ on $h(D)$.
The multimodal fisheye has radial law
\begin{equation}
	\begin{gathered}
		\vartheta(s)=\frac\pi2\left(s-\frac{0.85\sin(2\pi m s)}{2\pi m}\right),\\
		m=2,\quad s\in[0,1],
	\end{gathered}
	\label{eq:supp-multimodal}
\end{equation}
whose derivative is positive.
The non-radial fisheye uses an invertible triangular shear,
\begin{equation}
	\begin{gathered}
		u=x+a\sin(\pi y),\quad v=y+b\sin(\pi u),\\
		(a,b)=(0.40,-0.30).
	\end{gathered}
	\label{eq:supp-shear}
\end{equation}
The remaining cameras are an ERP rotated by $-135^\circ$ and a Hyperbolic Mirror modeled by a central unified camera with $\xi=0.98$.
Non-panoramic images use $512^2$ pixels, ERP uses $1024\times512$, and each camera retains its valid sensor mask, including irregular or annular boundaries.
Frames, trajectories, and generating maps are shared across methods; ground-truth rays are used for evaluation, not video calibration.

\section{Ablation Studies}
\label{sec:supp-ablations}

The correspondence-quality, representation, and motion studies exclude near-correct starts: before calibration, we discard candidate maps whose full-domain Mean angular error after rotation alignment is below $10^\circ$. The solver ranks and refines the eligible candidates using tracks, not GT rays.

\subsection{Controlled Correspondence Quality}
\label{sec:supp-backend}
\begin{table}[!t]
	\centering\small
	\hmTightRules
	\setlength{\tabcolsep}{3pt}
	\suppwidthtable{7}{@{}llcc}{
		\toprule
		Camera  & Tracks                           & Mean/P90 ($^\circ$) $\downarrow$ & NRE (\%) $\downarrow$ \\
		\midrule
		Pinhole & \multirow{3}{*}{Exact GT}           & \cellcolor{rk000}0.118/0.222 & \cellcolor{rk000}0.128 \\
		Fisheye &                                  & \cellcolor{rk000}0.132/0.227 & \cellcolor{rk000}0.063 \\
		ERP     &                                  & \cellcolor{rk000}0.031/0.017 & \cellcolor{rk000}0.012 \\
		\midrule
		Pinhole & \multirow{3}{*}{\shortstack[l]{Shuffled Frontend\\Residuals}} & \cellcolor{rk067}0.236/0.426 & \cellcolor{rk067}0.232 \\
		Fisheye &  & \cellcolor{rk033}0.215/0.381 & \cellcolor{rk033}0.116 \\
		ERP &  & \cellcolor{rk067}0.372/0.919 & \cellcolor{rk033}0.377 \\
		\midrule
		Pinhole & \multirow{3}{*}{\shortstack[l]{Fitted Gaussian\\Noise}} & \cellcolor{rk033}0.179/0.300 & \cellcolor{rk033}0.208 \\
		Fisheye &  & \cellcolor{rk100}0.325/0.574 & \cellcolor{rk100}0.183 \\
		ERP &  & \cellcolor{rk100}0.452/1.125 & \cellcolor{rk067}0.440 \\
		\midrule
		Pinhole & \multirow{3}{*}{Video Extracted} & \cellcolor{rk100}0.241/0.415 & \cellcolor{rk100}0.240 \\
		Fisheye &  & \cellcolor{rk067}0.287/0.503 & \cellcolor{rk067}0.162 \\
		ERP &  & \cellcolor{rk033}0.318/0.809 & \cellcolor{rk100}0.531 \\
		\bottomrule
	}
	\caption{\textbf{Controlled Correspondence Quality.} Only the pixel coordinates vary within each camera. Exact GT and video rows report 1 fit each; shuffled and Gaussian rows average 3 seeds on the same trajectory. Each fit is scored over the full ray domain and by direct NRE on valid GT landmark projections.}
	\label{tab:camera-recovery}
\end{table}

\begingroup
\hmTightRules
\newcommand{\bothsmall}{$<\!10^{-4}$}
\begin{table*}[t]
	\centering\small
	\setlength{\tabcolsep}{2pt}
	\newcommand{\wideSuppRepresentation}{%
		\toprule
		\multirow{2}{*}{Ray Function} & \multicolumn{3}{c}{Direct GT Fit ($\approx$4k Parameters)} & \multicolumn{3}{c}{BA from Tracks} \\
		\cmidrule(r){2-4}\cmidrule(l){5-7}
		& Pinhole $\downarrow$ & Fisheye $\downarrow$ & ERP $\downarrow$ & Parameters & Error $\downarrow$ & Recovery $\uparrow$ \\
		\midrule
		Tangent B-Spline & \cellcolor{hc000}\bothsmall & \cellcolor{hc000}\bothsmall & \cellcolor{hc000}\bothsmall & 512 & \cellcolor{hc091}0.894/1.856 & \cellcolor{rk000}8/9 \\
		Spherical Harmonics & \cellcolor{hc000}\bothsmall & \cellcolor{hc000}\bothsmall & \cellcolor{hc000}\bothsmall & 507 & \cellcolor{hc184}18.159/29.303 & \cellcolor{rk025}3/9 \\
		Neural Ray Map & \cellcolor{hc003}0.0058/0.0103 & \cellcolor{hc006}0.0104/0.0179 & \cellcolor{hc004}0.0075/0.0137 & 515 & \cellcolor{hc183}17.620/38.152 & \cellcolor{rk025}3/9 \\
		6-Chart Atlas & \cellcolor{hc001}0.0015/0.0027 & \cellcolor{hc007}0.0120/0.0232 & \cellcolor{hc000}0.0008/0.0015 & 504 & \cellcolor{hc196}27.177/42.703 & \cellcolor{rk075}1/9 \\
		Single-Chart Affine & \cellcolor{hc000}0.0002/0.0004 & \cellcolor{hc000}0.0005/0.0009 & \cellcolor{hc000}\bothsmall & 512 & \cellcolor{hc216}50.640/85.729 & \cellcolor{rk100}0/9 \\
		\bottomrule
	}%
	\suppwidthtable{13}{@{}l*{6}{c}}{\wideSuppRepresentation}
	\caption{\textbf{Representation Capacity and Recovery from Tracks.} Representable does not necessarily mean recoverable from actual BA. Direct fits use GT ray maps; BA uses tracks alone and is not initialized from those fits. Errors are angular Mean/P90 in degrees. BA errors average over returned maps; recovery counts Mean below $5^\circ$ over all attempts.}
	\label{tab:supp-representation}
\end{table*}
\endgroup

We ran the full RGB pipeline on all 600 frames of CarWelding/easy/P000 (TartanAir V2~\cite{wang2020tartanair,tartanairV2tools}). It independently selected 32 frames per camera and obtained full-domain Mean errors of $0.023^\circ$, $0.052^\circ$, and $0.071^\circ$ for pinhole, equisolid fisheye, and ERP, respectively.

For \cref{tab:camera-recovery}, we use GT depth at each track's anchor pixel and GT poses to project the same 3D point into subsequent frames. We reject unreliable depth at surface boundaries and check the projected point against target-frame depth to remove occluded observations. For visible points, we measure each signed 2D residual as the observed RoMa pixel minus this projection, wrapping horizontal differences at the ERP seam. \emph{Exact GT} uses the projected pixels; \emph{Video Extracted} uses the observed pixels.

The 2 noise controls start from the exact pixels and leave the anchors unchanged. \emph{Shuffled Frontend Residuals} permutes the measured nonanchor vectors without replacement within each camera. This preserves the empirical error distribution, including its tails, but breaks the association with track, frame, location, and confidence. \emph{Fitted Gaussian Noise} instead draws each perturbation independently from a bivariate Gaussian fitted to the same vectors, retaining their signed mean and full covariance, not their empirical tails or temporal correlations. Both controls keep pixels in the valid domain (by swapping assignments or redrawing, respectively).

All 4 inputs share observation identities, weights, covariances, and solve budgets. We enable Iterative Track Admission and disable retracking. Within each camera the final solves used identical observations (4,134 pinhole, 2,036 fisheye, 3,750 ERP). Exact pixels gave the lowest Mean for all 3 cameras. For fisheye, all 3 shuffles improved Mean over measured RoMa tracks, but each also changed the initial map selected by screening; the gain cannot be attributed to final BA alone. For ERP, all 6 perturbations increased Mean despite reducing direct NRE.


\subsection{Ray Representation}
\label{sec:supp-ablation-representation}
We fit the 90$^\circ$ pinhole, 180$^\circ$ equisolid fisheye, and full ERP ray maps from \suppmainref{tab:baselines}{main-paper Table~2} on every valid pixel, without rotational alignment (\cref{tab:supp-representation}). At roughly 4k parameters, all 5 families attain both Mean and P90 below $0.024^\circ$ on every camera. The direct fits use a degree-7 tangent spline, normalized Cartesian SH, and topology-matched neural, atlas, and affine models. The 6-chart fit uses a 6-parameter sensor-plane base for bounded views and a fixed ERP base for the sphere. These supervised fits measure capacity, not recovery from tracks.

Separately, each backend receives the same exact 2D correspondences from 3 landmark draws along the recorded CarWelding trajectory.\footnote{Camera motion and track sampling are described in \cref{sec:supp-ablation-motion}.} No GT fit, pose, or landmark initializes BA. We encode the generic starting maps in each representation before the eligibility check. B-spline uses staged Schur-LM, whereas the SH pipeline jointly updates camera and scene parameters with L-BFGS-B. Available starts, topology, and admitted observations also differ, so the track comparison measures recovery by the implemented pipelines. B-spline recovers 8 maps, of which 2 pass its convergence checks; Cartesian SH and the neural map recover only ERP, from a cylindrical start at the eligibility boundary.

\subsection{Iterative Track Admission}
\label{sec:supp-ablation-track-admission}
\label{sec:supp-admission}
When reconsidering a pending track, we refit its range with rays and poses fixed; its anchor, pixel measurements, and identifier do not change.
\suppmainref{tab:ablation}{Main-paper Table~5} reports Mean and P90 changes for the 10 high-severity cameras; Full reuses the distortion-study runs. For each camera, errors average Mean and P90 separately on the sequences where all 3 variants have full-domain Mean $<5^\circ$; the threshold selects sequences, not pixels. Each variant's failure rate counts inaccurate and missing outputs over all attempts. Thus Full can differ from \suppmainref{tab:distortion}{main-paper Table~3}, which averages each method's own successes.
The w/o ITA variant tests each candidate track once, when the solve is initialized, and discards tracks lacking positive-range triangulation for the rest of that solve.
Without ITA, fewer sequences reach $1^\circ$ on the shear and multimodal fisheyes ($64.8\%$ and $29.6\%$ versus $81.5\%$ and $42.6\%$), and the outer-field error of the shear fisheye nearly doubles (\cref{tab:supp-ablation-rates}).

\paragraph{Controlled Admission Study.}
To isolate ITA, we generate exact correspondences for the 10 cameras of \suppmainref{tab:ablation}{main-paper Table~5} from their GT ray maps: points of a random static scene, 3-8\,m around a smooth 32-frame trajectory, are located in every frame by inverting the GT map. We observe each of the 5 scenes with general motion and with translation reduced to 20\% (low parallax), with exact and with 1-pixel Gaussian-perturbed tracks. The production backend solves each set either from the standard bank screened on tracks, as in the video pipeline, or from a single equidistant map with rotation-aligned Mean angular error above $10^\circ$ (the distant start); retracking is off because there are no images.
From distant starts, only 40-60\% of the tracks ultimately admitted by ITA pass the positive-range test at initialization on 7 of the 9 bounded cameras.
Without ITA the others are never used; pooled over the 9 bounded cameras, the fraction within $0.5^\circ$ falls from 35\% to 13\% with general motion and from 19\% to 3\% at low parallax, and from the initialization bank, ITA matters most at low parallax (63\% versus 48\%), e.g., 60\% versus 10\% on the multimodal fisheye (\cref{tab:supp-ita-controlled} lists each camera).
On the catadioptric camera, distant starts fail with and without ITA.

\begingroup
\ifdefined\suppAppendixTables
	\par\noindent\begin{minipage}{\linewidth}
	\captionsetup{type=table}
\else
	\begin{table*}[t]
\fi
\centering\footnotesize
\setlength{\tabcolsep}{4pt}
\hmTightRules
\makeatletter
\newcommand{\cameraGroupDivider}[1]{%
	\tikz[overlay]{%
		\draw[line width=\arrayrulewidth]
		(-\tabcolsep,\dimexpr\ht\@arstrutbox-1pt\relax) to
		(-\tabcolsep,\dimexpr\ht\@arstrutbox-#1\ht\@arstrutbox-#1\dp\@arstrutbox+1pt\relax);
	}%
}
\makeatother
\suppwidthtable{19}{@{}ll*{8}{c}}{
	\toprule
	\multirow{4}{*}{Camera} & \multirow{4}{*}{Distortion} & \multicolumn{8}{c}{Solves Within $0.5^\circ$ Mean (\%) $\uparrow$} \\
	\cmidrule(l){3-10}
	& & \multicolumn{4}{c}{Distant Start ($>10^\circ$)} & \multicolumn{4}{c}{Initialization Bank} \\
	\cmidrule(lr){3-6}\cmidrule(l){7-10}
	& & \multicolumn{2}{c}{General} & \multicolumn{2}{c}{Low Parallax} & \multicolumn{2}{c}{General} & \multicolumn{2}{c}{Low Parallax} \\
	\cmidrule(lr){3-4}\cmidrule(lr){5-6}\cmidrule(lr){7-8}\cmidrule(l){9-10}
	& & Full & w/o ITA & Full & w/o ITA & Full & w/o ITA & Full & w/o ITA \\
	\midrule
	\multirow{3}{*}{Pinhole} & \cameraGroupDivider{3}Radial & \cellcolor{rk000}5 & \cellcolor{rk100}0 & \cellcolor{rk000}5 & \cellcolor{rk100}0 & \cellcolor{rk000}90 & \cellcolor{rk100}80 & \cellcolor{rk000}60 & \cellcolor{rk100}50 \\
	& Tangential & \cellcolor{rk000}52 & \cellcolor{rk100}0 & \cellcolor{rk000}15 & \cellcolor{rk100}2 & \cellcolor{rk000}100 & \cellcolor{rk000}100 & \cellcolor{rk000}70 & \cellcolor{rk000}70 \\
	& Radial + Tangential & \cellcolor{rk000}10 & \cellcolor{rk100}0 & \cellcolor{rk000}5 & \cellcolor{rk100}0 & \cellcolor{rk000}70 & \cellcolor{rk000}70 & \cellcolor{rk000}80 & \cellcolor{rk100}70 \\
	\midrule
	\multirow{5}{*}{Fisheye} & \cameraGroupDivider{5}Radial & \cellcolor{rk000}56 & \cellcolor{rk100}18 & \cellcolor{rk000}44 & \cellcolor{rk100}4 & \cellcolor{rk000}90 & \cellcolor{rk000}90 & \cellcolor{rk000}100 & \cellcolor{rk100}70 \\
	& Tangential & \cellcolor{rk000}70 & \cellcolor{rk100}50 & \cellcolor{rk000}26 & \cellcolor{rk100}18 & \cellcolor{rk000}100 & \cellcolor{rk100}80 & \cellcolor{rk000}70 & \cellcolor{rk100}60 \\
	& Radial + Tangential & \cellcolor{rk000}70 & \cellcolor{rk100}26 & \cellcolor{rk000}48 & \cellcolor{rk100}2 & \cellcolor{rk000}100 & \cellcolor{rk000}100 & \cellcolor{rk000}100 & \cellcolor{rk100}80 \\
	& Multimodal & \cellcolor{rk000}17 & \cellcolor{rk100}12 & \cellcolor{rk000}12 & \cellcolor{rk100}0 & \cellcolor{rk000}100 & \cellcolor{rk100}80 & \cellcolor{rk000}60 & \cellcolor{rk100}10 \\
	& Non-Radial Shear & \cellcolor{rk000}36 & \cellcolor{rk100}3 & \cellcolor{rk000}14 & \cellcolor{rk100}0 & \cellcolor{rk100}40 & \cellcolor{rk000}50 & \cellcolor{rk000}30 & \cellcolor{rk100}10 \\
	\midrule
	ERP & Rotated & \cellcolor{rk000}6 & \cellcolor{rk100}0 & \cellcolor{rk000}0 & \cellcolor{rk000}0 & \cellcolor{rk000}100 & \cellcolor{rk000}100 & \cellcolor{rk000}50 & \cellcolor{rk000}50 \\
	\midrule
	Catadioptric & Hyperbolic Mirror & \cellcolor{rk000}6 & \cellcolor{rk000}6 & \cellcolor{rk000}1 & \cellcolor{rk000}1 & \cellcolor{rk000}50 & \cellcolor{rk100}40 & \cellcolor{rk000}10 & \cellcolor{rk000}10 \\
	\bottomrule
}
\caption{\textbf{Controlled Track Admission Study.} Percentage of solves within $0.5^\circ$ Mean on exact correspondences generated from the GT ray maps of the cameras in \suppmainref{tab:ablation}{main-paper Table~5}, pooling 5 scenes and noise-free and 1-pixel noisy tracks. Distant Start uses an equidistant cold start. Low Parallax: translation reduced to 20\%. Backgrounds compare Full vs w/o ITA in each setting.}
\label{tab:supp-ita-controlled}
\ifdefined\suppAppendixTables
	\end{minipage}\par\addvspace{\floatsep}
\else
	\end{table*}
\fi
\endgroup

\begingroup
\hmSamples{00.000}{00.000}{}{}{}{}
\hmTightRules
\begin{table*}[t]
	\centering
	\small
	\setlength{\tabcolsep}{6pt}
	\newcommand{\wideSuppMotion}{%
		\toprule
		Motion Condition & Mean/P90 ($^\circ$) $\downarrow$ & NRE (\%) $\downarrow$ & Recovery (\%) $\uparrow$ \\
		\midrule
		Single-Axis Pure Rotation & \cellcolor{rk100}\hmPair{23.781}{36.323}{} & \cellcolor{rk100}15.905 & \cellcolor{rk100}0.0 \\
		Multi-Axis Pure Rotation & \cellcolor{rk083}\hmPair{12.790}{19.239}{} & \cellcolor{rk067}8.201 & \cellcolor{rk050}66.7 \\
		Translation Only, Fixed Orientation & \cellcolor{rk067}\hmPair{9.949}{15.384}{} & \cellcolor{rk083}9.060 & \cellcolor{rk083}22.2 \\
		Low-Parallax Motion & \cellcolor{rk050}\hmPair{5.929}{9.940}{} & \cellcolor{rk050}2.901 & \cellcolor{rk000}88.9 \\
		Multi-Axis Rotation + Translation & \cellcolor{rk033}\hmPair{3.464}{5.103}{} & \cellcolor{rk017}1.412 & \cellcolor{rk000}88.9 \\
		Near-Static Sequence & \cellcolor{rk017}\hmPair{3.124}{5.173}{} & \cellcolor{rk033}1.439 & \cellcolor{rk050}66.7 \\
		\midrule
		TartanAir V2 Trajectory~\cite{wang2020tartanair,tartanairV2tools} & \cellcolor{rk000}\hmPair{0.894}{1.856}{} & \cellcolor{rk000}0.560 & \cellcolor{rk000}88.9 \\
		\bottomrule
	}%
	\suppwidthtable{7}{@{}lccc}{\wideSuppMotion}
	\caption{\textbf{Ablation Study on Motion Conditions.} Errors are averaged over all returned maps, including inaccurate ones. Recovery is the fraction of all 9 attempts with Mean angular error below $5^\circ$; a missing map counts as a failure but has no error value.}
	\label{tab:supp-motion}
\end{table*}
\endgroup

\subsection{Progressive Retracking}
\label{sec:supp-ablation-retracking}
The retracking ablation disables retracking in every solve, including the windows of the joint step, and keeps Iterative Track Admission.
Mean and P90 changes for each high-severity camera are in \suppmainref{tab:ablation}{main-paper Table~5}.
\cref{tab:supp-ablation-rates} reports, for the wide-FoV cameras, how often each variant reaches a given accuracy and its Mean error over the outermost 25\% of valid pixels.
Without retracking, the fraction of sequences calibrated within $0.5^\circ$ falls from 77.8\% to 40.7\% on the shear fisheye and from 90.7\% to 55.6\% on the catadioptric camera, and the outer-field error grows by a factor of 2.5 to 3.5 on the shear fisheye, ERP, and catadioptric cameras.

\begingroup
\ifdefined\suppAppendixTables
	\par\noindent\begin{minipage}{\linewidth}
	\captionsetup{type=table}
\else
	\begin{table*}[t]
\fi
\centering\footnotesize
\setlength{\tabcolsep}{6pt}
\hmTightRules
\makeatletter
\newcommand{\cameraGroupDivider}[1]{%
	\tikz[overlay]{%
		\draw[line width=\arrayrulewidth]
		(-\tabcolsep,\dimexpr\ht\@arstrutbox-1pt\relax) to
		(-\tabcolsep,\dimexpr\ht\@arstrutbox-#1\ht\@arstrutbox-#1\dp\@arstrutbox+1pt\relax);
	}%
}
\makeatother
\suppwidthtable{27}{@{}ll*{12}{c}}{
	\toprule
	\multirow{2}{*}{Camera} & \multirow{2}{*}{Distortion} & \multicolumn{3}{c}{$<0.2^\circ$ (\%) $\uparrow$} & \multicolumn{3}{c}{$<0.5^\circ$ (\%) $\uparrow$} & \multicolumn{3}{c}{$<1^\circ$ (\%) $\uparrow$} & \multicolumn{3}{c}{Outer-Field Mean ($^\circ$) $\downarrow$} \\
	\cmidrule(lr){3-5}\cmidrule(lr){6-8}\cmidrule(lr){9-11}\cmidrule(l){12-14}
	& & Full & w/o PR & w/o ITA & Full & w/o PR & w/o ITA & Full & w/o PR & w/o ITA & Full & w/o PR & w/o ITA \\
	\midrule
	\multirow{2}{*}{Fisheye} & \cameraGroupDivider{2}Multimodal & \cellcolor{rk000}1.9 & \cellcolor{rk050}0.0 & \cellcolor{rk050}0.0 & \cellcolor{rk000}20.4 & \cellcolor{rk100}5.6 & \cellcolor{rk050}16.7 & \cellcolor{rk000}42.6 & \cellcolor{rk100}24.1 & \cellcolor{rk050}29.6 & \cellcolor{rk000}1.62 & \cellcolor{rk100}2.10 & \cellcolor{rk050}1.67 \\
	& Non-Radial Shear & \cellcolor{rk000}40.7 & \cellcolor{rk100}7.4 & \cellcolor{rk000}40.7 & \cellcolor{rk000}77.8 & \cellcolor{rk100}40.7 & \cellcolor{rk050}63.0 & \cellcolor{rk000}81.5 & \cellcolor{rk050}68.5 & \cellcolor{rk100}64.8 & \cellcolor{rk000}0.45 & \cellcolor{rk100}1.14 & \cellcolor{rk050}0.86 \\
	\midrule
	ERP & Rotated & \cellcolor{rk000}77.8 & \cellcolor{rk100}44.4 & \cellcolor{rk050}66.7 & \cellcolor{rk000}94.4 & \cellcolor{rk100}79.6 & \cellcolor{rk000}94.4 & \cellcolor{rk050}98.1 & \cellcolor{rk100}87.0 & \cellcolor{rk000}100.0 & \cellcolor{rk000}0.09 & \cellcolor{rk100}0.27 & \cellcolor{rk050}0.11 \\
	\midrule
	Catadioptric & Hyperbolic Mirror & \cellcolor{rk000}74.1 & \cellcolor{rk100}35.2 & \cellcolor{rk050}68.5 & \cellcolor{rk000}90.7 & \cellcolor{rk100}55.6 & \cellcolor{rk050}88.9 & \cellcolor{rk000}94.4 & \cellcolor{rk100}74.1 & \cellcolor{rk000}94.4 & \cellcolor{rk000}0.13 & \cellcolor{rk100}0.46 & \cellcolor{rk050}0.14 \\
	\bottomrule
}
\caption{\textbf{Ablation Success Rates and Outer-Field Error.} Left: percentage of the 54 sequences per camera whose Mean is below each threshold; sequences without output count as failures. Right: Mean over the outer field, the 25\% of valid pixels whose rays are farthest from the image center, averaged over the sequences of \suppmainref{tab:ablation}{main-paper Table~5}. Background colors rank the 3 variants in each group. Brown-distorted cameras are listed in \suppmainref{tab:ablation}{main-paper Table~5}.}
\label{tab:supp-ablation-rates}
\ifdefined\suppAppendixTables
	\end{minipage}\par\addvspace{\floatsep}
\else
	\end{table*}
\fi
\endgroup

\begin{table*}[t]
	\centering\footnotesize
	\setlength{\tabcolsep}{3pt}
	\begin{tabular*}{\textwidth}{@{\extracolsep{\fill}}lccccc}
		\toprule
		Setting & EuRoC~\cite{burri2016euroc} & TUM-VI~\cite{schubert2018tumvi} & KITTI-360~\cite{liao2023kitti360} & TartanAir V2~\cite{wang2020tartanair,tartanairV2tools} & Replica~\cite{straub2019replica} \\
		\midrule
		Pool (Frames @ Hz) & 1200 @ 20 & 1200 @ 20 & 600 @ 10 & $\le600$ @ 10 & 600 @ 10 \\
		Tracking Stride & 2 & 2 & 1 & 1 & 1 \\
		RoMa v2 Resolution~\cite{edstedt2026romav2} & $512^2$ & $512^2$ & $512^2$ & $512^2$ & $640^2$ \\
		Track Uncertainty Bound & 4\,px & 1\,px & 4\,px & 1\,px & 1\,px \\
		\bottomrule
	\end{tabular*}
	\par\smallskip
	\suppwidthtable{2}{@{}>{\raggedright\arraybackslash}l>{\raggedright\arraybackslash}m{.73\textwidth}@{}}{
		\toprule
		Common Setting            & Value                                                                                                                                       \\
		\midrule
		Keyframes And Windows     & Displacement thresholds $\{0.05,0.02\}$ of the image diagonal; 32 keyframes per window; 2 disjoint alternates.                            \\
		Representation And Solver & $16\times16$ B-spline controls; Schur LM with ITA and retracking; 1 seed per solve.                                                       \\
		Initialization            & 7 equidistant and 3 rectilinear cold starts; cylindrical starts on wrapped domains.                                                                                        \\
		Window Selection          & Data term $\le 1$ and screen contrast $\ge 1.2$.                                                                                              \\
		Fallback Refinement       & Relax uncertainty to 4\,px if needed, retained only at $\le 3 \times$ the original data term; coarse-to-fine modes.                     \\
		Joint Refinement          & 8 - 32 keyframes per added window; ray agreement $\le 1^\circ$; retain all frames and a joint data term $\le 1.1 \times$ the accepted window's. \\
		\bottomrule
	}

	\caption{\textbf{Calibration Settings.} The distortion study uses the TartanAir and Replica settings.}
	\label{tab:supp-settings}
\end{table*}


\subsection{Motion and Observability}
\label{sec:supp-ablation-motion}
We selected CarWelding/easy/P000 because the video benchmark recovered all 3 Table~2 cameras on this sequence. For each camera we reused its 32 benchmark keyframes and compared the recorded trajectory with 6 controlled motions. 3 draws per camera (seeds 7, 23, and 47) sample the same site, not 3 independent environments. We projected depth-derived 3D landmarks to generate exact tracks, checking visibility against the recorded depths or, for novel views, a depth buffer of the reconstructed scene. The estimator received only the 2D tracks and sensor mask.

Within each camera and seed, the 7 motions share track lifespans, per-frame observation counts, and the fit/evaluation split, but not necessarily the same landmarks. Each run supplied 335 pinhole, 400 equisolid fisheye, or 512 ERP tracks, respectively. Across runs, training tracks occupied 36-100\% of valid cells on a $16\times16$ image grid. Matching observation counts therefore does not ensure equal spatial coverage or equal support after track admission.

The eligibility check retained 4/10 pinhole, 8/10 fisheye, and 12/13 ERP candidates. Each camera used the same retained candidates for every motion. All runs used the same iteration limits: 30 for screening, up to 90 for finalists, 400 for the final solve, and a 12-frame window setting. Each candidate admitted tracks independently.

\cref{tab:supp-motion} includes all 63 filtered attempts. We compute angular Mean and P90 per map on the full valid sensor domain. Direct NRE uses GT poses and landmarks: over valid projections of fit and evaluation observations, we compute the RMS pixel displacement normalized separately by image width and height. 9 additional recorded-path controls used identical tracks without filtering the initial maps; they recovered 9/9 versus 8/9 with filtering and are not pooled into the table.

4 runs stopped during screening, before the final fit. Under single-axis rotation, all 6 returned maps exceeded the recovery threshold. The 3 ERP runs returned no final map: neither periodic initial map provided enough anchored landmarks in a selected frame, and the search stopped rather than continuing with a nonperiodic candidate. On the recorded trajectory, all 8 returned maps met the threshold. In the remaining fisheye run, the experimental check against the stored initial ray map detected a component difference of \(1.77\times10^{-9}\), above its numerical tolerance. Another candidate had already reached \(0.355^\circ\) Mean during screening, but was never fitted to completion. Thus, the recorded trajectory's 8/9 reflects 1 interrupted run, not an inaccurate final map.

\section{Reproducibility and Implementation}
\label{sec:supp-reproducibility}
\subsection{Implementation Settings}
\label{sec:supp-settings}
\cref{tab:supp-settings} gives the calibration settings. The frontend supplies localization covariances; the fallback per-axis variance is $4\,\mathrm{pixel}^2$. Controlled GT tracks use a fixed nominal covariance independent of the sampled noise. Single-start controls share 1 starting map across families.

GenSfM uses our selected keyframes but its native matcher. DroidCalib uses its TartanAir arguments on TartanAir and EuRoC arguments elsewhere. GeoCalib jointly estimates shared intrinsics and per-image gravity; AnyCalib uses its released checkpoints, averaging same-family parameters after conversion to original-image coordinates.

\begin{table}[!t]
	\centering
	\footnotesize
	\hmTightRules
	\suppwidthtable{9}{@{}lcccc}{
		\toprule
		Method & Device & $n$ & Median (s) $\downarrow$ & Max (s) $\downarrow$ \\
		\midrule
		\mbox{COLMAP~\cite{schonberger2016sfm}} & CPU & 7 & \cellcolor{rk088}276 & \cellcolor{rk088}1204 \\
		\mbox{GenSfM~\cite{wangStructureFromMotionNonParametricCamera2025}} & CPU & 7 & \cellcolor{rk100}1085 & \cellcolor{rk100}1654 \\
		\mbox{DroidCalib~\cite{hagemann2023droidcalib}} & GPU & 7 & \cellcolor{rk062}223 & \cellcolor{rk062}412 \\
		\mbox{PRaDA~\cite{sinitsyn2025prada}} & CPU & 7 & \cellcolor{rk050}32.1 & \cellcolor{rk050}113 \\
		\mbox{GeoCalib~\cite{veicht_geocalib_2024}} & CPU & 7 & \cellcolor{rk025}20.2 & \cellcolor{rk038}41.9 \\
		\mbox{WildCamera~\cite{zhu2023wildcamera}} & GPU & 4 & \cellcolor{rk012}15.8 & \cellcolor{rk012}18.7 \\
		\mbox{AnyCalib~\cite{tirado-garinAnyCalibOnManifoldLearning2025}} & GPU & 7 & \cellcolor{rk000}14.0 & \cellcolor{rk000}15.1 \\
		\mbox{UniK3D~\cite{piccinelliUniK3DUniversalCamera2025}} & GPU & 9 & \cellcolor{rk038}22.5 & \cellcolor{rk025}34.4 \\
		\midrule
		Ours & GPU & 9 & \cellcolor{rk075}239 & \cellcolor{rk075}823 \\
		\bottomrule
	}
	\caption{\textbf{Runtime on Hardware.} 1 sequence per dataset-camera pair; $n$ counts the sequences a method supports. Backgrounds rank the methods in each column.}
	\label{tab:supp-baseline-runtime}
\end{table}

\begin{table*}[!t]
	\centering\footnotesize
	\hmTightRules
	\hmSamples{44.2}{53.4}{}{0}{0}{0}
	\suppwidthtable{15}{@{}l*{7}{c}}{
		\toprule
		\multirow{2}{*}{Method} & \multicolumn{2}{c}{Pinhole ($n=94$)} & \multicolumn{2}{c}{Fisheye ($n=86$)} & \multicolumn{2}{c}{ERP ($n=54$)} & \multirow{2}{*}{Time (s) $\downarrow$} \\
		\cmidrule(lr){2-3}\cmidrule(lr){4-5}\cmidrule(lr){6-7}
		& Success (\%) $\uparrow$ & Mean/P90 ($^\circ$) $\downarrow$ & Success (\%) $\uparrow$ & Mean/P90 ($^\circ$) $\downarrow$ & Success (\%) $\uparrow$ & Mean/P90 ($^\circ$) $\downarrow$ & \\
		\midrule
		\mbox{COLMAP~\cite{schonberger2016sfm}} & \cellcolor{rk025}86 & \cellcolor{rk025}\hmPair{0.74}{1.07}{} & \cellcolor{rk057}62 & \cellcolor{rk043}\hmPair{1.44}{0.21}{} & \cellcolor{hu}U & \cellcolor{hu}U & \cellcolor{rk025}18.2 \\
		\mbox{GenSfM~\cite{wangStructureFromMotionNonParametricCamera2025}} & \cellcolor{rk088}19 & \cellcolor{rk088}\hmPair{9.03}{0.44}{} & \cellcolor{rk086}0 & \cellcolor{rk100}\hmPair{44.2}{180}{} & \cellcolor{hu}U & \cellcolor{hu}U & \cellcolor{rk100}816 \\
		\mbox{DroidCalib~\cite{hagemann2023droidcalib}} & \cellcolor{rk012}93 & \cellcolor{rk012}\hmPair{0.11}{0.18}{} & \cellcolor{rk000}100 & \cellcolor{rk029}\hmPair{0.33}{0.58}{} & \cellcolor{hu}U & \cellcolor{hu}U & \cellcolor{rk062}24.6 \\
		\mbox{PRaDA~\cite{sinitsyn2025prada}} & \cellcolor{rk062}68 & \cellcolor{rk050}\hmPair{2.15}{3.12}{} & \cellcolor{rk000}100 & \cellcolor{rk014}\hmPair{0.29}{0.39}{} & \cellcolor{hu}U & \cellcolor{hu}U & \cellcolor{rk075}49.5 \\
		\mbox{GeoCalib~\cite{veicht_geocalib_2024}} & \cellcolor{rk038}81 & \cellcolor{rk062}\hmPair{2.39}{3.81}{} & \cellcolor{rk086}0 & \cellcolor{rk086}\hmPair{35.2}{53.4}{} & \cellcolor{hu}U & \cellcolor{hu}U & \cellcolor{rk038}22.6 \\
		\mbox{WildCamera~\cite{zhu2023wildcamera}} & \cellcolor{rk100}0 & \cellcolor{rk100}\hmPair{11.1}{17.4}{} & \cellcolor{hu}U & \cellcolor{hu}U & \cellcolor{hu}U & \cellcolor{hu}U & \cellcolor{rk012}15.9 \\
		\mbox{AnyCalib~\cite{tirado-garinAnyCalibOnManifoldLearning2025}} & \cellcolor{rk050}80 & \cellcolor{rk038}\hmPair{1.90}{2.20}{} & \cellcolor{rk043}83 & \cellcolor{rk057}\hmPair{2.43}{4.03}{} & \cellcolor{hu}U & \cellcolor{hu}U & \cellcolor{rk000}13.9 \\
		\mbox{UniK3D~\cite{piccinelliUniK3DUniversalCamera2025}} & \cellcolor{rk075}61 & \cellcolor{rk075}\hmPair{4.38}{6.28}{} & \cellcolor{rk071}27 & \cellcolor{rk071}\hmPair{12.3}{20.4}{} & \cellcolor{rk100}0 & \cellcolor{rk100}\hmPair{30.5}{50.5}{} & \cellcolor{rk050}24.1 \\
		\midrule
		Ours (1 window) & \cellcolor{rk000}99 & \cellcolor{rk000}\hmPair{0.10}{0.15}{} & \cellcolor{rk029}99 & \cellcolor{rk000}\hmPair{0.09}{0.14}{} & \cellcolor{rk000}98 & \cellcolor{rk000}\hmPair{0.10}{0.15}{} & \cellcolor{rk088}57.1 \\
		\bottomrule
	}
	\caption{\textbf{Calibration on Identical Keyframes.} All methods receive the same 32 keyframes from each of the 234 sequences in \suppmainref{tab:baselines}{main-paper Table~2}; ours uses no joint multi-window refinement. Success is the percentage of sequences with mean angular error below $5^\circ$. Mean/P90 are the separate medians of the per-sequence mean and 90th-percentile ray errors. Failed estimates contribute $180^\circ$ to both; U denotes an unsupported camera type. Time is the median over supported sequences on the hardware of \cref{tab:supp-baseline-runtime}.}
	\label{tab:supp-equal-input}
\end{table*}

\begingroup
\hmSamples{}{}{}{}{}{}
\hmTightRules
\def\hmCompact{0}
\ifdefined\suppAppendixTables
	\par\noindent\begin{minipage}{\linewidth}
	\captionsetup{type=table}
\else
	\begin{table*}[t]
\fi
\centering\footnotesize
\setlength{\tabcolsep}{3pt}
\newcommand{\distlabel}[1]{\mbox{\fontsize{6.5}{8}\selectfont #1}}
\newcommand{\disthead}[2]{\distlabel{#1~#2}}
\settoheight{\extrarowheight}{\hmFail{095}{14}}
\addtolength{\extrarowheight}{-\ht\strutbox}
\makeatletter
\newcommand{\cameraGroupDivider}[1]{%
	\tikz[overlay]{%
		\draw[line width=\arrayrulewidth]
		(-\tabcolsep,\dimexpr\ht\@arstrutbox-1pt\relax) to
		(-\tabcolsep,\dimexpr\ht\@arstrutbox-#1\ht\@arstrutbox-#1\dp\@arstrutbox+1pt\relax);
	}%
}
\makeatother
\suppwidthtable{25}{@{}ll*{11}{c}}{
	\toprule
	\multirow{2}{*}{\distlabel{Camera}} & \multirow{2}{*}{\distlabel{Distortion}} & \multicolumn{5}{c}{\distlabel{TartanAir V2~\cite{wang2020tartanair,tartanairV2tools}}} &                                              & \multicolumn{5}{c}{\distlabel{Replica~\cite{straub2019replica}}}                                                                                                                                                                                                                                                           \\
	\cmidrule{3-7}\cmidrule{9-13}
	& & \disthead{COLMAP}{\cite{schonberger2016sfm}}                                              & \disthead{DroidCalib}{\cite{hagemann2023droidcalib}}                                   & \disthead{PRaDA}{\cite{sinitsyn2025prada}}                                                 & \disthead{UniK3D}{\cite{piccinelliUniK3DUniversalCamera2025}}                       & \distlabel{Ours}                         &  & \disthead{COLMAP}{\cite{schonberger2016sfm}}                              & \disthead{DroidCalib}{\cite{hagemann2023droidcalib}}                   & \disthead{PRaDA}{\cite{sinitsyn2025prada}}                                        & \disthead{UniK3D}{\cite{piccinelliUniK3DUniversalCamera2025}}                       & \distlabel{Ours}                         \\
	\midrule
	\multirow{6}{*}{Pinhole} & \cameraGroupDivider{6}Radial, Low               & \cellcolor{rk025}0.37/0.49                               & \cellcolor{rk100}4.9/6.6                   & \cellcolor{rk075}4.0/5.4\hmFail{095}{14}            & \cellcolor{rk050}1.2/1.8  & \cellcolor{rk000}0.15/0.29 &  & \cellcolor{rk000}0.04/0.06               & \cellcolor{rk100}5.3/7.0   & \cellcolor{rk050}1.7/2.2                  & \cellcolor{rk075}4.2/4.8   & \cellcolor{rk000}0.04/0.07 \\
	& Radial, High              & \cellcolor{rk025}1.9/4.5                                & \cellcolor{rk100}10.6/14.0\hmFail{036}{2}  & \cellcolor{rk075}2.6/3.4\hmFail{095}{14}           & \cellcolor{rk050}2.4/4.6   & \cellcolor{rk000}0.30/0.58 &  & \cellcolor{rk000}0.05/0.07               & \cellcolor{rk100}11.8/15.3 & \cellcolor{rk050}0.86/1.1\hmFail{081}{10} & \cellcolor{rk075}2.6/3.7   & \cellcolor{rk025}0.11/0.17 \\
	& Tangential, Low           & \cellcolor{rk050}2.6/4.4                                & \cellcolor{rk025}0.37/0.65                 & \cellcolor{rk100}6.0/9.3\hmFail{199}{61}            & \cellcolor{rk075}3.3/4.3   & \cellcolor{rk000}0.12/0.19 &  & \cellcolor{rk025}0.22/0.30               & \cellcolor{rk050}0.45/0.78 & \cellcolor{rk100}14.5/19.4\hmFail{213}{70} & \cellcolor{rk075}6.6/8.2   & \cellcolor{rk000}0.04/0.07 \\
	& Tangential, High          & \cellcolor{rk050}1.8/4.4                                & \cellcolor{rk025}1.4/2.5                   & \cellcolor{rk100}15.3/20.7\hmFail{163}{41}          & \cellcolor{rk075}3.8/5.6   & \cellcolor{rk000}0.15/0.25 &  & \cellcolor{rk000}0.02/0.04               & \cellcolor{rk050}1.6/2.9   & \cellcolor{rk100}42.4/51.4\hmFail{140}{30} & \cellcolor{rk075}6.9/9.4   & \cellcolor{rk025}0.05/0.08 \\
	& R+T, Low  & \cellcolor{rk050}1.4/4.3                                & \cellcolor{rk100}5.0/6.7                   & \cellcolor{rk075}3.8/5.8\hmFail{076}{9}             & \cellcolor{rk025}1.3/1.9  & \cellcolor{rk000}0.17/0.30 &  & \cellcolor{rk025}0.05/0.06               & \cellcolor{rk100}5.3/7.1   & \cellcolor{rk050}2.4/3.6\hmFail{081}{10}   & \cellcolor{rk075}4.4/5.2   & \cellcolor{rk000}0.04/0.07 \\
	& R+T, High & \cellcolor{rk025}0.72/0.93                               & \cellcolor{rk100}10.7/14.2                 & \cellcolor{rk075}4.6/6.4\hmFail{102}{16}            & \cellcolor{rk050}2.5/4.7   & \cellcolor{rk000}0.17/0.30 &  & \cellcolor{rk000}0.05/0.07               & \cellcolor{rk100}11.7/15.6 & \cellcolor{rk050}2.8/4.0                   & \cellcolor{rk050}2.8/3.9   & \cellcolor{rk025}0.14/0.21 \\
	\midrule
	\multirow{6}{*}{Fisheye} & \cameraGroupDivider{6}Radial, Low               & \cellcolor{rk050}0.78/0.32                               & \cellcolor{rk000}0.22/0.32                 & \cellcolor{rk075}0.98/1.5                          & \cellcolor{rk100}24.4/33.0 & \cellcolor{rk025}0.28/0.57 &  & \cellcolor{rk000}0.03/0.03               & \cellcolor{rk075}0.27/0.42 & \cellcolor{rk050}0.15/0.21                 & \cellcolor{rk100}16.3/22.6 & \cellcolor{rk025}0.05/0.07 \\
	& Radial, High              & \cellcolor{rk075}13.9/42.0                               & \cellcolor{rk025}0.36/0.70                 & \cellcolor{rk050}1.3/1.6\hmFail{057}{5}            & \cellcolor{rk100}15.4/19.7 & \cellcolor{rk000}0.26/0.41 &  & \cellcolor{rk000}0.02/0.03               & \cellcolor{rk050}0.41/0.73 & \cellcolor{rk075}1.2/1.5                  & \cellcolor{rk100}9.8/13.5   & \cellcolor{rk025}0.04/0.06 \\
	& Tangential, Low           & \cellcolor{rk075}6.6/3.3                                 & \cellcolor{rk025}2.4/3.8                   & \cellcolor{rk050}2.5/3.9\hmFail{036}{2}             & \cellcolor{rk100}19.9/30.2 & \cellcolor{rk000}0.24/0.55 &  & \cellcolor{rk075}4.6/3.8                 & \cellcolor{rk050}3.2/5.2   & \cellcolor{rk025}2.1/3.6                   & \cellcolor{rk100}12.2/21.0 & \cellcolor{rk000}0.02/0.04 \\
	& Tangential, High          & \cellcolor{rk075}12.7/21.2                               & \cellcolor{rk025}6.6/11.1                   & \cellcolor{rk050}6.7/11.0\hmFail{067}{7}             & \cellcolor{rk100}17.1/29.4 & \cellcolor{rk000}0.34/0.53 &  & \cellcolor{rk100}11.5/11.8                & \cellcolor{rk050}8.1/14.8   & \cellcolor{rk025}5.0/9.3                   & \cellcolor{rk075}9.5/19.3   & \cellcolor{rk000}0.04/0.06 \\
	& R+T, Low  & \cellcolor{rk075}3.4/6.1                                 & \cellcolor{rk025}1.0/1.8                   & \cellcolor{rk050}1.8/2.8                            & \cellcolor{rk100}23.7/32.3 & \cellcolor{rk000}0.39/0.72 &  & \cellcolor{rk075}1.6/2.1                 & \cellcolor{rk050}1.5/2.5   & \cellcolor{rk025}1.4/2.4                   & \cellcolor{rk100}15.2/21.4 & \cellcolor{rk000}0.04/0.06 \\
	& R+T, High & \cellcolor{rk075}15.4/60.4                               & \cellcolor{rk025}1.5/2.5                   & \cellcolor{rk050}4.4/6.0\hmFail{057}{5}             & \cellcolor{rk100}15.6/20.0 & \cellcolor{rk000}0.20/0.32 &  & \cellcolor{rk075}6.5/21.2                 & \cellcolor{rk025}2.2/3.8   & \cellcolor{rk050}2.6/3.7                   & \cellcolor{rk100}10.5/14.3 & \cellcolor{rk000}0.05/0.07 \\
	\midrule
	\multirow{2}{*}{Fisheye} & \cameraGroupDivider{2}Multimodal Density & \cellcolor{rk100}23.2/71.1\hmFail{036}{2}                & \cellcolor{rk025}5.5/9.8                   & \cellcolor{rk075}22.4/46.5\hmFail{167}{43}          & \cellcolor{rk050}12.9/20.9 & \cellcolor{rk000}2.6/4.5   &  & \cellcolor{rk100}30.0/111               & \cellcolor{rk050}5.6/9.8   & \cellcolor{rk075}16.3/68.9\hmFail{081}{10} & \cellcolor{rk025}5.5/10.1   & \cellcolor{rk000}1.6/3.7   \\
	& Non-Radial Shear          & \cellcolor{rk075}55.5/108                               & \cellcolor{rk025}32.8/81.6                 & \cellcolor{rk100}28.3/48.2\hmFail{207}{66}          & \cellcolor{rk050}33.5/50.4 & \cellcolor{rk000}2.9/4.9  &  & \cellcolor{rk075}36.9/81.9               & \cellcolor{rk050}28.9/49.6 & \cellcolor{rk100}16.2/26.2\hmFail{213}{70} & \cellcolor{rk025}27.6/42.9 & \cellcolor{rk000}2.1/2.9  \\
	\midrule
	ERP & Rotated                       & \cellcolor{hu}U                                            & \cellcolor{hu}U                              & \cellcolor{hu}U                                       & \cellcolor{rk100}43.4/68.4 & \cellcolor{rk000}0.19/0.33 &  & \cellcolor{hu}U                            & \cellcolor{hu}U              & \cellcolor{hu}U                              & \cellcolor{rk100}31.5/51.7 & \cellcolor{rk000}0.04/0.05 \\
	Catadioptric & Hyperbolic Mirror                 & \cellcolor{rk100}145/160                                 & \cellcolor{rk075}65.7/91.8\hmFail{095}{14} & \cellcolor{rk025}15.7/17.9\hmFail{153}{36}           & \cellcolor{rk050}62.7/81.7 & \cellcolor{rk000}1.7/2.4  &  & \cellcolor{rk075}125/156\hmFail{081}{10} & \cellcolor{rk025}53.3/60.5 & \cellcolor{rk100}173/180\hmFail{228}{80}   & \cellcolor{rk050}64.5/72.3 & \cellcolor{rk000}0.12/0.13 \\
	\bottomrule
}
\caption{\textbf{Distortion Study by Dataset.} Entries give Mean/P90 angular error ($^\circ$) averaged equally over sequences with output. R+T denotes radial and tangential distortion.}
\label{tab:supp-bench-distortion}
\ifdefined\suppAppendixTables
	\end{minipage}\par\addvspace{\floatsep}
\else
	\end{table*}
\fi
\endgroup

\paragraph{Track Construction.}
Consecutive matches form a chain whose localization covariance accumulates link by link. The chain ends at the uncertainty bound.
Tracks nearly stationary in the image while the scene moves are removed as camera-attached features.

\paragraph{Other Correspondence Sources.}
The backend consumes tracks: for each track, its pixel positions in the frames where it is observed and a $2\times2$ localization covariance per observation.
A dense matcher such as UFM~\cite{zhangUFMSimplePath2026} or MV-RoMa~\cite{leeMVRoMaPairwiseMatching2026} supplies such tracks by chaining pairwise matches as described above, and a point tracker such as CoTracker3~\cite{karaev2025cotracker3} supplies them directly.
Sources without per-match uncertainty use the fallback covariance; Progressive Retracking only requires that the source can run on the resampled pinhole views.

\subsection{Video Window Selection}
\label{sec:windows}
For each displacement threshold in \cref{tab:supp-settings}, we retain the highest-evidence window and 2 disjoint alternatives. Each is retracked and solved on its own selected frames.

\paragraph{Window-Selection Criteria.}
We test the best window at each threshold first (0.05, then 0.02), followed by the alternates. The first window meeting both bounds in \cref{tab:supp-settings} is accepted. Screen contrast is the ratio of the median candidate data term to the minimum. If none qualifies, we retain the lower-data-term result of the 2 best windows.

\paragraph{Track Refinement.}
If no window qualifies, tracking is repeated with the relaxed uncertainty bound unless that bound was already used.
Still-inconsistent windows are then re-solved with coarse-to-fine ray-map modes.
The relaxed tracking is retained only when its data term satisfies the bound in \cref{tab:supp-settings}.

\paragraph{Joint Multi-Window Refinement.}
The remaining keyframes form additional windows, each calibrated independently.
Windows whose recovered rays agree with the accepted map after 1 common rotation enter a joint solve with shared camera coefficients and separate poses and landmarks.
The joint result is kept only if all frames are retained and its data term remains within the prescribed ratio to the accepted window's.

\subsection{Window Evidence and Residual Diagnostics}
\label{sec:supp-failure-analysis}
We insert a keyframe at the median shared-track displacement threshold, or before fewer than 40 shared tracks would remain. Tracks that stay within 0.5\% of the image diagonal while the scene moves are removed before ranking windows. For each track observed in at least 4 window keyframes, its evidence contribution is $\min(\mathrm{extent}/(0.1\cdot\mathrm{diagonal}),1)$; these contributions sum over tracks. A small data term need not imply accurate rays: applying the screen-contrast criterion improves drive~0003 image\_01 on KITTI-360 ($14.8^\circ$ to $0.78^\circ$ Mean) but worsens drive~0007 image\_01 ($0.98^\circ$ to $1.82^\circ$).

\subsection{Runtime}
\label{sec:supp-baseline-runtime}
\cref{tab:supp-baseline-runtime} times all methods on the same 9 sequences, 1 from each dataset-camera group of \suppmainref{tab:baselines}{main-paper Table~2}, with the inputs and settings used for the accuracy results.
Each job was allocated 1 NVIDIA H200 and 12 physical cores on an Intel Xeon Platinum 8558 node. The launcher requested 8 threads; GenSfM ran on CPU with GPU feature extraction and matching disabled and used 24 threads.
Time is the wall-clock time of the method's own process from the input images to its estimate, including model loading; inputs a method does not support are excluded.
Our time covers the whole 60\,s pool, including tracking (median 16\,s).

\paragraph{Equal Input.}
To compare methods on identical frames, \cref{tab:supp-equal-input} gives every method the keyframe window selected by our method for each of the 234 sequences, on the same hardware; our method solves only this window, without joint multi-window refinement. It calibrates 98-99\% of the sequences of each camera type with median errors of about $0.1^\circ$, at a median of 57\,s per sequence including tracking. Joint multi-window refinement in the full pipeline calibrates all of these sequences and lowers the average error over calibrated sequences by 19-24\% (e.g., from $0.26^\circ$ to $0.20^\circ$ on pinhole cameras), at the additional cost reported in \cref{tab:supp-baseline-runtime}.

\section{Qualitative Results}
\label{sec:supp-qualitative}
\cref{fig:supp-qual-main,fig:supp-qual-wide,fig:supp-qual-brown,fig:supp-qual-brown-fisheye,fig:supp-qual-complex} present qualitative results sampled from our experiments in the roster tables. Each row compares the tagged baseline with our calibration on the same input and shows the fraction of valid pixels with effective support of at least 1.\footnote{Per-sequence scores are in \cref{sec:supp-benchmark-tables}.}

\section{Per-Dataset Benchmark Tables}
\label{sec:supp-benchmark-tables}
The 9 Average rows in \cref{tab:supp-bench-tartanair,tab:supp-bench-replica,tab:supp-bench-euroc,tab:supp-bench-kitti360,tab:supp-bench-tumvi} correspond to the 9 dataset-camera columns of \suppmainref{tab:baselines}{main-paper Table~2}; the individual rows give all 234 sequence-camera pairs.
\cref{tab:supp-bench-dist-a,tab:supp-bench-dist-b,tab:supp-bench-dist-c,tab:supp-bench-dist-d,tab:supp-bench-dist-e,tab:supp-bench-dist-f,tab:supp-bench-dist-g,tab:supp-bench-dist-h} give the individual distortion results.

\paragraph{Cell Contents and Failure Accounting.}
Each measured cell gives the sequence Mean/P90 angular error.\footnote{Missing-ray penalties are defined in \cref{sec:supp-evaluation}.} A run without a camera is F (no reconstruction or calibrated output, including a native focal fallback), T if it exceeded 1\,h, or X for an execution error. These cases have no angular score.
The distortion roster records 17 execution errors (10 PRaDA and 7 DroidCalib); these are distinct from the 6 timeouts across the 2 studies. U marks a camera type not supported by the method.
Average rows weight outputs equally, and superscripts give the percentage without output.
\cref{tab:supp-bench-distortion} applies this rule separately by dataset and distortion strength. In contrast, \suppmainref{tab:distortion}{main-paper Table~3} pools the 2 datasets and both Brown strengths by trajectory, averages only sequences with Mean $<5^\circ$, and counts both inaccurate and missing outputs as failures. Bold eligibility requires 90\% output in the base benchmark and 50\% calibrated in the main distortion comparison.\footnote{Fits at different grid resolutions are compared in \cref{sec:supp-downstream}.}

\FloatBarrier
\ifdefined\supplementreferences
	\supplementreferences
\fi
\onecolumn
\begingroup
\makeatletter
\@fptop=0pt plus 1fill
\@fpbot=0pt plus 1fill
\def\@texttop{\vskip 0pt plus 1fill}
\let\@textbottom\@texttop
\makeatother
\newcommand{\suppqualcaption}[2]{%
	\par\smallskip
	\sbox2{\includegraphics[scale=0.88]{fig/qualitative-legend.pdf}}%
	\begin{minipage}[c]{\wd2}\usebox2\end{minipage}\hfill
	\begin{minipage}[c]{\dimexpr\textwidth-\wd2-0.8em\relax}
		\setlength{\abovecaptionskip}{0pt}\setlength{\belowcaptionskip}{0pt}%
		\caption{#1}\label{#2}%
	\end{minipage}}

\begin{figure*}[p]
	\centering
	\includegraphics[width=\textwidth]{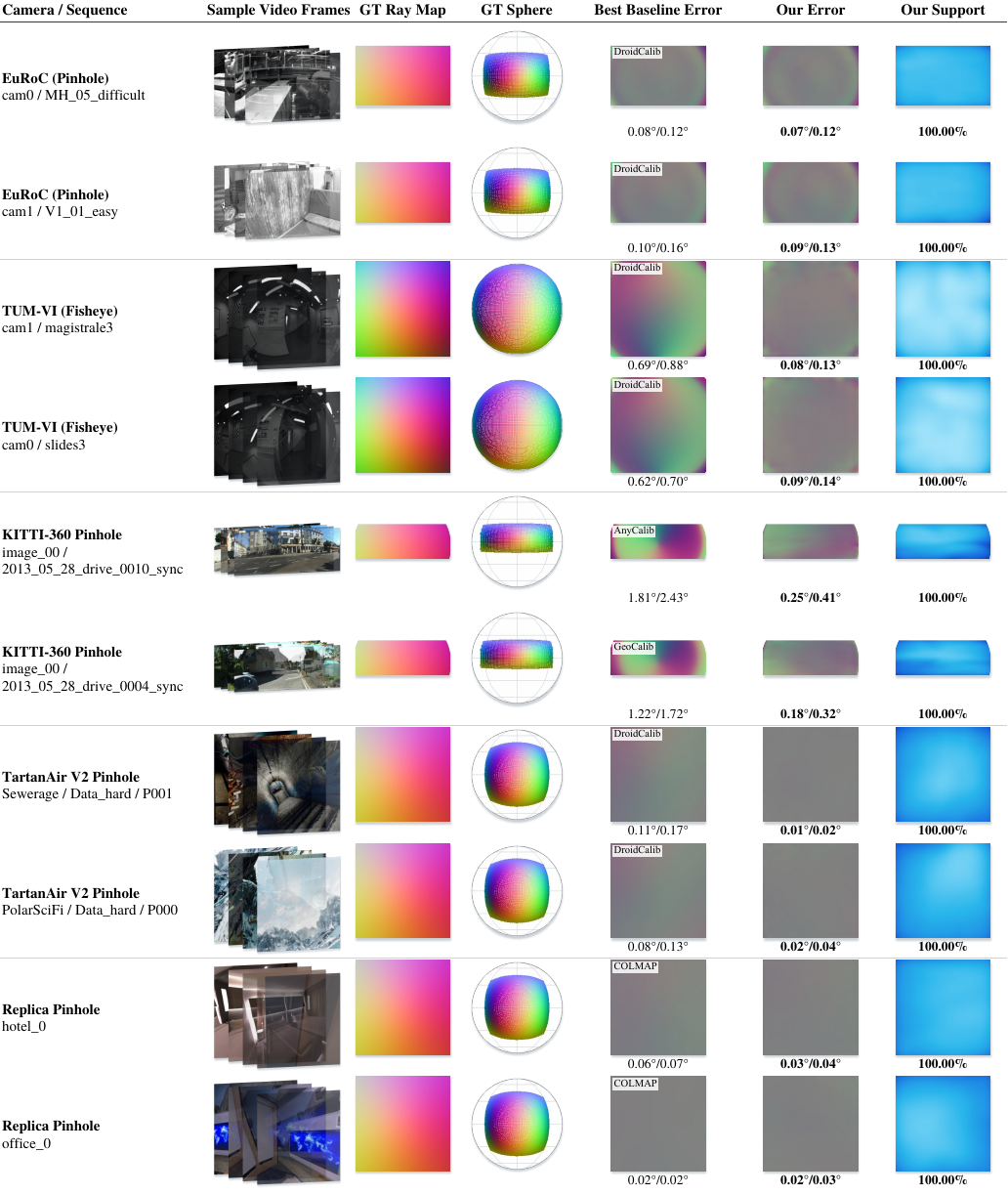}
	\suppqualcaption{\textbf{Qualitative Results: EuRoC, TUM-VI, KITTI-360, and Synthetic Pinhole Cameras.} Each row shows 4 input frames, ground-truth rays and sphere, baseline and our error maps (Mean/P90 in degrees), and our support. Each tag names the baseline. The percentage is the fraction of valid pixels with effective support $\geq 1$.}{fig:supp-qual-main}
\end{figure*}

\begin{figure*}[p]
	\centering
	\includegraphics[width=\textwidth]{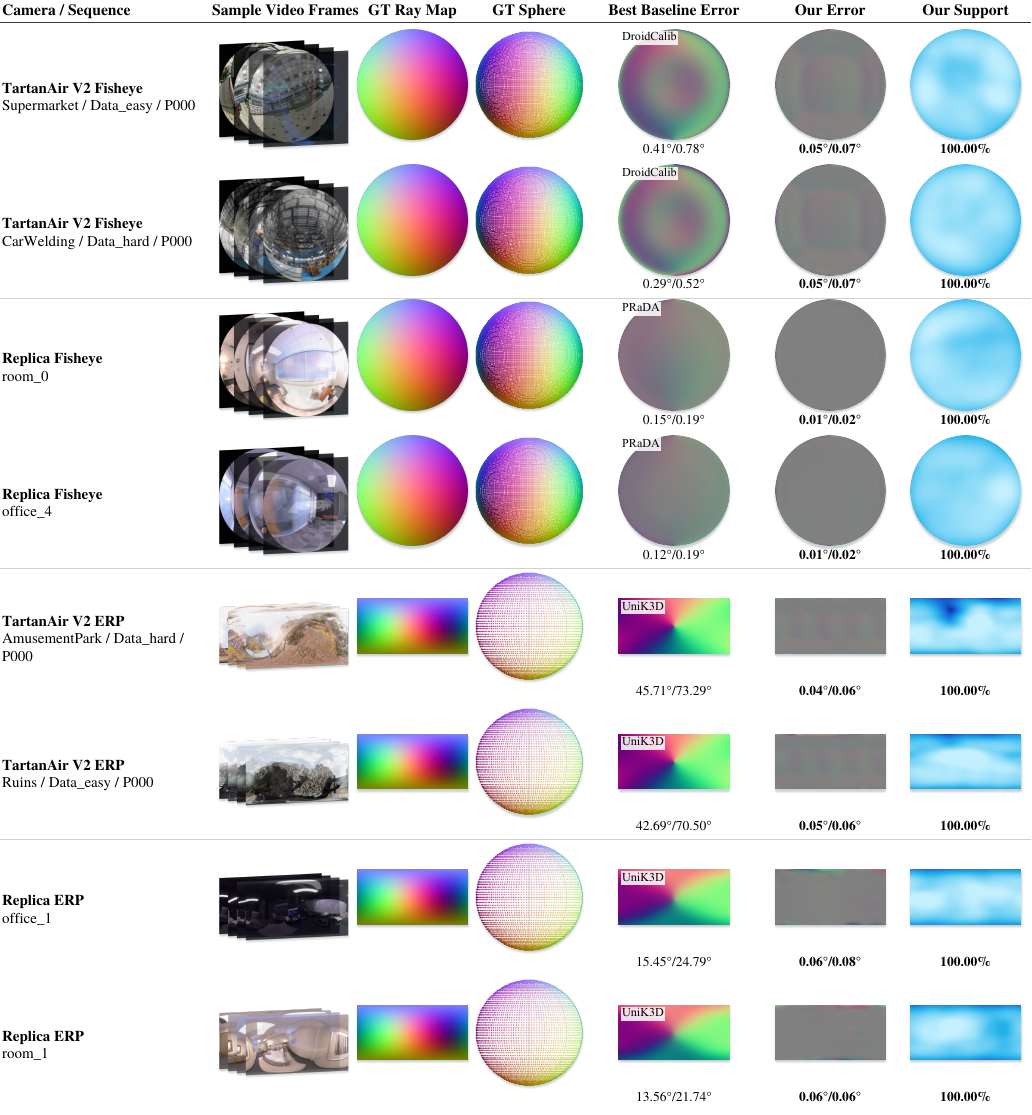}
	\suppqualcaption{\textbf{Qualitative Results: Synthetic Fisheye and ERP Cameras.} Each row shows 4 input frames, ground-truth rays and sphere, baseline and our error maps (Mean/P90 in degrees), and our support. Each tag names the baseline. The percentage is the fraction of valid pixels with effective support $\geq 1$.}{fig:supp-qual-wide}
\end{figure*}

\begin{figure*}[p]
	\centering
	\includegraphics[width=\textwidth]{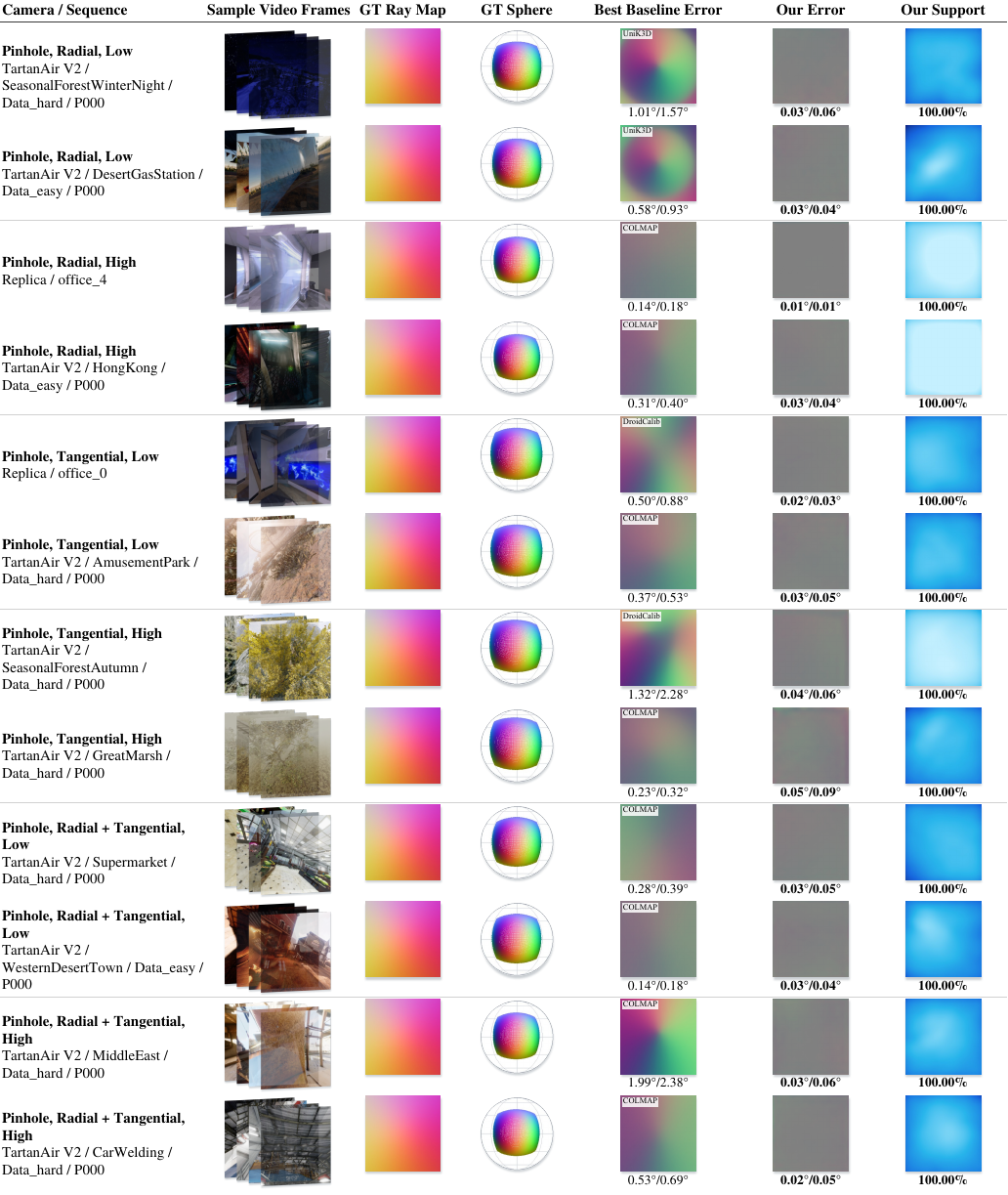}
	\suppqualcaption{\textbf{Qualitative Results: Brown-Distorted Pinhole Cameras.} Radial, tangential, and combined distortion at low and high severity. Each row shows 4 input frames, ground-truth rays and sphere, baseline and our error maps (Mean/P90 in degrees), and our support. Each tag names the baseline. The percentage is the fraction of valid pixels with effective support $\geq 1$.}{fig:supp-qual-brown}
\end{figure*}

\begin{figure*}[p]
	\centering
	\includegraphics[width=\textwidth]{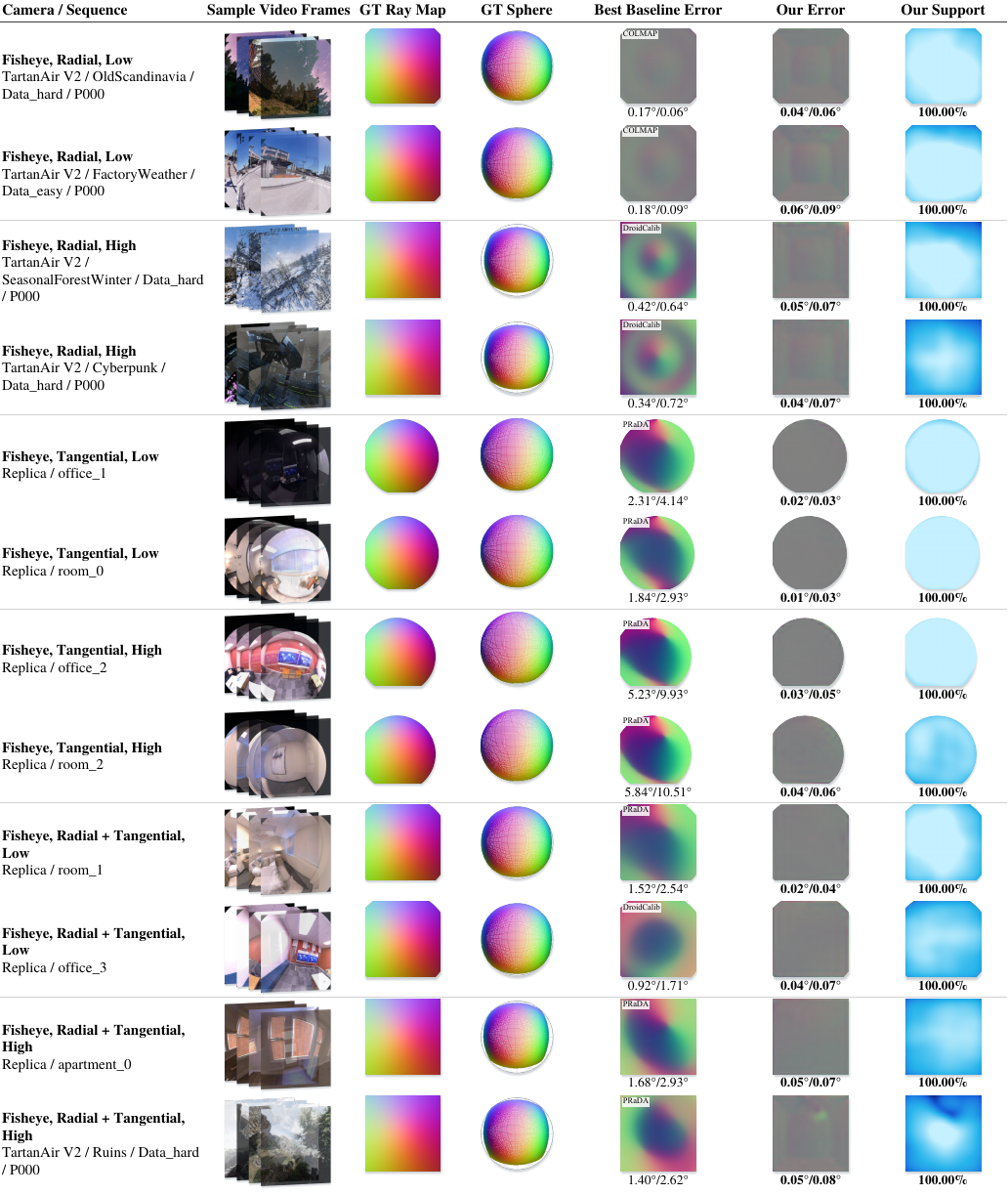}
	\suppqualcaption{\textbf{Qualitative Results: Brown-Distorted Fisheye Cameras.} Radial, tangential, and combined distortion at low and high severity. Each row shows 4 input frames, ground-truth rays and sphere, baseline and our error maps (Mean/P90 in degrees), and our support. Each tag names the baseline. The percentage is the fraction of valid pixels with effective support $\geq 1$.}{fig:supp-qual-brown-fisheye}
\end{figure*}

\begin{figure*}[p]
	\centering
	\includegraphics[width=\textwidth]{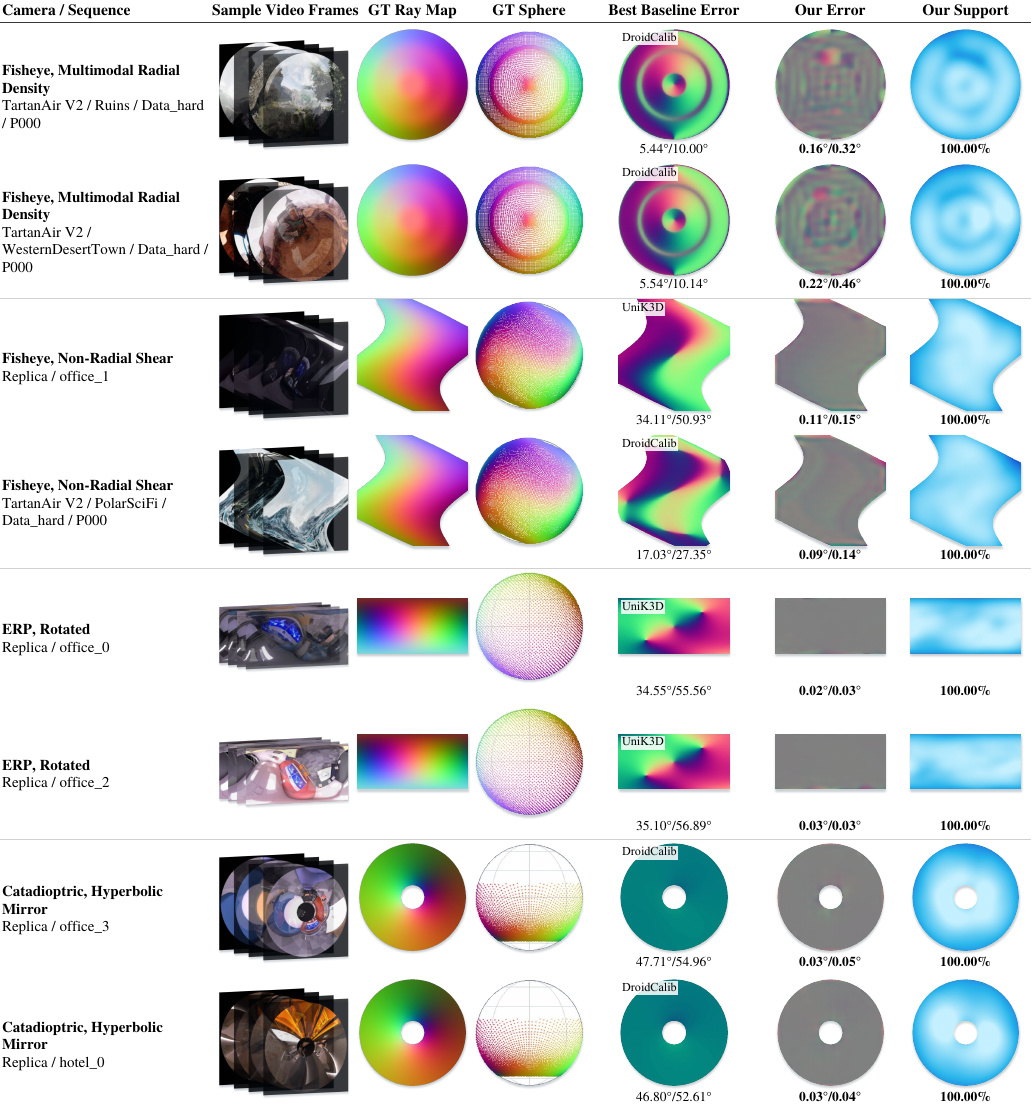}
	\suppqualcaption{\textbf{Qualitative Results: Complex Cameras.} Multimodal radial density, non-radial shear, rotated ERP, and catadioptric. Each row shows 4 input frames, ground-truth rays and sphere, baseline and our error maps (Mean/P90 in degrees), and our support. Each tag names the baseline. The percentage is the fraction of valid pixels with effective support $\geq 1$.}{fig:supp-qual-complex}
\end{figure*}

\clearpage
\setlength{\LTpre}{0pt}
\setlength{\LTpost}{0pt}
\def\suppAppendixTables{1}
\begingroup
\hmSamples{}{}{}{0.49}{0.65}{12.8}
\hmTightRules
\begingroup
\scriptsize
\renewcommand{\arraystretch}{1.08}
\setlength{\tabcolsep}{1pt}
\setlength{\LTcapwidth}{\linewidth}
\newlength{\dsmetricwidth}
\setlength{\dsmetricwidth}{\dimexpr(\linewidth-49pt-118.5pt-23\tabcolsep-82.5pt-3\arrayrulewidth)/5\relax}
\newcommand{\dsseq}[1]{\sbox0{#1}\ifdim\wd0>\dimexpr118.5pt-2\tabcolsep\relax\resizebox{\dimexpr118.5pt-2\tabcolsep\relax}{!}{\usebox0}\else\usebox0\fi}
\newcolumntype{C}{>{\centering\arraybackslash}m{16.5pt}}
\newcolumntype{Y}{>{\centering\arraybackslash}m{\dsmetricwidth}}
\newcommand{\dslens}[1]{%
	\begin{tabular}{@{}c@{}}
		\includegraphics[trim=3.3bp 3.3bp 3.3bp 3.3bp,width=48pt]{assets/table-shadow/roster-#1-sphere.pdf} \\[3pt]
		\includegraphics[trim=3.3bp 3.3bp 3.3bp 3.3bp,width=48pt]{assets/table-shadow/roster-#1-map.pdf}    \\[3pt]
		\includegraphics[trim=3.3bp 3.3bp 3.3bp 3.3bp,width=48pt]{assets/table-shadow/roster-#1-scene.pdf}
	\end{tabular}}
\newcommand{\dsvo}[3]{#1/#2/#3}
\newcommand{\dsavg}[3]{\begingroup\setlength{\fboxsep}{0.4pt}\sbox0{#1\textsuperscript{\colorbox{#3}{#2}}}\ifdim\wd0>\dsmetricwidth\resizebox{\dsmetricwidth}{!}{\usebox0}\else\usebox0\fi\endgroup}
\newcommand{\dslabel}[1]{\mbox{\fontsize{6}{7}\selectfont #1}}
\newcommand{\dsmodelhead}[1]{%
	\begin{tabular}[c]{@{}CY@{}}
		\multicolumn{2}{@{}c@{}}{\dslabel{#1}}        \\
		\cmidrule(lr){1-2}
		\dslabel{NRE} & \dslabel{ATE/RPE$_t$/RPE$_r$}
	\end{tabular}}
\newcommand{\dshead}{%
	\toprule
	\multicolumn{1}{@{}c|}{\dslabel{Ray Map}} & \multicolumn{1}{l}{\dslabel{Trajectory}}
	& \multicolumn{2}{c}{\dsmodelhead{Radtan~\cite{brown1966decentering}}}
	& \multicolumn{2}{c}{\dsmodelhead{KB Fisheye~\cite{kannala2006generic}}}
	& \multicolumn{2}{c|}{\dsmodelhead{Fisheye + Prism~\cite{schonberger2016sfm}}}
	& \multicolumn{2}{c|}{\dsmodelhead{Ours}} & \multicolumn{2}{c}{\dsmodelhead{GT}} \\
	\midrule}
\begin{longtable}{@{}p{49pt}|p{118.5pt}*{3}{CY}|CY|CY}
	\dshead
	\endfirsthead
	\multicolumn{12}{@{}l}{\small\tablename~\thetable{} (Continued): \mbox{TartanAir V2~\cite{wang2020tartanair,tartanairV2tools}} Trajectories}                                                                                                                                                                                                                                                                                                                                                                                                                                                                 \\
	\dshead
	\endhead
	\bottomrule
	\multicolumn{12}{r@{}}{\footnotesize Continued On Next Page}                                                                                                                                                                                                                                                                                                                                                                                                                                                                                                                                                 \\
	\endfoot
	\endlastfoot
	\multirow{44}{*}{\dslens{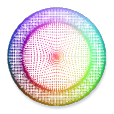}} & \dsseq{AmusementPark/easy/P000}                                    & \cellcolor{rk100}2.45\textsuperscript{E} & \cellcolor{rk100}\hmTriple{2.2}{2.6}{12.8}           & \cellcolor{rk000}0.95\textsuperscript{E} & \cellcolor{rk033}\hmTriple{0.49}{0.65}{5.4}          & \cellcolor{rk000}0.95\textsuperscript{E} & \cellcolor{rk033}\hmTriple{0.49}{0.65}{5.4}          & \cellcolor{rk067}1.80\textsuperscript{E} & \cellcolor{rk000}\hmTriple{0.34}{0.23}{1.2}          & 1.80\textsuperscript{E} & \suppPrintedTriple{0.34}{0.23}{1.2}                                 \\*
	                                & \dsseq{AmusementPark/hard/P000\textsuperscript{\ddag}}             & \cellcolor{rk100}18.9\textsuperscript{E} & \cellcolor{rk100}F                                   & \cellcolor{rk033}1.93\textsuperscript{E} & \cellcolor{rk100}F                                   & \cellcolor{rk033}1.93\textsuperscript{E} & \cellcolor{rk100}F                                   & \cellcolor{rk000}1.68\textsuperscript{E} & \cellcolor{rk100}F                                   & 1.68\textsuperscript{E} & F                                                                   \\*
	                                & \dsseq{BrushifyMoon/easy/P001}                                     & \cellcolor{rk000}3.68\textsuperscript{E} & \cellcolor{rk100}\hmTriple{7.5}{4.4}{8.8}            & \cellcolor{rk067}10.3\textsuperscript{E} & \cellcolor{rk033}\hmTriple{7.2}{4.3}{3.2}            & \cellcolor{rk067}10.3\textsuperscript{E} & \cellcolor{rk033}\hmTriple{7.2}{4.3}{3.2}            & \cellcolor{rk033}9.30\textsuperscript{E} & \cellcolor{rk000}\hmTriple{4.2}{3.2}{1.1}            & 9.71\textsuperscript{E} & \suppPrintedTriple{4.3}{3.2}{1.1}                                   \\
\end{longtable}
\endgroup
\endgroup


\begingroup
\scriptsize
\newlength{\benchcam}
\newlength{\benchtraj}
\newlength{\benchdtraj}
\newlength{\benchcol}
\setlength{\LTcapwidth}{\linewidth}
\setlength{\tabcolsep}{1pt}
\settowidth{\benchcam}{\fontsize{6}{7}\selectfont Camera}
\newlength{\benchdcol}
\setlength{\benchdcol}{32pt}
\newcolumntype{Q}{>{\centering\arraybackslash}m{\benchdcol}}
\newcommand{\benchfitd}[1]{\sbox{\benchcellbox}{#1}\ifdim\wd\benchcellbox>\benchdcol\resizebox{\benchdcol}{!}{\usebox{\benchcellbox}}\else\usebox{\benchcellbox}\fi}
\setlength{\benchtraj}{112.5pt}
\setlength{\benchcol}{\dimexpr(\linewidth-\benchcam-\benchtraj-21\tabcolsep-\arrayrulewidth-7pt)/9\relax}
\newcolumntype{I}[1]{>{\raggedright\arraybackslash}m{#1}}
\newcolumntype{M}{>{\centering\arraybackslash}m{\benchcol}}
\newcolumntype{B}[1]{>{\centering\arraybackslash}m{\dimexpr\benchcol+#1\relax}}
\newcolumntype{K}[1]{>{\centering\arraybackslash}m{\dimexpr\benchdcol+#1\relax}}
\newsavebox{\benchcellbox}
\newcommand{\benchfit}[1]{%
	\sbox{\benchcellbox}{#1}%
	\ifdim\wd\benchcellbox>\benchcol
		\resizebox{\benchcol}{!}{\usebox{\benchcellbox}}%
	\else
		\usebox{\benchcellbox}%
	\fi
}

\newlength{\benchSciCol}
\newcommand{\hmScientificWidth}{\settowidth{\benchSciCol}{\hmScientificSamples\hmPair{\hmSci{3}{-3}}{\hmSci{3}{-3}}{}}}
\newcommand{\hmScientificSamples}{\def\hmLeftSample{\hmSci{3}{-3}}\def\hmRightSample{\hmSci{3}{-3}}}
\newcolumntype{S}{>{\centering\arraybackslash\setlength{\benchcol}{\benchSciCol}\hmScientificSamples}m{\benchSciCol}}
\newcolumntype{D}{>{\centering\arraybackslash\setlength{\benchdcol}{\benchSciCol}\hmScientificSamples}m{\benchSciCol}}

\newcommand{\benchheadfont}{\fontsize{6}{7}\selectfont}
\newcommand{\benchlabel}[1]{\mbox{\benchheadfont #1}}
\newcommand{\benchmethod}[2]{\benchlabel{#1~#2}}
\newcommand{\benchcamgroup}[2]{\multirow{#1}{\benchcam}{\centering\rotatebox[origin=c]{90}{#2}}}
\newcommand{\benchdatasethead}{%
	\toprule
	\benchlabel{Camera} & \benchlabel{Sequence}
	& \benchmethod{COLMAP}{\cite{schonberger2016sfm}}
	& \benchmethod{GenSfM}{\cite{wangStructureFromMotionNonParametricCamera2025}}
	& \benchmethod{DroidCalib}{\cite{hagemann2023droidcalib}}
	& \benchmethod{PRaDA}{\cite{sinitsyn2025prada}}
	& \benchmethod{GeoCalib}{\cite{veicht_geocalib_2024}}
	& \benchmethod{WildCamera}{\cite{zhu2023wildcamera}}
	& \benchmethod{AnyCalib}{\cite{tirado-garinAnyCalibOnManifoldLearning2025}}
	& \benchmethod{UniK3D}{\cite{piccinelliUniK3DUniversalCamera2025}}
	& \benchlabel{Ours} \\
	\midrule}

\begingroup
\hmSamples{0.04}{0.05}{18}{}{}{}
\hmTightRules
\def\hmCompact{0}
\begin{longtable}{@{}I{\benchcam}|I{\benchtraj}MMB{2pt}MMB{5pt}MM>{\let\hmPair\suppPrintedPair}M}
	\benchdatasethead
	\endfirsthead
	\multicolumn{11}{@{}l}{\small\tablename~\thetable{} (Continued): \mbox{TartanAir V2~\cite{wang2020tartanair,tartanairV2tools}}}                                                                                                                                                                                                                                                                                                                                                                                                                                                                          \\
	\benchdatasethead
	\endhead
	\multicolumn{11}{r@{}}{\footnotesize Continued On Next Page}                                                                                                                                                                                                                                                                                                                                                                                                                                                                                                                                             \\
	\endfoot
	\endlastfoot
	\benchcamgroup{45}{Pinhole} & \mbox{AmusementPark easy P000}                          & \cellcolor{rk000}\benchfit{\hmPair{0.04}{0.05}{}} & \cellcolor{rk088}\benchfit{\hmPair{7.0}{0.07}{}}                  & \cellcolor{rk012}\benchfit{\hmPair{0.08}{0.13}{}} & \cellcolor{rk038}\benchfit{\hmPair{1.9}{3.0}{}}                  & \cellcolor{rk075}\benchfit{\hmPair{5.9}{6.9}{}}   & \cellcolor{rk100}\benchfit{\hmPair{11.6}{14.8}{}} & \cellcolor{rk062}\benchfit{\hmPair{3.1}{3.5}{}}   & \cellcolor{rk050}\benchfit{\hmPair{2.3}{2.8}{}}   & \cellcolor{rk025}\benchfit{\hmPair{0.09}{0.11}{}} \\*
	                            & \mbox{AmusementPark hard P000}                          & \cellcolor{rk025}\benchfit{\hmPair{0.12}{0.13}{}} & \cellcolor{rk088}\benchfit{\hmPair{11.2}{0.05}{}}                 & \cellcolor{rk012}\benchfit{\hmPair{0.07}{0.12}{}} & \cellcolor{rk050}\benchfit{\hmPair{3.6}{4.9}{}}                  & \cellcolor{rk075}\benchfit{\hmPair{5.4}{6.3}{}}   & \cellcolor{rk100}\benchfit{\hmPair{13.1}{16.0}{}} & \cellcolor{rk062}\benchfit{\hmPair{4.0}{4.6}{}}   & \cellcolor{rk038}\benchfit{\hmPair{3.1}{3.8}{}}   & \cellcolor{rk000}\benchfit{\hmPair{0.03}{0.05}{}} \\*
	                            & \mbox{BrushifyMoon easy P001}                           & \cellcolor{rk025}\benchfit{\hmPair{0.22}{0.24}{}} & \cellcolor{rk050}\benchfit{\hmPair{8.0}{0.33}{}}                  & \cellcolor{rk012}\benchfit{\hmPair{0.06}{0.10}{}} & \cellcolor{rk062}\benchfit{\hmPair{9.3}{14.8}{}}                 & \cellcolor{rk100}\benchfit{\hmPair{20.1}{25.3}{}} & \cellcolor{rk088}\benchfit{\hmPair{18.9}{23.9}{}} & \cellcolor{rk075}\benchfit{\hmPair{11.7}{14.1}{}} & \cellcolor{rk038}\benchfit{\hmPair{4.0}{4.5}{}}   & \cellcolor{rk000}\benchfit{\hmPair{0.03}{0.04}{}} \\
\end{longtable}
\endgroup

\begingroup
\hmSamples{0.05}{0.08}{10}{}{}{}
\hmTightRules
\def\hmCompact{0}
\hmScientificWidth
\addtolength{\benchtraj}{\dimexpr\benchcol-\benchSciCol\relax}
\begin{longtable}{@{}I{\benchcam}|I{\benchtraj}SMB{2pt}MMB{5pt}MM>{\let\hmPair\suppPrintedPair}M}
	\benchdatasethead
	\endfirsthead
	\multicolumn{11}{@{}l}{\small\tablename~\thetable{} (Continued): \mbox{Replica~\cite{straub2019replica}}}                                                                                                                                                                                                                                                                                                                                                                                                                                                                                                                 \\
	\benchdatasethead
	\endhead
	\bottomrule
	\multicolumn{11}{r@{}}{\footnotesize Continued On Next Page}                                                                                                                                                                                                                                                                                                                                                                                                                                                                                                                                                              \\
	\endfoot
	\endlastfoot
	\benchcamgroup{11}{Pinhole} & \mbox{apartment\_0}                                     & \cellcolor{rk000}\benchfit{\hmPair{\hmSci{2}{-3}}{\hmSci{3}{-3}}{}} & \cellcolor{rk071}\benchfit{\hmPair{3.9}{1.3}{}}                   & \cellcolor{rk043}\benchfit{\hmPair{0.05}{0.08}{}} & \cellcolor{rk100}F                                              & \cellcolor{rk057}\benchfit{\hmPair{0.98}{1.1}{}}  & \cellcolor{rk100}\benchfit{\hmPair{12.9}{15.6}{}} & \cellcolor{rk014}\benchfit{\hmPair{0.03}{0.04}{}} & \cellcolor{rk086}\benchfit{\hmPair{5.5}{6.7}{}}   & \cellcolor{rk014}\benchfit{\hmPair{0.03}{0.06}{}} \\*
	                            & \mbox{hotel\_0}                                         & \cellcolor{rk012}\benchfit{\hmPair{0.06}{0.07}{}}                   & \cellcolor{rk100}\benchfit{\hmPair{32.9}{41.9}{}}                 & \cellcolor{rk012}\benchfit{\hmPair{0.06}{0.10}{}} & \cellcolor{rk038}\benchfit{\hmPair{0.74}{1.3}{}}                & \cellcolor{rk050}\benchfit{\hmPair{0.98}{1.1}{}}  & \cellcolor{rk088}\benchfit{\hmPair{12.6}{15.9}{}} & \cellcolor{rk062}\benchfit{\hmPair{1.6}{1.8}{}}   & \cellcolor{rk075}\benchfit{\hmPair{5.8}{6.9}{}}   & \cellcolor{rk000}\benchfit{\hmPair{0.03}{0.04}{}} \\*
	                            & \mbox{office\_0}                                        & \cellcolor{rk000}\benchfit{\hmPair{0.02}{0.02}{}}                   & \cellcolor{rk075}\benchfit{\hmPair{4.1}{0.03}{}}                  & \cellcolor{rk025}\benchfit{\hmPair{0.05}{0.08}{}} & \cellcolor{rk038}\benchfit{\hmPair{3.7}{5.4}{}}                 & \cellcolor{rk062}\benchfit{\hmPair{3.9}{4.4}{}}   & \cellcolor{rk100}\benchfit{\hmPair{12.5}{15.1}{}} & \cellcolor{rk038}\benchfit{\hmPair{3.7}{4.3}{}}   & \cellcolor{rk088}\benchfit{\hmPair{7.8}{9.4}{}}   & \cellcolor{rk000}\benchfit{\hmPair{0.02}{0.03}{}} \\
\end{longtable}
\endgroup

\begingroup
\hmSamples{0.17}{0.36}{}{}{}{}
\hmTightRules
\def\hmCompact{0}
\begin{longtable}{@{}I{\benchcam}|I{\benchtraj}MMB{2pt}MMB{5pt}MM>{\let\hmPair\suppPrintedPair}M}
	\benchdatasethead
	\endfirsthead
	\multicolumn{11}{@{}l}{\small\tablename~\thetable{} (Continued): \mbox{EuRoC~\cite{burri2016euroc}}}                                                                                                                                                                                                                                                                                                                                                                                                                                                                   \\
	\benchdatasethead
	\endhead
	\bottomrule
	\multicolumn{11}{r@{}}{\footnotesize Continued On Next Page}                                                                                                                                                                                                                                                                                                                                                                                                                                                                                                           \\
	\endfoot
	\endlastfoot
	\benchcamgroup{23}{Pinhole} & \mbox{cam0/MH\_01\_easy}                                & \cellcolor{rk025}\benchfit{\hmPair{0.17}{0.36}{}} & \cellcolor{rk088}\benchfit{\hmPair{6.0}{0.25}{}}  & \cellcolor{rk000}\benchfit{\hmPair{0.08}{0.09}{}} & \cellcolor{rk025}\benchfit{\hmPair{0.17}{0.23}{}} & \cellcolor{rk062}\benchfit{\hmPair{3.0}{4.3}{}} & \cellcolor{rk100}\benchfit{\hmPair{8.7}{15.7}{}}  & \cellcolor{rk050}\benchfit{\hmPair{0.40}{0.99}{}} & \cellcolor{rk075}\benchfit{\hmPair{5.0}{9.7}{}}  & \cellcolor{rk012}\benchfit{\hmPair{0.09}{0.17}{}} \\*
	                            & \mbox{cam0/MH\_02\_easy}                                & \cellcolor{rk025}\benchfit{\hmPair{0.23}{0.44}{}} & \cellcolor{rk088}\benchfit{\hmPair{5.0}{0.23}{}}  & \cellcolor{rk000}\benchfit{\hmPair{0.06}{0.09}{}} & \cellcolor{rk038}\benchfit{\hmPair{0.30}{0.39}{}} & \cellcolor{rk062}\benchfit{\hmPair{3.9}{5.6}{}} & \cellcolor{rk100}\benchfit{\hmPair{9.4}{16.6}{}}  & \cellcolor{rk050}\benchfit{\hmPair{0.36}{0.87}{}} & \cellcolor{rk075}\benchfit{\hmPair{4.3}{8.8}{}}  & \cellcolor{rk012}\benchfit{\hmPair{0.12}{0.21}{}} \\*
	                            & \mbox{cam0/MH\_03\_medium}                              & \cellcolor{rk050}\benchfit{\hmPair{0.88}{1.3}{}}  & \cellcolor{rk088}\benchfit{\hmPair{4.6}{0.22}{}}  & \cellcolor{rk000}\benchfit{\hmPair{0.08}{0.09}{}} & \cellcolor{rk025}\benchfit{\hmPair{0.10}{0.14}{}} & \cellcolor{rk062}\benchfit{\hmPair{2.2}{3.0}{}} & \cellcolor{rk100}\benchfit{\hmPair{10.0}{17.5}{}} & \cellcolor{rk038}\benchfit{\hmPair{0.40}{0.56}{}} & \cellcolor{rk075}\benchfit{\hmPair{3.8}{8.0}{}}  & \cellcolor{rk012}\benchfit{\hmPair{0.09}{0.13}{}} \\
\end{longtable}
\endgroup

\begingroup
\hmSamples{50.0}{0.39}{78}{}{}{}
\hmTightRules
\def\hmCompact{0}
\begin{longtable}{@{}I{\benchcam}|I{\benchtraj}MMB{2pt}MMB{5pt}MM>{\let\hmPair\suppPrintedPair}M}
	\benchdatasethead
	\endfirsthead
	\multicolumn{11}{@{}l}{\small\tablename~\thetable{} (Continued): \mbox{KITTI-360~\cite{liao2023kitti360}}}                                                                                                                                                                                                                                                                                                                                                                                                                                                                                       \\
	\benchdatasethead
	\endhead
	\bottomrule
	\multicolumn{11}{r@{}}{\footnotesize Continued On Next Page}                                                                                                                                                                                                                                                                                                                                                                                                                                                                                                                                     \\
	\endfoot
	\endlastfoot
	\benchcamgroup{19}{Pinhole} & \mbox{image\_00/0000}                                   & \cellcolor{rk038}\benchfit{\hmPair{2.6}{4.3}{}} & \cellcolor{rk100}\benchfit{\hmPair{50.0}{180}{}}                 & \cellcolor{rk025}\benchfit{\hmPair{0.91}{1.2}{}}  & \cellcolor{rk012}\benchfit{\hmPair{0.27}{0.39}{}}              & \cellcolor{rk062}\benchfit{\hmPair{3.2}{4.2}{}}  & \cellcolor{rk088}\benchfit{\hmPair{8.4}{15.6}{}} & \cellcolor{rk050}\benchfit{\hmPair{2.9}{4.0}{}}  & \cellcolor{rk075}\benchfit{\hmPair{7.2}{14.0}{}}  & \cellcolor{rk000}\benchfit{\hmPair{0.19}{0.33}{}} \\*
	                            & \mbox{image\_00/0002}                                   & \cellcolor{rk025}\benchfit{\hmPair{2.5}{4.4}{}} & \cellcolor{rk100}\benchfit{\hmPair{63.8}{180}{}}                 & \cellcolor{rk050}\benchfit{\hmPair{4.1}{6.2}{}}   & \cellcolor{rk012}\benchfit{\hmPair{0.32}{0.47}{}}              & \cellcolor{rk038}\benchfit{\hmPair{2.7}{3.5}{}}  & \cellcolor{rk075}\benchfit{\hmPair{8.8}{16.3}{}} & \cellcolor{rk088}\benchfit{\hmPair{17.2}{2.0}{}} & \cellcolor{rk062}\benchfit{\hmPair{8.7}{16.2}{}}  & \cellcolor{rk000}\benchfit{\hmPair{0.17}{0.26}{}} \\*
	                            & \mbox{image\_00/0003}                                   & \cellcolor{rk050}\benchfit{\hmPair{3.4}{5.6}{}} & \cellcolor{rk100}\benchfit{\hmPair{67.0}{180}{}}                 & \cellcolor{rk062}\benchfit{\hmPair{3.7}{5.3}{}}   & \cellcolor{rk000}\benchfit{\hmPair{0.06}{0.10}{}}              & \cellcolor{rk025}\benchfit{\hmPair{1.8}{2.5}{}}  & \cellcolor{rk075}\benchfit{\hmPair{8.7}{16.4}{}} & \cellcolor{rk038}\benchfit{\hmPair{1.9}{4.9}{}}  & \cellcolor{rk088}\benchfit{\hmPair{10.1}{18.2}{}} & \cellcolor{rk012}\benchfit{\hmPair{0.17}{0.27}{}} \\
\end{longtable}
\endgroup

\begingroup
\hmSamples{12.8}{0.23}{3}{}{}{}
\hmTightRules
\def\hmCompact{0}
\begin{longtable}{@{}I{\benchcam}|I{\benchtraj}MMB{2pt}MMB{5pt}MM>{\let\hmPair\suppPrintedPair}M}
	\benchdatasethead
	\endfirsthead
	\multicolumn{11}{@{}l}{\small\tablename~\thetable{} (Continued): \mbox{TUM-VI~\cite{schubert2018tumvi}}}                                                                                                                                                                                                                                                                                                                                                                                                                                             \\
	\benchdatasethead
	\endhead
	\bottomrule
	\multicolumn{11}{r@{}}{\footnotesize Continued On Next Page}                                                                                                                                                                                                                                                                                                                                                                                                                                                                                         \\
	\endfoot
	\endlastfoot
	\benchcamgroup{33}{Fisheye} & \mbox{cam0/corridor1}                                   & \cellcolor{rk083}\benchfit{\hmPair{12.8}{0.23}{}} & \cellcolor{rk100}T                                              & \cellcolor{rk017}\benchfit{\hmPair{0.54}{0.60}{}} & \cellcolor{rk033}\benchfit{\hmPair{0.74}{0.82}{}} & \cellcolor{rk100}\benchfit{\hmPair{18.2}{27.8}{}} & \cellcolor{hu}U & \cellcolor{rk050}\benchfit{\hmPair{1.9}{2.5}{}}  & \cellcolor{rk067}\benchfit{\hmPair{5.2}{12.5}{}}  & \cellcolor{rk000}\benchfit{\hmPair{0.10}{0.15}{}} \\*
	                            & \mbox{cam0/corridor3}                                   & \cellcolor{rk071}\benchfit{\hmPair{12.9}{0.25}{}} & \cellcolor{rk100}\benchfit{\hmPair{33.1}{180}{}}                & \cellcolor{rk014}\benchfit{\hmPair{0.54}{0.58}{}} & \cellcolor{rk029}\benchfit{\hmPair{0.70}{0.74}{}} & \cellcolor{rk086}\benchfit{\hmPair{16.4}{25.0}{}} & \cellcolor{hu}U & \cellcolor{rk043}\benchfit{\hmPair{1.6}{2.5}{}}  & \cellcolor{rk057}\benchfit{\hmPair{5.4}{12.7}{}}  & \cellcolor{rk000}\benchfit{\hmPair{0.12}{0.18}{}} \\*
	                            & \mbox{cam0/corridor5}                                   & \cellcolor{rk071}\benchfit{\hmPair{12.9}{0.23}{}} & \cellcolor{rk100}\benchfit{\hmPair{30.2}{180}{}}                & \cellcolor{rk029}\benchfit{\hmPair{0.78}{0.89}{}} & \cellcolor{rk014}\benchfit{\hmPair{0.65}{0.82}{}} & \cellcolor{rk086}\benchfit{\hmPair{17.6}{26.6}{}} & \cellcolor{hu}U & \cellcolor{rk043}\benchfit{\hmPair{1.1}{2.2}{}}  & \cellcolor{rk057}\benchfit{\hmPair{5.1}{12.9}{}}  & \cellcolor{rk000}\benchfit{\hmPair{0.10}{0.13}{}} \\
\end{longtable}
\endgroup

\begingroup
\hmSamples{0.10}{0.12}{14}{}{}{}
\hmTightRules
\setlength{\tabcolsep}{0.45pt}
\def\hmCompact{0}
\newcommand{\distortiongrouprules}{%
	\noalign{\vskip 0.6pt}%
	\cmidrule[0.7pt](r{2pt}){2-6}\cmidrule[0.7pt](l{2pt}){7-11}%
	\noalign{\vskip 1.1pt}}
\newcommand{\distseqmethods}{%
	\benchmethod{COLMAP}{\cite{schonberger2016sfm}} &
	\benchmethod{DroidCalib}{\cite{hagemann2023droidcalib}} &
	\benchmethod{PRaDA}{\cite{sinitsyn2025prada}} &
	\benchmethod{UniK3D}{\cite{piccinelliUniK3DUniversalCamera2025}} &
	\benchlabel{Ours}}
\newcommand{\distseqhead}[2]{%
	\toprule
	\multirow{2}{*}[-1.2pt]{\benchlabel{Sequence}}
	& \multicolumn{5}{c}{\benchlabel{#1}} & \multicolumn{5}{c}{\benchlabel{#2}} \\
	\distortiongrouprules
	& \distseqmethods & \distseqmethods \\
	\midrule}
\hmScientificWidth
\settowidth{\benchdcol}{\hmPair{\hmLeftSample}{\hmRightSample}{}}
\setlength{\benchdtraj}{\dimexpr\linewidth-9\benchdcol-21\tabcolsep-\benchSciCol-16pt\relax}
\typeout{DISTSEQ benchdcol=\the\benchdcol\space benchSciCol=\the\benchSciCol\space benchdtraj=\the\benchdtraj}
\clearpage
\begin{longtable}{@{}I{\benchdtraj}DK{6pt}QQQK{4pt}K{6pt}QQ>{\let\hmPair\suppPrintedPair}Q}
	\distseqhead{Pinhole, Radial, Low}{Pinhole, Radial, High}
	\endfirsthead
	\multicolumn{11}{@{}l}{\small\tablename~\thetable{} (Continued): \mbox{TartanAir V2~\cite{wang2020tartanair,tartanairV2tools}} and \mbox{Replica~\cite{straub2019replica}}}                                                                                                                                                                                                                                                                                                                                                                                                                                                                                                         \\
	\distseqhead{Pinhole, Radial, Low}{Pinhole, Radial, High}
	\endhead
	\bottomrule
	\multicolumn{11}{r@{}}{\footnotesize Continued On Next Page}                                                                                                                                                                                                                                                                                                                                                                                                                                                                                                                                                                                                                        \\
	\endfoot
	\endlastfoot
	\mbox{AmusementPark easy P000}                                                  & \cellcolor{rk025}\benchfitd{\hmPair{0.10}{0.12}{}}          & \cellcolor{rk100}\benchfitd{\hmPair{4.9}{6.6}{}}  & \cellcolor{rk050}\benchfitd{\hmPair{0.28}{0.41}{}}               & \cellcolor{rk075}\benchfitd{\hmPair{0.68}{1.5}{}}  & \cellcolor{rk000}\benchfitd{\hmPair{0.06}{0.10}{}} & \cellcolor{rk000}\benchfitd{\hmPair{0.11}{0.14}{}} & \cellcolor{rk100}\benchfitd{\hmPair{10.6}{13.9}{}}                & \cellcolor{rk050}\benchfitd{\hmPair{0.41}{0.70}{}}                & \cellcolor{rk075}\benchfitd{\hmPair{3.3}{5.9}{}} & \cellcolor{rk025}\benchfitd{\hmPair{0.12}{0.23}{}} \\
	\mbox{AmusementPark hard P000}                                                  & \cellcolor{rk025}\benchfitd{\hmPair{0.05}{0.08}{}}          & \cellcolor{rk075}\benchfitd{\hmPair{4.8}{6.6}{}}  & \cellcolor{rk100}\benchfitd{\hmPair{32.5}{42.4}{}}               & \cellcolor{rk050}\benchfitd{\hmPair{0.73}{1.2}{}}  & \cellcolor{rk000}\benchfitd{\hmPair{0.03}{0.03}{}} & \cellcolor{rk025}\benchfitd{\hmPair{0.34}{0.47}{}} & \cellcolor{rk100}\benchfitd{\hmPair{10.4}{13.8}{}}                & \cellcolor{rk075}\benchfitd{\hmPair{3.8}{5.0}{}}                  & \cellcolor{rk050}\benchfitd{\hmPair{2.4}{4.7}{}} & \cellcolor{rk000}\benchfitd{\hmPair{0.04}{0.07}{}} \\
	\mbox{BrushifyMoon easy P001}                                                   & \cellcolor{rk000}\benchfitd{\hmPair{0.97}{1.3}{}}           & \cellcolor{rk100}\benchfitd{\hmPair{4.5}{6.2}{}}  & \cellcolor{rk050}\benchfitd{\hmPair{1.7}{2.2}{}}                 & \cellcolor{rk025}\benchfitd{\hmPair{1.2}{1.9}{}}   & \cellcolor{rk075}\benchfitd{\hmPair{3.7}{7.5}{}}   & \cellcolor{rk000}\benchfitd{\hmPair{0.10}{0.12}{}} & \cellcolor{rk100}\benchfitd{\hmPair{9.2}{12.4}{}}                 & \cellcolor{rk025}\benchfitd{\hmPair{0.28}{0.39}{}}                & \cellcolor{rk050}\benchfitd{\hmPair{3.2}{6.3}{}} & \cellcolor{rk075}\benchfitd{\hmPair{9.0}{18.4}{}}  \\
\end{longtable}

\settowidth{\benchdcol}{\hmPair{\hmLeftSample}{\hmRightSample}{}}
\setlength{\benchdtraj}{\dimexpr\linewidth-9\benchdcol-21\tabcolsep-\benchSciCol-16pt\relax}
\typeout{DISTSEQ benchdcol=\the\benchdcol\space benchSciCol=\the\benchSciCol\space benchdtraj=\the\benchdtraj}
\clearpage
\begin{longtable}{@{}I{\benchdtraj}DK{6pt}QQQK{4pt}K{6pt}QQ>{\let\hmPair\suppPrintedPair}Q}
	\distseqhead{Pinhole, Tangential, Low}{Pinhole, Tangential, High}
	\endfirsthead
	\multicolumn{11}{@{}l}{\small\tablename~\thetable{} (Continued): \mbox{TartanAir V2~\cite{wang2020tartanair,tartanairV2tools}} and \mbox{Replica~\cite{straub2019replica}}}                                                                                                                                                                                                                                                                                                                                                                                                                                                                                     \\
	\distseqhead{Pinhole, Tangential, Low}{Pinhole, Tangential, High}
	\endhead
	\bottomrule
	\multicolumn{11}{r@{}}{\footnotesize Continued On Next Page}                                                                                                                                                                                                                                                                                                                                                                                                                                                                                                                                                                                                    \\
	\endfoot
	\endlastfoot
	\mbox{AmusementPark easy P000}                                                  & \cellcolor{rk000}\benchfitd{\hmPair{0.08}{0.10}{}} & \cellcolor{rk067}\benchfitd{\hmPair{0.31}{0.56}{}} & \cellcolor{rk100}F                                                 & \cellcolor{rk100}\benchfitd{\hmPair{2.1}{2.9}{}}   & \cellcolor{rk000}\benchfitd{\hmPair{0.08}{0.12}{}} & \cellcolor{rk000}\benchfitd{\hmPair{0.04}{0.05}{}} & \cellcolor{rk067}\benchfitd{\hmPair{1.2}{2.1}{}} & \cellcolor{rk100}F                                                 & \cellcolor{rk100}\benchfitd{\hmPair{2.5}{3.9}{}}   & \cellcolor{rk033}\benchfitd{\hmPair{0.06}{0.09}{}} \\
	\mbox{AmusementPark hard P000}                                                  & \cellcolor{rk025}\benchfitd{\hmPair{0.37}{0.53}{}} & \cellcolor{rk050}\benchfitd{\hmPair{0.39}{0.70}{}} & \cellcolor{rk100}\benchfitd{\hmPair{4.5}{6.0}{}}                   & \cellcolor{rk075}\benchfitd{\hmPair{3.1}{4.0}{}}   & \cellcolor{rk000}\benchfitd{\hmPair{0.03}{0.05}{}} & \cellcolor{rk025}\benchfitd{\hmPair{0.05}{0.07}{}} & \cellcolor{rk050}\benchfitd{\hmPair{1.5}{2.7}{}} & \cellcolor{rk100}\benchfitd{\hmPair{3.8}{6.1}{}}                   & \cellcolor{rk075}\benchfitd{\hmPair{3.5}{5.2}{}}   & \cellcolor{rk000}\benchfitd{\hmPair{0.04}{0.07}{}} \\
	\mbox{BrushifyMoon easy P001}                                                   & \cellcolor{rk033}\benchfitd{\hmPair{0.98}{1.3}{}}  & \cellcolor{rk000}\benchfitd{\hmPair{0.30}{0.54}{}} & \cellcolor{rk100}X                                                 & \cellcolor{rk100}\benchfitd{\hmPair{4.0}{4.8}{}}   & \cellcolor{rk067}\benchfitd{\hmPair{1.4}{2.3}{}}   & \cellcolor{rk000}\benchfitd{\hmPair{0.10}{0.12}{}} & \cellcolor{rk033}\benchfitd{\hmPair{1.4}{2.2}{}} & \cellcolor{rk100}F                                                 & \cellcolor{rk100}\benchfitd{\hmPair{3.8}{5.6}{}}   & \cellcolor{rk067}\benchfitd{\hmPair{1.9}{3.5}{}}   \\
\end{longtable}

\settowidth{\benchdcol}{\hmPair{\hmLeftSample}{\hmRightSample}{}}
\setlength{\benchdtraj}{\dimexpr\linewidth-9\benchdcol-21\tabcolsep-\benchSciCol-16pt\relax}
\typeout{DISTSEQ benchdcol=\the\benchdcol\space benchSciCol=\the\benchSciCol\space benchdtraj=\the\benchdtraj}
\clearpage
\begin{longtable}{@{}I{\benchdtraj}DK{6pt}QQQK{4pt}K{6pt}QQ>{\let\hmPair\suppPrintedPair}Q}
	\distseqhead{Pinhole, Radial + Tangential, Low}{Pinhole, Radial + Tangential, High}
	\endfirsthead
	\multicolumn{11}{@{}l}{\small\tablename~\thetable{} (Continued): \mbox{TartanAir V2~\cite{wang2020tartanair,tartanairV2tools}} and \mbox{Replica~\cite{straub2019replica}}}                                                                                                                                                                                                                                                                                                                                                                                                                                                                                                 \\
	\distseqhead{Pinhole, Radial + Tangential, Low}{Pinhole, Radial + Tangential, High}
	\endhead
	\bottomrule
	\multicolumn{11}{r@{}}{\footnotesize Continued On Next Page}                                                                                                                                                                                                                                                                                                                                                                                                                                                                                                                                                                                                                \\
	\endfoot
	\endlastfoot
	\mbox{AmusementPark easy P000}                                                  & \cellcolor{rk025}\benchfitd{\hmPair{0.08}{0.10}{}}                   & \cellcolor{rk100}\benchfitd{\hmPair{4.95}{6.7}{}} & \cellcolor{rk075}\benchfitd{\hmPair{1.1}{1.6}{}}                 & \cellcolor{rk050}\benchfitd{\hmPair{0.78}{1.7}{}} & \cellcolor{rk000}\benchfitd{\hmPair{0.04}{0.05}{}} & \cellcolor{rk000}\benchfitd{\hmPair{0.02}{0.03}{}} & \cellcolor{rk100}\benchfitd{\hmPair{10.7}{14.1}{}} & \cellcolor{rk050}\benchfitd{\hmPair{2.0}{3.5}{}}                 & \cellcolor{rk075}\benchfitd{\hmPair{3.5}{6.0}{}} & \cellcolor{rk000}\benchfitd{\hmPair{0.02}{0.03}{}} \\
	\mbox{AmusementPark hard P000}                                                  & \cellcolor{rk025}\benchfitd{\hmPair{0.05}{0.08}{}}                   & \cellcolor{rk100}\benchfitd{\hmPair{4.9}{6.6}{}}  & \cellcolor{rk075}\benchfitd{\hmPair{1.5}{2.3}{}}                 & \cellcolor{rk050}\benchfitd{\hmPair{0.76}{1.3}{}} & \cellcolor{rk000}\benchfitd{\hmPair{0.04}{0.06}{}} & \cellcolor{rk025}\benchfitd{\hmPair{0.15}{0.21}{}} & \cellcolor{rk100}\benchfitd{\hmPair{10.5}{13.9}{}} & \cellcolor{rk075}\benchfitd{\hmPair{4.0}{5.4}{}}                 & \cellcolor{rk050}\benchfitd{\hmPair{2.5}{4.8}{}} & \cellcolor{rk000}\benchfitd{\hmPair{0.06}{0.09}{}} \\
	\mbox{BrushifyMoon easy P001}                                                   & \cellcolor{rk000}\benchfitd{\hmPair{0.05}{0.07}{}}                   & \cellcolor{rk100}\benchfitd{\hmPair{5.03}{6.7}{}} & \cellcolor{rk050}\benchfitd{\hmPair{1.6}{2.4}{}}                 & \cellcolor{rk025}\benchfitd{\hmPair{1.1}{1.8}{}}  & \cellcolor{rk075}\benchfitd{\hmPair{3.4}{7.2}{}}   & \cellcolor{rk000}\benchfitd{\hmPair{0.06}{0.07}{}} & \cellcolor{rk100}\benchfitd{\hmPair{10.7}{14.1}{}} & \cellcolor{rk025}\benchfitd{\hmPair{1.6}{2.5}{}}                 & \cellcolor{rk075}\benchfitd{\hmPair{3.6}{6.7}{}} & \cellcolor{rk050}\benchfitd{\hmPair{1.9}{4.6}{}}   \\
\end{longtable}

\settowidth{\benchdcol}{\hmPair{\hmLeftSample}{\hmRightSample}{}}
\setlength{\benchdtraj}{\dimexpr\linewidth-9\benchdcol-21\tabcolsep-\benchSciCol-16pt\relax}
\typeout{DISTSEQ benchdcol=\the\benchdcol\space benchSciCol=\the\benchSciCol\space benchdtraj=\the\benchdtraj}
\clearpage
\begin{longtable}{@{}I{\benchdtraj}DK{6pt}QQQK{4pt}K{6pt}QQ>{\let\hmPair\suppPrintedPair}Q}
	\distseqhead{Fisheye, Radial, Low}{Fisheye, Radial, High}
	\endfirsthead
	\multicolumn{11}{@{}l}{\small\tablename~\thetable{} (Continued): \mbox{TartanAir V2~\cite{wang2020tartanair,tartanairV2tools}} and \mbox{Replica~\cite{straub2019replica}}}                                                                                                                                                                                                                                                                                                                                                                                                                                                                             \\
	\distseqhead{Fisheye, Radial, Low}{Fisheye, Radial, High}
	\endhead
	\bottomrule
	\multicolumn{11}{r@{}}{\footnotesize Continued On Next Page}                                                                                                                                                                                                                                                                                                                                                                                                                                                                                                                                                                                            \\
	\endfoot
	\endlastfoot
	\mbox{AmusementPark easy P000}                                                  & \cellcolor{rk050}\benchfitd{\hmPair{0.10}{0.05}{}}          & \cellcolor{rk075}\benchfitd{\hmPair{0.13}{0.21}{}} & \cellcolor{rk000}\benchfitd{\hmPair{0.04}{0.06}{}} & \cellcolor{rk100}\benchfitd{\hmPair{26.8}{36.1}{}} & \cellcolor{rk025}\benchfitd{\hmPair{0.05}{0.08}{}} & \cellcolor{rk075}\benchfitd{\hmPair{8.6}{0.07}{}}  & \cellcolor{rk050}\benchfitd{\hmPair{0.39}{0.61}{}} & \cellcolor{rk025}\benchfitd{\hmPair{0.06}{0.09}{}}              & \cellcolor{rk100}\benchfitd{\hmPair{16.0}{20.3}{}} & \cellcolor{rk000}\benchfitd{\hmPair{0.04}{0.07}{}} \\
	\mbox{AmusementPark hard P000}                                                  & \cellcolor{rk000}\benchfitd{\hmPair{0.06}{0.10}{}}          & \cellcolor{rk050}\benchfitd{\hmPair{0.21}{0.32}{}} & \cellcolor{rk075}\benchfitd{\hmPair{0.22}{0.31}{}} & \cellcolor{rk100}\benchfitd{\hmPair{27.4}{36.8}{}} & \cellcolor{rk025}\benchfitd{\hmPair{0.07}{0.11}{}} & \cellcolor{rk075}\benchfitd{\hmPair{11.4}{0.09}{}} & \cellcolor{rk050}\benchfitd{\hmPair{0.41}{0.76}{}} & \cellcolor{rk025}\benchfitd{\hmPair{0.22}{0.32}{}}              & \cellcolor{rk100}\benchfitd{\hmPair{16.8}{21.2}{}} & \cellcolor{rk000}\benchfitd{\hmPair{0.05}{0.09}{}} \\
	\mbox{BrushifyMoon easy P001}                                                   & \cellcolor{rk025}\benchfitd{\hmPair{0.98}{1.2}{}}           & \cellcolor{rk000}\benchfitd{\hmPair{0.16}{0.26}{}} & \cellcolor{rk050}\benchfitd{\hmPair{1.2}{1.9}{}}   & \cellcolor{rk100}\benchfitd{\hmPair{16.9}{24.5}{}} & \cellcolor{rk075}\benchfitd{\hmPair{2.9}{7.9}{}}   & \cellcolor{rk050}\benchfitd{\hmPair{2.8}{0.11}{}}  & \cellcolor{rk000}\benchfitd{\hmPair{0.33}{0.69}{}} & \cellcolor{rk025}\benchfitd{\hmPair{1.6}{1.9}{}}                & \cellcolor{rk100}\benchfitd{\hmPair{13.9}{17.0}{}} & \cellcolor{rk075}\benchfitd{\hmPair{3.0}{8.0}{}}   \\
\end{longtable}

\settowidth{\benchdcol}{\hmPair{\hmLeftSample}{\hmRightSample}{}}
\setlength{\benchdtraj}{\dimexpr\linewidth-9\benchdcol-21\tabcolsep-\benchSciCol-16pt\relax}
\typeout{DISTSEQ benchdcol=\the\benchdcol\space benchSciCol=\the\benchSciCol\space benchdtraj=\the\benchdtraj}
\clearpage
\begin{longtable}{@{}I{\benchdtraj}DK{6pt}QQQK{4pt}K{6pt}QQ>{\let\hmPair\suppPrintedPair}Q}
	\distseqhead{Fisheye, Tangential, Low}{Fisheye, Tangential, High}
	\endfirsthead
	\multicolumn{11}{@{}l}{\small\tablename~\thetable{} (Continued): \mbox{TartanAir V2~\cite{wang2020tartanair,tartanairV2tools}} and \mbox{Replica~\cite{straub2019replica}}}                                                                                                                                                                                                                                                                                                                                                                                                                                                                              \\
	\distseqhead{Fisheye, Tangential, Low}{Fisheye, Tangential, High}
	\endhead
	\bottomrule
	\multicolumn{11}{r@{}}{\footnotesize Continued On Next Page}                                                                                                                                                                                                                                                                                                                                                                                                                                                                                                                                                                                             \\
	\endfoot
	\endlastfoot
	\mbox{AmusementPark easy P000}                                                  & \cellcolor{rk075}\benchfitd{\hmPair{7.6}{2.9}{}}  & \cellcolor{rk050}\benchfitd{\hmPair{2.3}{3.5}{}} & \cellcolor{rk025}\benchfitd{\hmPair{2.0}{3.0}{}}                & \cellcolor{rk100}\benchfitd{\hmPair{26.8}{39.7}{}} & \cellcolor{rk000}\benchfitd{\hmPair{0.05}{0.07}{}} & \cellcolor{rk075}\benchfitd{\hmPair{9.8}{9.1}{}}   & \cellcolor{rk050}\benchfitd{\hmPair{6.4}{10.8}{}} & \cellcolor{rk025}\benchfitd{\hmPair{4.5}{7.9}{}}                 & \cellcolor{rk100}\benchfitd{\hmPair{23.9}{39.2}{}} & \cellcolor{rk000}\benchfitd{\hmPair{0.06}{0.09}{}} \\
	\mbox{AmusementPark hard P000}                                                  & \cellcolor{rk075}\benchfitd{\hmPair{4.3}{3.4}{}}  & \cellcolor{rk050}\benchfitd{\hmPair{2.4}{3.5}{}} & \cellcolor{rk025}\benchfitd{\hmPair{2.2}{3.2}{}}                & \cellcolor{rk100}\benchfitd{\hmPair{28.2}{41.5}{}} & \cellcolor{rk000}\benchfitd{\hmPair{0.05}{0.08}{}} & \cellcolor{rk075}\benchfitd{\hmPair{7.3}{13.2}{}}  & \cellcolor{rk050}\benchfitd{\hmPair{5.7}{9.4}{}}  & \cellcolor{rk025}\benchfitd{\hmPair{3.9}{6.9}{}}                 & \cellcolor{rk100}\benchfitd{\hmPair{24.7}{40.3}{}} & \cellcolor{rk000}\benchfitd{\hmPair{0.05}{0.07}{}} \\
	\mbox{BrushifyMoon easy P001}                                                   & \cellcolor{rk075}\benchfitd{\hmPair{7.3}{3.0}{}}  & \cellcolor{rk050}\benchfitd{\hmPair{2.6}{3.5}{}} & \cellcolor{rk000}\benchfitd{\hmPair{2.0}{3.3}{}}                & \cellcolor{rk100}\benchfitd{\hmPair{11.9}{20.2}{}} & \cellcolor{rk025}\benchfitd{\hmPair{2.2}{6.3}{}}   & \cellcolor{rk050}\benchfitd{\hmPair{8.5}{9.7}{}}   & \cellcolor{rk075}\benchfitd{\hmPair{8.8}{14.1}{}} & \cellcolor{rk025}\benchfitd{\hmPair{5.2}{9.1}{}}                 & \cellcolor{rk100}\benchfitd{\hmPair{11.8}{23.0}{}} & \cellcolor{rk000}\benchfitd{\hmPair{3.4}{7.4}{}}   \\
\end{longtable}

\settowidth{\benchdcol}{\hmPair{\hmLeftSample}{\hmRightSample}{}}
\setlength{\benchdtraj}{\dimexpr\linewidth-9\benchdcol-21\tabcolsep-\benchSciCol-16pt\relax}
\typeout{DISTSEQ benchdcol=\the\benchdcol\space benchSciCol=\the\benchSciCol\space benchdtraj=\the\benchdtraj}
\clearpage
\begin{longtable}{@{}I{\benchdtraj}DK{6pt}QQQK{4pt}K{6pt}QQ>{\let\hmPair\suppPrintedPair}Q}
	\distseqhead{Fisheye, Radial + Tangential, Low}{Fisheye, Radial + Tangential, High}
	\endfirsthead
	\multicolumn{11}{@{}l}{\small\tablename~\thetable{} (Continued): \mbox{TartanAir V2~\cite{wang2020tartanair,tartanairV2tools}} and \mbox{Replica~\cite{straub2019replica}}}                                                                                                                                                                                                                                                                                                                                                                                                                                                                  \\
	\distseqhead{Fisheye, Radial + Tangential, Low}{Fisheye, Radial + Tangential, High}
	\endhead
	\bottomrule
	\multicolumn{11}{r@{}}{\footnotesize Continued On Next Page}                                                                                                                                                                                                                                                                                                                                                                                                                                                                                                                                                                                 \\
	\endfoot
	\endlastfoot
	\mbox{AmusementPark easy P000}                                                  & \cellcolor{rk075}\benchfitd{\hmPair{2.4}{1.8}{}}   & \cellcolor{rk025}\benchfitd{\hmPair{1.0}{1.6}{}}  & \cellcolor{rk050}\benchfitd{\hmPair{1.2}{2.1}{}}   & \cellcolor{rk100}\benchfitd{\hmPair{26.6}{35.8}{}} & \cellcolor{rk000}\benchfitd{\hmPair{0.05}{0.07}{}} & \cellcolor{rk075}\benchfitd{\hmPair{9.4}{2.8}{}}   & \cellcolor{rk025}\benchfitd{\hmPair{1.6}{2.6}{}}  & \cellcolor{rk050}\benchfitd{\hmPair{2.6}{4.2}{}}                & \cellcolor{rk100}\benchfitd{\hmPair{16.0}{20.5}{}} & \cellcolor{rk000}\benchfitd{\hmPair{0.05}{0.08}{}} \\
	\mbox{AmusementPark hard P000}                                                  & \cellcolor{rk050}\benchfitd{\hmPair{1.5}{1.5}{}}   & \cellcolor{rk025}\benchfitd{\hmPair{1.0}{1.8}{}}  & \cellcolor{rk050}\benchfitd{\hmPair{1.5}{2.3}{}}   & \cellcolor{rk100}\benchfitd{\hmPair{27.1}{36.3}{}} & \cellcolor{rk000}\benchfitd{\hmPair{0.05}{0.07}{}} & \cellcolor{rk075}\benchfitd{\hmPair{6.1}{2.3}{}}   & \cellcolor{rk025}\benchfitd{\hmPair{1.4}{2.6}{}}  & \cellcolor{rk050}\benchfitd{\hmPair{4.4}{6.7}{}}                & \cellcolor{rk100}\benchfitd{\hmPair{17.0}{21.6}{}} & \cellcolor{rk000}\benchfitd{\hmPair{0.04}{0.07}{}} \\
	\mbox{BrushifyMoon easy P001}                                                   & \cellcolor{rk025}\benchfitd{\hmPair{1.7}{1.9}{}}   & \cellcolor{rk000}\benchfitd{\hmPair{1.3}{2.1}{}}  & \cellcolor{rk025}\benchfitd{\hmPair{1.7}{2.6}{}}   & \cellcolor{rk100}\benchfitd{\hmPair{17.9}{25.7}{}} & \cellcolor{rk075}\benchfitd{\hmPair{8.6}{18.1}{}}  & \cellcolor{rk025}\benchfitd{\hmPair{1.8}{3.0}{}}   & \cellcolor{rk050}\benchfitd{\hmPair{1.9}{3.1}{}}  & \cellcolor{rk075}\benchfitd{\hmPair{3.2}{4.7}{}}                & \cellcolor{rk100}\benchfitd{\hmPair{13.9}{17.3}{}} & \cellcolor{rk000}\benchfitd{\hmPair{1.3}{2.9}{}}   \\
\end{longtable}

\settowidth{\benchdcol}{\hmPair{\hmLeftSample}{\hmRightSample}{}}
\setlength{\benchdtraj}{\dimexpr\linewidth-9\benchdcol-21\tabcolsep-\benchSciCol-16pt\relax}
\typeout{DISTSEQ benchdcol=\the\benchdcol\space benchSciCol=\the\benchSciCol\space benchdtraj=\the\benchdtraj}
\clearpage
\begin{longtable}{@{}I{\benchdtraj}DK{6pt}QQQK{4pt}K{6pt}QQ>{\let\hmPair\suppPrintedPair}Q}
	\distseqhead{Fisheye, Multimodal Radial Density}{Fisheye, Non-Radial Shear}
	\endfirsthead
	\multicolumn{11}{@{}l}{\small\tablename~\thetable{} (Continued): \mbox{TartanAir V2~\cite{wang2020tartanair,tartanairV2tools}} and \mbox{Replica~\cite{straub2019replica}}}                                                                                                                                                                                                                                                                                                                                                                                                                                                                                                      \\
	\distseqhead{Fisheye, Multimodal Radial Density}{Fisheye, Non-Radial Shear}
	\endhead
	\bottomrule
	\multicolumn{11}{r@{}}{\footnotesize Continued On Next Page}                                                                                                                                                                                                                                                                                                                                                                                                                                                                                                                                                                                                                     \\
	\endfoot
	\endlastfoot
	\mbox{AmusementPark easy P000}                                                  & \cellcolor{rk100}\benchfitd{\hmPair{38.7}{180}{}}                 & \cellcolor{rk025}\benchfitd{\hmPair{4.96}{9.3}{}}  & \cellcolor{rk075}\benchfitd{\hmPair{18.6}{10.5}{}}                 & \cellcolor{rk050}\benchfitd{\hmPair{9.3}{16.2}{}}  & \cellcolor{rk000}\benchfitd{\hmPair{0.75}{0.85}{}} & \cellcolor{rk100}\benchfitd{\hmPair{36.5}{180}{}}  & \cellcolor{rk050}\benchfitd{\hmPair{34.2}{180}{}}  & \cellcolor{rk025}\benchfitd{\hmPair{14.9}{24.2}{}}                 & \cellcolor{rk075}\benchfitd{\hmPair{35.1}{52.5}{}} & \cellcolor{rk000}\benchfitd{\hmPair{0.09}{0.13}{}} \\
	\mbox{AmusementPark hard P000}                                                  & \cellcolor{rk100}\benchfitd{\hmPair{26.4}{180}{}}                 & \cellcolor{rk033}\benchfitd{\hmPair{4.5}{8.5}{}}   & \cellcolor{rk100}F                                                 & \cellcolor{rk067}\benchfitd{\hmPair{21.3}{33.1}{}} & \cellcolor{rk000}\benchfitd{\hmPair{0.49}{0.75}{}} & \cellcolor{rk033}\benchfitd{\hmPair{15.3}{25.0}{}} & \cellcolor{rk067}\benchfitd{\hmPair{17.4}{29.4}{}} & \cellcolor{rk100}F                                                 & \cellcolor{rk100}\benchfitd{\hmPair{30.1}{46.1}{}} & \cellcolor{rk000}\benchfitd{\hmPair{0.14}{0.21}{}} \\
	\mbox{BrushifyMoon easy P001}                                                   & \cellcolor{rk050}\benchfitd{\hmPair{7.1}{13.6}{}}                 & \cellcolor{rk000}\benchfitd{\hmPair{4.6}{8.6}{}}   & \cellcolor{rk100}\benchfitd{\hmPair{10.8}{7.4}{}}                  & \cellcolor{rk025}\benchfitd{\hmPair{6.7}{11.9}{}}  & \cellcolor{rk075}\benchfitd{\hmPair{7.9}{20.8}{}}  & \cellcolor{rk067}\benchfitd{\hmPair{44.4}{180}{}}  & \cellcolor{rk100}\benchfitd{\hmPair{50.5}{180}{}}  & \cellcolor{rk100}F                                                 & \cellcolor{rk033}\benchfitd{\hmPair{24.2}{38.4}{}} & \cellcolor{rk000}\benchfitd{\hmPair{12.8}{27.3}{}} \\
\end{longtable}

\settowidth{\benchdcol}{\hmPair{\hmLeftSample}{\hmRightSample}{}}
\setlength{\benchdtraj}{\dimexpr\linewidth-9\benchdcol-21\tabcolsep-\benchSciCol-16pt\relax}
\typeout{DISTSEQ benchdcol=\the\benchdcol\space benchSciCol=\the\benchSciCol\space benchdtraj=\the\benchdtraj}
\clearpage
\begin{longtable}{@{}I{\benchdtraj}DK{6pt}QQQK{4pt}K{6pt}QQ>{\let\hmPair\suppPrintedPair}Q}
	\distseqhead{ERP, Rotated}{Catadioptric, Hyperbolic Mirror}
	\endfirsthead
	\multicolumn{11}{@{}l}{\small\tablename~\thetable{} (Continued): \mbox{TartanAir V2~\cite{wang2020tartanair,tartanairV2tools}} and \mbox{Replica~\cite{straub2019replica}}}                                                                                                                                                                                                                                                                                                                                                                                            \\
	\distseqhead{ERP, Rotated}{Catadioptric, Hyperbolic Mirror}
	\endhead
	\bottomrule
	\multicolumn{11}{r@{}}{\footnotesize Continued On Next Page}                                                                                                                                                                                                                                                                                                                                                                                                                                                                                                           \\
	\endfoot
	\endlastfoot
	\mbox{AmusementPark easy P000}                                                  & \cellcolor{hu}U & \cellcolor{hu}U & \cellcolor{hu}U & \cellcolor{rk100}\benchfitd{\hmPair{61.0}{95.4}{}} & \cellcolor{rk000}\benchfitd{\hmPair{0.09}{0.13}{}} & \cellcolor{rk100}\benchfitd{\hmPair{158}{180}{}}                 & \cellcolor{rk067}\benchfitd{\hmPair{64.8}{74.5}{}}                 & \cellcolor{rk100}F                                                 & \cellcolor{rk033}\benchfitd{\hmPair{62.6}{91.8}{}} & \cellcolor{rk000}\benchfitd{\hmPair{0.06}{0.10}{}} \\
	\mbox{AmusementPark hard P000}                                                  & \cellcolor{hu}U & \cellcolor{hu}U & \cellcolor{hu}U & \cellcolor{rk100}\benchfitd{\hmPair{63.1}{98.7}{}} & \cellcolor{rk000}\benchfitd{\hmPair{0.08}{0.14}{}} & \cellcolor{rk100}\benchfitd{\hmPair{177}{180}{}}                 & \cellcolor{rk067}\benchfitd{\hmPair{96.4}{180}{}}                  & \cellcolor{rk100}F                                                 & \cellcolor{rk033}\benchfitd{\hmPair{61.2}{89.4}{}} & \cellcolor{rk000}\benchfitd{\hmPair{0.07}{0.11}{}} \\
	\mbox{BrushifyMoon easy P001}                                                   & \cellcolor{hu}U & \cellcolor{hu}U & \cellcolor{hu}U & \cellcolor{rk100}\benchfitd{\hmPair{41.0}{65.1}{}} & \cellcolor{rk000}\benchfitd{\hmPair{0.81}{1.1}{}}  & \cellcolor{rk100}\benchfitd{\hmPair{152}{180}{}}                 & \cellcolor{rk067}\benchfitd{\hmPair{65.7}{109}{}}                  & \cellcolor{rk100}F                                                 & \cellcolor{rk033}\benchfitd{\hmPair{61.7}{91.6}{}} & \cellcolor{rk000}\benchfitd{\hmPair{51.9}{75.9}{}} \\
\end{longtable}
\endgroup
\endgroup
\clearpage
\endgroup

\FloatBarrier
\end{document}